%% file: main.tex
\documentclass{article} 
\usepackage{iclr2027_conference_arxiv,times}

\input{math_commands.tex}

\usepackage{hyperref}
\usepackage{url}

\usepackage{amsmath, amsthm, verbatim}
\usepackage{caption}
\usepackage{subcaption}
\usepackage{graphicx}
\usepackage{wrapfig}
\usepackage{microtype}
\usepackage{booktabs}
\usepackage{algorithm}
\usepackage{algpseudocode}
\usepackage{wrapfig}
\usepackage{thmtools}
\usepackage{thm-restate}
\usepackage{lipsum}
\usepackage{nicefrac} 

\usepackage{makecell}
\usepackage{multirow,longtable}

\newtheorem{lemma}{Lemma}

\usepackage{xcolor}
\definecolor{skyblue}{RGB}{30,60,130}
\def\tcsky{\textcolor{skyblue}}

\title{Multi-step Critic Learning with \\ Density Ratio Based Off-Policy Correction \\ and OOD Action Handling for Offline RL}

\author{Jongseong Chae \qquad Yongjae Shin \qquad Seongmin Kim \qquad Jongeui Park \\ \textbf{Woohyeon Byeon} \qquad  \textbf{Youngchul Sung} \\
KAIST}

\iclrfinalcopy 
\begin{document}

\maketitle
\lhead{Preprint} 

\begin{abstract}

In this paper, we consider multi-step critic learning for offline reinforcement learning (RL), moving beyond the widely-used one-step temporal difference methods. Although multi-step learning can offer more accurate value estimation, it has been underutilized in offline RL settings due to the difficulty of correcting multi-step off-policyness via importance sampling. To enable this correction, we introduce a conditional density ratio estimator and develop Q-trace, an offline multi-step critic learning algorithm with several desirable properties.
However, we show that corrected multi-step critic learning alone may not be sufficient in offline RL: a deeper multi-step backup can reduce the worst-case contribution of critic errors on in-distribution actions but not that of critic errors on out-of-distribution (OOD) actions.
We therefore reuse the same estimator, obtained as a component of the correction, to identify OOD actions pointwise and handle them through critic penalization and rejection sampling. By integrating Q-trace with expressive flow-based policies and our density-ratio-based OOD handling, we propose Flow Q-trace (FQT), which demonstrates strong performance across diverse offline RL tasks.

\end{abstract}

\section{Introduction}
\label{Section-1:introduction}

Accurate critic value estimation is central to reinforcement learning (RL), as it provides the learning signal for actor policy improvement \citep{OnlineRL-4:Sutton, offRL-all-1:Levine_survey}. In online RL, where additional interactions with the environment are available, critic learning benefits not only from bootstrapping-based updates~\citep{OnlineRL-10:DQN, OnlineRL-11:DoubleDQN, OnlineRL-1:TD3} but also from continued data collection~\citep{OnlineRL-2:SAC}, which progressively enlarges the state-action coverage of the replay buffer. Nevertheless, standard one-step bootstrapping for critic learning remains susceptible to biases induced by compounding function approximation errors. Consequently, multi-step value learning approaches have been studied as a means to balance the low variance of one-step bootstrapping with the reduced bias of Monte Carlo returns. By interpolating between these two extremes, multi-step methods provide more reliable target values for critic learning~\citep{OnlineRL-MultiStep-0:Treebackup, OnlineRL-MultiStep-3:HQL, OnlineRL-MultiStep-4:Retrace, OnlineRL-MultiStep-1:PQL, OnlineRL-MultiStep-5:ACER, OnlineRL-MultiStep-6:alpha-trace, OnlineRL-MultiStep-7:V-trace, OnlineRL-MultiStep-8:GAE}.

Despite its advantages, multi-step value estimation has remained underexplored in offline RL due to the inherent off-policyness of the data and the difficulty of correcting it in multi-step settings. Specifically, in one-step temporal difference (TD), the action-value target for a target policy $\pi$
 is given by  $Q_{\mathrm{target}}(s,a)=r(s,a) + \gamma \mathbb{E}_{a'\sim \pi}[Q(s',a')]$ for a transition $(s,a,r(s,a),s')$. This formulation does not require off-policy correction, even if the action $a$
 was drawn from a behavior policy, because $a$
 is given  for action-value computation. In the multi-step case, however, subsequent rewards depend on actions sequentially drawn from the behavior policy, necessitating off-policy correction to estimate the target value for $\pi$. The most common approach is importance sampling (IS), which requires knowledge of the ratio between the target and behavior densities. In offline RL, however, this ratio is typically inaccessible due to the unavailability of the behavior policy density. This challenge hinders the adoption of multi-step estimation in offline settings, where one-step TD remains the predominant approach \citep{offRL-AR-1:TD3+BC, offRL-Diff-1:DiffusionQL, offRL-Flow-1:FQL}.

In this paper, we tackle corrected multi-step value estimation in offline settings, going beyond the predominant one-step TD learning to exploit the multifaceted benefits of multi-step estimation. To this end, we adopt Retrace($\lambda$) \citep{OnlineRL-MultiStep-4:Retrace}, a robust online off-policy multi-step action-value estimator, as our backbone. Our key idea to overcome the unavailability of the importance sampling ratio is to introduce a conditional density ratio estimator. This estimator can be learned using a binary cross-entropy loss solely with samples from the behavior and target policies, bypassing the need for explicit density values. 
The resulting critic learning algorithm, Q-trace, uses this estimator for off-policyness correction and enables a flexible bias-variance trade-off.
However, corrected multi-step critic learning alone may not be sufficient in offline RL, which suffers from the value overestimation of out-of-distribution (OOD) actions resulting from the limited coverage of the dataset and the lack of value correction mechanisms through environmental interactions \citep{offRL-all-1:Levine_survey, offRL-all-2:BatchRL,offRL-SC-3:BCQ}.
We show that, as the backup depth of the corrected multi-step target increases, the worst-case contribution of critic errors can decrease for in-distribution actions, but not for potential OOD actions of the target policy, from which the target still bootstraps.
Hence, using the same density ratio estimator, obtained as a component of the correction, to test whether an action is OOD in a pointwise manner, we introduce two OOD action handling techniques: pointwise critic penalization required for stable multi-step value accumulation, and a novel rejection sampling for filtering out OOD candidate actions.
Experimental results show that these techniques are effective and that FQT, which combines them with Q-trace, achieves superior performance across diverse offline RL tasks.

The contributions of this paper are summarized as follows: 

$\vcenter{\hbox{\scalebox{0.6}{$\bullet$}}}$ We propose Q-trace, an offline multi-step critic learning method with the capability of bias-variance trade-off beyond the predominant one-step TD learning for offline RL, using a conditional density ratio estimator learned only with samples from the behavior and target policies for off-policy correction.\\
$\vcenter{\hbox{\scalebox{0.6}{$\bullet$}}}$ We analyze the worst-case contribution of critic errors to the corrected multi-step target, and show that it can decrease with the backup depth for in-distribution actions but not for OOD actions, which suggests that corrected multi-step critic learning alone may not be sufficient in offline RL.\\
$\vcenter{\hbox{\scalebox{0.6}{$\bullet$}}}$ We propose effective OOD action handling techniques, critic penalization and rejection sampling, which use the same density ratio estimator to test whether an action is OOD or not for a given state.\\
$\vcenter{\hbox{\scalebox{0.6}{$\bullet$}}}$ We propose FQT by integrating Q-trace and the density-ratio-based OOD action handling techniques with flow-based policies, demonstrating the performance gains of moving beyond the predominant one-step critic learning in offline RL.


\section{Preliminaries}
\label{section-2:preliminaries}

\paragraph{Reinforcement Learning}
A Markov Decision Process (MDP) is defined by a tuple $\mathcal{M}=\left(\mathcal{S}, \mathcal{A}, P, d_0, r, \gamma\right)$, where $\mathcal{S}$ denotes the state space, $\mathcal{A}$ is the action space, $P\left(s'|s,a\right):\mathcal{S}\times\mathcal{A}\mapsto\Delta\left(\mathcal{S}\right)$ is the transition dynamics, $d_0$ is the initial state distribution, $r(s,a):\mathcal{S}\times\mathcal{A}\mapsto\mathbb{R}$ is the reward function, and $\gamma\in(0,1)$ is the discount factor \citep{OnlineRL-9:Puterman}. 
The goal of RL is to find a policy $\pi(a|s):\mathcal{S}\mapsto\Delta\left(\mathcal{A}\right)$ that maximizes the expected discounted return $J(\pi)=\mathbb{E}_{\pi}\left[\sum_{t=0}^{\infty}\gamma^tr(s_t,a_t)|d_0,P\right]$. 
For a policy $\pi$, the action value function is defined as $Q^{\pi}(s,a)=\mathbb{E}_{\pi}\left[\sum_{t=0}^{\infty}\gamma^tr(s_t,a_t)|s_0=s,a_0=a\right]$, which is typically used as a critic for actor, i.e., policy improvement.

A common approach to estimate $Q^{\pi}$ is to iteratively apply the Bellman operator to $Q(s,a)$, i.e., $\mathcal{T}^{\pi}Q(s,a)=r(s,a)+\gamma\mathbb{E}_{s'\sim P(\cdot\mid s,a), a'\sim\pi(\cdot\mid s')}\left[Q(s',a')\right]$, which corresponds to one-step bootstrapping. Alternatively, Monte Carlo (MC) returns can be used to learn the value function  based on the law of large numbers without bootstrapping.  However, each of these two methods  has its own limitation. Specifically, one-step bootstrapping suffers from biases due to function approximation and bootstrapping errors. On the other hand, MC-based estimation is  unbiased but exhibits high variance.  
Both excessive bias and high variance can adversely affect policy improvement, necessitating a careful bias-variance trade-off \citep{OnlineRL-4:Sutton}.

\paragraph{Multi-Step Value Learning}
Multi-step value learning  is an effective approach to address the aforementioned bias-variance trade-off in value estimation \citep{OnlineRL-MultiStep-3:HQL, OnlineRL-MultiStep-5:ACER, OnlineRL-MultiStep-6:alpha-trace, OnlineRL-MultiStep-7:V-trace, OnlineRL-MultiStep-8:GAE}. In particular, several {off-policy} RL approaches have been proposed to learn value functions from trajectories generated by a behavior policy $\beta$ different from the target policy $\pi$ under evaluation.

{\em Uncorrected value estimates:}  A simple way to off-policy multi-step value estimation is to directly use trajectories generated by the behavior policy $\beta$ to construct \textit{uncorrected} $n$-step returns, which are defined by $\mathcal{T}_{n}^{\pi,\beta}Q(s_t,a_t)=\mathbb{E}_{\beta}\left[\sum_{h=0}^{n-1}\gamma^hr_{t+h}\right]+\gamma^{n}\mathbb{E}_{\pi}\left[Q(s_{t+n},a_{t+n})\right]$. The associated $\lambda$-return, $\mathcal{T}_{\lambda}^{\pi,\beta}Q(s_t,a_t)=(1-\lambda)\sum_{n\geq 1}\lambda^{n-1}\mathcal{T}_{n}^{\pi,\beta}Q(s_t,a_t)$, can be used as the target for value learning \citep{OnlineRL-MultiStep-1:PQL}. Since this target does not account for the discrepancy between the behavior and target policies, the resulting operator converges to the biased action value function $Q^{\lambda \beta + (1-\lambda)\pi}$ \citep{OnlineRL-MultiStep-3:HQL, OnlineRL-MultiStep-2:Revisit_PQL}. Note that in the {on-policy} case of $\beta=\pi$, the learned value function reduces to desired $Q^{\pi}$, whereas in the {off-policy} case the learned value function becomes biased as the target policy $\pi$ deviates  from the behavior policy $\beta$.

{\em Per-decision importance sampling correction:} The most common approach to correct the off-policyness in multi-step value estimation is to use importance sampling. The return $G_t = \sum_{h\ge 0} \gamma^h r_{t+h}$ is a function of the whole trajectory $\tau=(s_t,a_t,r_t,s_{t+1},\cdots)$, and the importance sampling yields its expectation under $\pi$ as 
\begin{equation}  \label{eq:perdecision}\mathbb{E}_{\pi}\left[G_t\right]\stackrel{(a)}{=}\mathbb{E}_{\tau\sim\beta}\left[\left(\sum_{h\geq0}\gamma^h r_{t+h}\right)\frac{d^{\pi}(\tau)}{d^{\beta}(\tau)}\right]\stackrel{(b)}{=}\mathbb{E}_{\beta}\left[\sum_{h\geq0}\gamma^h\left(\prod_{k=1}^{h}\frac{\pi(a_{t+k}|s_{t+k})}{\beta(a_{t+k}|s_{t+k})}\right)r_{t+h}\right],
\end{equation}
where $d^{\pi}(\tau)$ and $d^{\beta}(\tau)$ are the state-action distributions of $\pi$ and $\beta$, respectively. Step (a) is by simply applying the law of expectations and importance sampling. Per-decision correction converts this expectation into the form of the last term in eq.~(\ref{eq:perdecision}) with Step (b) based on the linearity of expectation and the fact that $r_{t+h}$ does not depend on the trajectory segment after time step $h$ \citep{OnlineRL-MultiStep-0:Treebackup}.  This per-decision correction forms the basis of current multi-step off-policy correction methods based on importance sampling~\citep{OnlineRL-MultiStep-4:Retrace, OnlineRL-MultiStep-7:V-trace}. In the case of episodic MC with episode length $T$, the above per-decision multi-step target can easily be implemented by applying the following recursion backward in time from the end of the episode, i.e., $t=T-1,T-2,\cdots$ with initial $Q_{\mathrm{target}}=0$:
\begin{equation}  \label{eq:MCrecursion}
Q_{\mathrm{target}} ~~\leftarrow~~ r_t + \gamma \tfrac{\pi(a_{t+1}|s_{t+1})}{\beta(a_{t+1}|s_{t+1})}Q_{\mathrm{target}}.
\end{equation}
 It is straightforward to verify the backward recursion (\ref{eq:MCrecursion}) yields the last term in eq.~(\ref{eq:perdecision}). Thus, backward recursion in time is typical in off-policy multi-step value learning.

\paragraph{Offline RL and Flow-Based Policies}
Offline RL is a paradigm where policy learning is conducted using a static dataset  $\mathcal{D}=\{(s,a,r,s')\}$  collected by unknown behavior policies $\beta$, without further environmental interactions. The central challenge in offline RL is the value overestimation of out-of-distribution (OOD) actions, i.e., those outside the support of $\beta$
 \citep{offRL-SC-3:BCQ, offRL-SC-1:SupportConstraint}. This phenomenon stems from the maximization bias in one-step Q-learning combined with the linear extrapolation behavior of MLPs used for Q function approximators outside the training distribution \citep{MLP-behavior-1:MLP_behavior, MLP-behavior-2:SEEM, offRL-CP+AR-3:PARS}. Furthermore, because offline settings lack a mechanism to correct these erroneous values with real environmental samples, this overestimation persists and degrades performance. 
 To mitigate this issue, many offline RL methods optimize the target policy $\pi$
 under an explicit or implicit constraint relative to the behavior policy  \citep{offRL-SC-3:BCQ, offRL-AR-reg-2:AWR, offRL-CP+AR-1:BRAC, offRL-CP-1:CQL}. Practically, this is achieved via a behavior-regularized actor objective \citep{offRL-AR-1:TD3+BC, offRL-SC-2:SPOT}:
\begin{align}
    \label{eq:generalActorDesign}
    \max_{\pi} ~~\left\{\mathbb{E}_{s\sim\mathcal{D}, a\sim\pi}\left[Q(s,a)\right] - \alpha\,\mathbb{E}_{s\sim\mathcal{D}}\left[D\left(\pi(\cdot|s), \beta(\cdot|s)\right)\right]\right\}, 
\end{align}
where $D$ is a divergence measure and $\alpha>0$ is a regularization coefficient.

{\em Flow-based policies:}  To model the behavior distribution using an expressive policy class, FQL~\citep{offRL-Flow-1:FQL} trains a conditional flow matching model~\citep{cnf-2:FlowMatching} on the actions in the dataset. Specifically, a velocity vector field $v_{\psi}$
 is learned by minimizing the following objective:
\begin{align}
    \label{eq-preliminary-6:Flow_BC_objective}
    \min_{\psi}\; \mathbb{E}_{(s,a)\sim\mathcal{D}, z\sim\mathcal{N}(0,I), u\sim\text{Unif}([0,1])}\left[\|v_{\psi}(\tilde{a}_u;s,u) - (a-z)\|_2^2\right],
\end{align}
where $\tilde{a}_u=(1-u)z +ua$. The learned model induces a behavior-cloning (BC) flow policy $\beta_{\psi}(\cdot|s)$ for the behavior policy $\beta$. Following the behavior-regularized actor principle, the flow-based actor $\pi_\theta$
 is then optimized as follows \citep{offRL-Flow-1:FQL}:
\begin{align}
    \label{eq-method-4:FQL_objective}
    \max_{\pi_{\theta}} \left\{\mathbb{E}_{s\sim\mathcal{D},a\sim\pi_{\theta}}\left[Q_{\phi}(s,a)\right]-\alpha\,\mathbb{E}_{s\sim\mathcal{D},z\sim\mathcal{N}(0,I)}\left[\|a_{\theta}(s,z)-a_{\psi}(s,z)\|_2^2\right]\right\},
\end{align}
where $a_{\theta}(s,z)$ and $a_{\psi}(s,z)$ denote the actions generated by $\pi_{\theta}$ and $\beta_{\psi}$ for a given $(s,z)$, respectively.


\section{Method: Flow Q-trace}
\label{section-3:method}

\subsection{Q-trace via Conditional Density Ratio Estimation}
\label{section-3-1:Q-trace}

\paragraph{Motivation}
To motivate our development, consider the following TD loss for one-step Q learning for offline critic learning \citep{offRL-AR-1:TD3+BC, offRL-Diff-1:DiffusionQL, offRL-Flow-1:FQL}, where $\mathcal{D}$ is collected by the behavior policy $\beta$:
\begin{equation}  \label{eq:1TDtarget}
L_{TD}(\phi) = \mathbb{E}_{(s,a,s') \sim \mathcal{D}} [(r(s,a) + \gamma \mathbb{E}_{a'\sim \pi}[Q_{\bar{\phi}}(s',a')] - Q_\phi(s,a))^2],
\end{equation}
where $Q_{\phi}(s,a)$ is a parameterized Q-function and $Q_{\bar{\phi}}(s,a)$ is a target network. The bootstrapping expectation term $\mathbb{E}_{a'\sim \pi}[Q_{\bar{\phi}}(s',a')]$ is replaced with the sample mean with sample(s) $a'\sim \pi(\cdot|s')$ or with $\max_{a'}[Q_{\bar{\phi}}(s',a')]$ in discrete cases. Note that off-policy correction is not required in eq. (\ref{eq:1TDtarget}) since $a'$ directly follows the target policy. 
However, the impact of a potential OOD action $a'$ used as the bootstrapping index invoking an inaccurate value $Q_{\bar{\phi}}(s',a')$ is critical because its value is added just with one step discount. In the $n$-step TD case, on the other hand, we have
\begin{equation}  \label{eq:nstepreturn}
Q_{\mathrm{target}} = \mathrm{Correct}[r(s_0,a_0) + \gamma r(s_1,a_1) + \cdots + \gamma^{n-1}r(s_{n-1},a_{n-1}) + \gamma^n \mathbb{E}_{a_n\sim\pi}[Q_{\bar{\phi}}(s_n,a_n)]],
\end{equation}
where $(s_0,a_0,s_1,\cdots,s_{n-1},a_{n-1},s_n) \sim \beta$ and $\mathrm{Correct}[\cdot]$ means off-policy correction (based on the per-decision IS correction). Since $a_1,\cdots,a_{n-1}$ are drawn from $\beta$ (even though $a_0$ is considered given for Q-value computation), off-policy correction is now required.  However,  the impact of inaccurate value bootstrapping with a potential OOD action $a_n$ is reduced by $n$-step discount on average, as long as $\beta$ covers the actions of $\pi$ along the sub-trajectory, and we have a significant portion of sample reward sum in the target. Thus, multi-step value estimation provides not only reduced biases  but also an opportunity to mitigate the impact of inaccurate OOD action values on bootstrapping. 

However, there are two key issues in off-policy multi-step value estimation. One is the breakdown of reward accumulation from behind when the importance sampling ratio becomes near zero for some step $t$, as seen in eq.~(\ref{eq:MCrecursion}). 
The other is that the per-decision correction term $\prod_{k=1}^h\tfrac{\pi(a_{t+k}|s_{t+k})}{\beta(a_{t+k}|s_{t+k})}$ in eq.~(\ref{eq:perdecision}) can have a large varying range due to the multiplicative nature, possibly yielding large variance in estimation.
Retrace($\lambda$) \citep{OnlineRL-MultiStep-4:Retrace} effectively solves these two issues by applying the following backward-in-time recursion for  target value computation:
{\small
\begin{align}        \label{eq1:Recursion_Retrace}
        Q_{\mathrm{target}}(s_t,a_t)=r_t+\gamma\left\{\mathbb{E}_{a'_{t+1}\sim \pi}\left[Q(s_{t+1},a'_{t+1})\right]+c_{t+1}\left(Q_{\mathrm{target}}(s_{t+1},a_{t+1})-Q(s_{t+1},a_{t+1})\right)\right\},
    \end{align}
}where $c_{t+k}(s,a)=\lambda\min\left(1,~\tfrac{\pi(a_{t+k}|s_{t+k})}{\beta(a_{t+k}|s_{t+k})}\right)$ with $\prod_{k=1}^{0}c_{t+k}=1$, and $\lambda\in[0,1]$ is a trace-decay parameter that controls the bias-variance trade-off. 
The key idea is  to construct the trace coefficient by clipping the importance sampling below one and to mix bootstrapping and Monte-Carlo reward accumulation. 
This clipping controls the potentially large variance induced by multiplicative importance weights, and, even when $c_{t+1}=0$, the backward reward accumulation still continues with the bootstrapping term $\mathbb{E}_{a'_{t+1}\sim \pi}[Q(s_{t+1},a'_{t+1})]$.
Furthermore, one can define the following Retrace($\lambda$) operator \citep{OnlineRL-MultiStep-4:Retrace}, which theoretically represents the Retrace($\lambda$) target without recursion form:  
{\footnotesize
\begin{align}  \label{eq:retraceOperator}  \mathcal{R}_{\lambda}^{\pi,\beta}Q(s_t,a_t)&=Q(s_t,a_t) + \mathbb{E}_{\beta}\left[\sum_{h\geq0}\gamma^h\left(\prod_{k=1}^{h}c_{t+k}\right)\left(r_{t+h}+\gamma\mathbb{E}_{\pi}\left[Q(s_{t+h+1},\cdot)\right]-Q(s_{t+h},a_{t+h})\right)\right].
\end{align}
}Then, this operator is a $\gamma$-contraction and its fixed point is given by $Q^{\pi}$ independently of $\lambda$ \citep{OnlineRL-MultiStep-4:Retrace}, providing theoretical support of using Retrace($\lambda$). In this way, Retrace($\lambda$) provides a strong basis for off-policy multi-step action value estimation.

\paragraph{Offline Importance Sampling Ratio}
Retrace($\lambda$) as a multi-step value estimator provides the desired bias-variance trade-off mechanism for better target computation. 
Furthermore, in the offline case, the bootstrapped value at the dataset action $a_{t+1}$ is partially replaced by the subsequent accumulated rewards, whereas a possible OOD action $a'_{t+1}\sim \pi(\cdot|s_{t+1})$ still enters the target through one-step bootstrapping, unlike in the direct $n$-step return (\ref{eq:nstepreturn}).
However, this trade-off is inevitable to prevent the reward accumulation breakdown in the off-policy setting.
We adopt Retrace($\lambda$) as the basis for our offline multi-step value estimator design.

The main hurdle in constructing  multi-step offline value estimator is the unavailability of the density ratio $\tfrac{\pi(a_t|s_t)}{\beta(a_t|s_t)}$. This ratio is essential for off-policy correction and its absence has been the primary reason for the prevalence of one-step TD learning in offline critic acquisition. Note that learning $\beta$ from a complicated dataset is difficult although there exist some works approximating $\beta$ with evidence lower bound (ELBO) \citep{offRL-SC-2:SPOT, offRL-CP-3:EPQ}. Furthermore,  the density evaluation required for both target and behavior policies is  challenging  in expressive policies such as recent diffusion-based or flow-based policies.

To circumvent this difficulty, inspired by \citet{DensityEstimate-1:DRE_sugiyama, DensityEstimate-2:GAN, DensityEstimate-3:GAIL, limits-robust-3:RIME, DensityEstimate-4:DAC, DensityEstimate-5:DASCO},  we introduce a conditional density ratio that can yield the desired importance sampling ratio as follows: 
\begin{equation}
\Gamma(s,a) := \tfrac{\pi(a|s)}{\pi(a|s)+\beta(a|s)}.
\end{equation}
We parameterize this ratio function with parameter $w$ as $\Gamma_w$ and learn this function with the following binary cross-entropy (BCE) loss:
\begin{align}    \label{eq2:BCEloss_CDRestimator}
    \min_w ~L(\Gamma_w) = \min_w \left\{-\mathbb{E}_{s\sim\mathcal{D}}\left[\mathbb{E}_{a\sim\pi}\left[\log \Gamma_w(s,a)\right] + \mathbb{E}_{a\sim\beta}\left[\log(1-\Gamma_w(s,a))\right]\right]\right\}.
\end{align}
Indeed, we can easily show that the optimal solution of eq. (\ref{eq2:BCEloss_CDRestimator}) is the desired ratio as stated in the following lemma:

\begin{restatable}{lemma}{CDREstimator}    \label{theorem2:CDR_estimator}
    For any dataset state $s$ and action $a$ with $\pi(a|s)+\beta(a|s)>0$, the conditional density ratio estimator $\Gamma_w$ trained by eq.~(\ref{eq2:BCEloss_CDRestimator}) has the following optimal solution: $        \Gamma_w^*(s,a)=\frac{\pi(a|s)}{\pi(a|s)+\beta(a|s)}$.
\end{restatable}

The key advantage of this approach is that we do not need the densities $\pi$ and $\beta$ but only require samples from $\pi$ and $\beta$, which can easily be obtained for most policy classes, to learn $\Gamma_w$ via eq.  (\ref{eq2:BCEloss_CDRestimator}).  Then, from the optimal ratio function $\Gamma_w^*$, we can obtain the desired importance sampling ratio as 
    \begin{align} \label{eq:ISRDRF}
    \frac{\pi(a|s)}{\beta(a|s)} = \frac{\Gamma_w^*(s,a)}{1-\Gamma_w^*(s,a)}
    \end{align}
and  use this to obtain the trace coefficient  after clipping, i.e., $c(s,a)=\lambda \min(1, \tfrac{\Gamma^*_w(s,a)}{1-\Gamma^*_w(s,a)})$. 
In practice, we use the learned $\Gamma_w$, which gives the estimated ratio $\hat\rho=\Gamma_w/(1-\Gamma_w)$ and the estimated trace coefficient $\hat c(s,a)=\lambda\min(1,\hat\rho(s,a))$ in place of $c(s,a)$.
We name this offline multi-step critic learning method \textbf{Q-trace}, which computes the Retrace($\lambda$) target~(\ref{eq:retraceOperator}) with the importance sampling ratio~(\ref{eq:ISRDRF}) obtained from $\Gamma_w$ trained by (\ref{eq2:BCEloss_CDRestimator}).

\begin{restatable}{proposition}{RetraceEstimatedRatios}\label{prop:retrace_robustness}
Let $\hat\rho\ge0$ estimate $\rho=\pi/\beta$ on $\mathrm{supp}(\beta)$, which is the support of $\beta$. Let $\hat{\mathcal{R}}$ be the Retrace($\lambda$) operator in~(\ref{eq:retraceOperator}) with $\hat c=\lambda\min(1,\hat\rho)$.
(i) $Q^\pi$ is a fixed point of $\hat{\mathcal{R}}$ for every $\hat\rho$.
(ii) If $\hat{c}=\lambda\min(1,\hat{\rho})\leq\rho$ on $\mathrm{supp}(\beta)$, then $\hat{\mathcal{R}}$ is a $\gamma$-contraction with unique fixed point $Q^\pi$.
\end{restatable}

Proposition~\ref{prop:retrace_robustness} gives a contraction condition for the ratio estimate $\hat\rho$ obtained from $\Gamma_w$. Clipping $\hat\rho$ and reducing $\lambda$ can help keep the estimated trace coefficient $\hat c$ below the true ratio $\pi/\beta$, even when $\hat\rho$ overestimates it. With the optimal estimator $\Gamma_w^*$, we have $\hat\rho=\rho$ and hence $\hat c\le\rho$.

Now we examine how the Retrace($\lambda$) target~(\ref{eq:retraceOperator}) behaves in the offline RL setting to gain insights into the offline overestimation issue.  

\begin{restatable}{proposition}{AnalysisRetraceRecursion}    \label{theorem2:Analysis_Retrace_Recursion}
For a given dataset state $s$, we partition the action space $\mathcal{A}$ into three disjoint subsets: $\mathcal{A}_{\beta(\cdot|s)}^{\text{OOD}}=\{a:\beta(a|s)=0\}$, $\mathcal{A}_{\beta(\cdot|s)}^{\text{non-clipped}}=\{a:\beta(a|s)>0,\tfrac{\pi(a|s)}{\beta(a|s)}\leq1\}$, and $\mathcal{A}_{\beta(\cdot|s)}^{\text{clipped}}=\{a:\beta(a|s)>0,\tfrac{\pi(a|s)}{\beta(a|s)}>1\}$, where the latter two are the sets of actions whose importance sampling ratios are not clipped and clipped by the trace coefficient $c(s,a)=\lambda\min\left(1,\pi(a|s)/\beta(a|s)\right)$, respectively.   Then, the Retrace($\lambda$) target (\ref{eq:retraceOperator}) represented in a recursion form can be written as
\begin{align}        \label{eq1:Extended_Recursion_Retrace}        &\mathcal{R}_{\lambda}^{\pi,\beta}Q(s_t,a_t) = r(s_t,a_t) +\gamma\mathbb{E}_{s_{t+1}\sim P(\cdot|s_t,a_t)}\Big[\int_{a\in\mathcal{A}_{\beta(\cdot|s_{t+1})}^{\text{OOD}}}\pi(a|s_{t+1})Q(s_{t+1},a)\;da \nonumber\\   &~+ \int_{a\in \mathcal{A}_{\beta(\cdot|s_{t+1})}^{\text{non-clipped}}}\pi(a|s_{t+1})\left(\left(1-\lambda\right)Q(s_{t+1},a)+\lambda\mathcal{R}_{\lambda}^{\pi,\beta}Q(s_{t+1},a)\right) da \\
&~+ \int_{a\in \mathcal{A}_{\beta(\cdot|s_{t+1})}^{\text{clipped}}}\pi(a|s_{t+1})\left(\left(1-\lambda\frac{\beta(a|s_{t+1})}{\pi(a|s_{t+1})}\right)Q(s_{t+1},a)+\lambda\frac{\beta(a|s_{t+1})}{\pi(a|s_{t+1})}\mathcal{R}_{\lambda}^{\pi,\beta}Q(s_{t+1},a)\right) da \Big]. \nonumber
\end{align}
\end{restatable}

\begin{restatable}{proposition}{RetraceEstimatedErrorWeights}\label{prop:estimated_trace_support_sensitivity}
Let $\hat\rho\ge0$ estimate $\rho=\pi/\beta$ on $\mathrm{supp}(\beta)$.
Let $\hat{\mathcal{R}}_\ell$ be the expected depth-$\ell$ Retrace($\lambda$) operator with $\hat{c}=\lambda\min(1,\hat{\rho})$.
At depth one, $\hat{\mathcal{R}}_1=\mathcal{T}^\pi$ is the one-step Bellman operator.
At infinite depth, $\hat{\mathcal{R}}_\infty$ is the Retrace($\lambda$) operator with $\hat c=\lambda\min(1,\hat\rho)$.
Suppose $\hat c\le\rho$ on $\mathrm{supp}(\beta)$.
Let $\varepsilon_{\mathrm{ID}}$ and $\varepsilon_{\mathrm{OOD}}$ bound $|Q(s,b)-Q^\pi(s,b)|$ on in-distribution state-action pairs with $\beta(b|s)>0$ and out-of-distribution ones with $\beta(b|s)=0$, respectively. For any $(s,a)$ and $\ell\ge1$, the nonnegative weights $\hat w_{\mathrm{ID},\ell}$ and $\hat w_{\mathrm{OOD},\ell}$ at depth $\ell$ give the following bound:
\begin{align*}
    |\hat{\mathcal{R}}_\ell Q(s,a)-Q^\pi(s,a)|\le\hat w_{\mathrm{ID},\ell}(s,a)\varepsilon_{\mathrm{ID}}+\hat w_{\mathrm{OOD},\ell}(s,a)\varepsilon_{\mathrm{OOD}}.
\end{align*}
The in-distribution weight $\hat w_{\mathrm{ID},\ell}$ is nonincreasing and the out-of-distribution weight $\hat w_{\mathrm{OOD},\ell}$ is nondecreasing with depth $\ell$, respectively. In particular, for every $\ell\ge2$,
\begin{align*}
    \hat w_{\mathrm{ID},\ell}(s,a)\le\hat w_{\mathrm{ID},1}(s,a)-\gamma(1-\gamma)\mathbb{E}_{s',a'}[\hat c(s',a')]\le\hat w_{\mathrm{ID},1}(s,a),\quad s'\sim P(\cdot|s,a),\,a'\sim\beta(\cdot|s').
\end{align*}
In other words, the depth-$\ell$ Retrace($\lambda$) with $\hat{\rho}$ can reduce the worst-case contribution of critic errors on in-distribution state-action pairs compared with one-step TD.
\end{restatable}

Proposition~\ref{theorem2:Analysis_Retrace_Recursion} shows that  under the Retrace($\lambda$) backward recursion, the actor actions $a\sim\pi(\cdot|s_{t+1})$ within the support of the behavior policy are learned through a convex combination of one-step bootstrapping and the  next-step Retrace target accumulating the rewards from behind, whereas the target still relies on potentially inaccurate bootstrapped Q-values for OOD actions.
Proposition~\ref{prop:estimated_trace_support_sensitivity} shows that increasing the backup depth $\ell$ of the Retrace($\lambda$) target can reduce the worst-case contribution of critic estimation errors on in-distribution (ID) state-action pairs when the estimated trace coefficients are at most the true density ratios on the support.
If the learned policy $\pi$ generates only in-distribution actions, the OOD error bound term can be ignored, so a smaller ID weight yields a tighter worst-case target error bound than one-step TD for $\varepsilon_{\mathrm{ID}}>0$.
More generally, the depth-$\ell$ critic error bound is no larger than the one-step bound when $\pi$ assigns a sufficiently small probability to OOD actions.
This motivates the explicit OOD action handling described in the following section.

\subsection{Penalizing OOD Actions}
Propositions~\ref{theorem2:Analysis_Retrace_Recursion} and~\ref{prop:estimated_trace_support_sensitivity} reveal that, in the offline RL setting, the benefits of multi-step critic learning can be undermined by bootstrapping with inaccurate Q-values of OOD actions.
To address this issue, one can use the behavior-regularized actor optimization objective~(\ref{eq:generalActorDesign}) in general or (\ref{eq-method-4:FQL_objective}) in the case of flow-based policies. However, recent studies  show that the behavior-regularized actor design ~(\ref{eq-method-4:FQL_objective}) alone cannot fully eliminate OOD action sampling \citep{offRL-Flow-3:FAC}.  Therefore, in offline RL, it is  desirable to train the critic so that such OOD actions are penalized, thereby discouraging the actor from selecting such actions. 
Our key idea for such penalization is again to exploit the density ratio function, as explained in the following lemmas. 

\begin{restatable}{lemma}{CDREstimatorDetectsOOD}
\label{theorem2:CDR_estimator_detects_OOD}
    For any $(s,a)$ with $\pi(a|s)>0$,  $\Gamma_w^*(s,a)$ monotonically increases to one as $\beta(a|s)\downarrow 0$, and for an OOD action $a$ with $\beta(a|s)=0$, we have 
    $\Gamma_w^*(s,a)=\tfrac{\pi(a|s)}{\pi(a|s)+\beta(a|s)}=\frac{\pi(a|s)}{\pi(a|s)}=1$.
\end{restatable}

\begin{restatable}{lemma}{OODMarginDetection}
\label{lemma:gamma_margin}
Let $0<\zeta\le1$. At a dataset state $s$, suppose that $\lvert\Gamma_w(s,a)-\Gamma_w^*(s,a)\rvert\le 1-\zeta$ whenever $\beta(a|s)=0<\pi(a|s)$. Then the test $\Gamma_w(s,a)\ge\zeta$ identifies all OOD actions proposed by $\pi(\cdot|s)$.
\end{restatable}

Lemma \ref{theorem2:CDR_estimator_detects_OOD} states that we can determine whether an action $a$ is OOD for a given state $s$ or not, based on $\Gamma_w^*(s,a)$. 
Since the learned $\Gamma_w$ is not perfect, Lemma~\ref{lemma:gamma_margin} shows that we need a sufficient margin to test if $\Gamma_w(s,a) ~\substack{\ge \\ <}~ 1 -\epsilon =: \zeta$ for some small $\epsilon > 0$. 
A larger margin makes the test more robust to estimation errors of $\Gamma_w$ on OOD actions, although it also identifies in-distribution actions that are rarely chosen by $\beta$ relative to $\pi$ as OOD.
Thus, our ratio function $\Gamma_w$ provides not only an estimate of the importance sampling ratio required for off-policy correction but also an effective mechanism to identify OOD actions for a given state in a pointwise manner.

One way to correct the overestimation problem at OOD actions is to apply penalization to OOD action values, which we call Penalizing OOD Actions (\textbf{POA}). 
To this end, our OOD test based on $\Gamma_w$ can be incorporated directly into the critic learning loss as 
\begin{align}
    \label{eq1:Flow_Q_trace_with_POA}
    \min_{Q_\phi}\, \mathbb{E}_{(s_t,a_t)\sim\mathcal{D}}&\Big[\eta\,\mathbb{E}_{a\sim\pi(\cdot|s_{t})}\left[\mathrm{1}_{\{\Gamma_w(s_{t},a)\ge \zeta\}} Q_\phi(s_{t},a)\right] + \left(Q_\phi(s_t,a_t) - \mathcal{R}_{\lambda}^{\pi,\beta}Q(s_t,a_t)\right)^2\Big],
\end{align}
where $\eta>0$ controls the strength of penalization, and $\mathrm{1}_{\{\Gamma_w(s,a)\ge\zeta\}}$ is the indicator function, which is $1$ if $\Gamma_w(s,a)\ge \zeta$, or $0$ otherwise. 
In  (\ref{eq1:Flow_Q_trace_with_POA}), $s_t$ is sampled from the dataset. For in-distribution action $a_t$, the Q target is obtained as the Retrace($\lambda$) target. In addition, we sample $a$ from $\pi(\cdot|s_t)$. 
If $\Gamma_w(s_t,a)\ge\zeta$, we conditionally add  $Q_\phi(s_{t},a)$ with weighting factor $\eta$ in the loss so that the Q value at OOD $a$ is suppressed. 
The critic loss~(\ref{eq1:Flow_Q_trace_with_POA}) corresponds to Q-trace equipped with POA.   
Regarding the critic learning, we have the following theoretical results:

\begin{restatable}{theorem}{POAOperator}
    \label{theorem3:POA_operator}
    In a tabular setting, consider the proposed critic loss~(\ref{eq1:Flow_Q_trace_with_POA}) with $\eta>0$, and $\zeta\in(0,1]$. Let $d^{\mathcal{D}}$ denote the dataset state distribution. 
    At a dataset state $s$ with $d^{\mathcal{D}}(s)>0$, assume $\Gamma_w(s,a)\ge\zeta$ whenever $\beta(a|s)=0<\pi(a|s)$.
    The following hold at a state-action pair $(s,a)$:

    (i) If $\beta(a|s)>0$, the loss is uniquely minimized at $Q_\phi(s,a)=\mathcal{R}_\lambda^{\pi,\beta}Q(s,a)-\frac{\eta\,\pi(a|s)}{2\beta(a|s)}\mathrm{1}_{\{\Gamma_w(s,a)\ge\zeta\}}$.
    
    (ii) If $\beta(a|s)=0<\pi(a|s)$, a critic gradient step of size $\nu$ decreases $Q_\phi(s,a)$ by $\nu d^{\mathcal{D}}(s)\eta\pi(a|s)$.

    (iii) If $\beta(a|s)=\pi(a|s)=0$, the loss is independent of $Q_\phi(s,a)$.
\end{restatable}

\begin{restatable}{theorem}{POAprovidesSCPolicy}    \label{theorem3:definition_Support_Constrained_Policy}

Let $J_k$ be the actor objective~(\ref{eq:generalActorDesign}) with critic $Q_k$, $D\ge0$, and $D(\beta,\beta)=0$, and let the initial critic $Q_0$ be finite.
At update round $k$, choose $\pi_k$ from the unrestricted tabular policy class with $J_k(\pi_k)\ge\sup_\pi J_k(\pi)-\epsilon$, where $\epsilon\ge0$ is independent of $k$.
Update $Q_k$ to $Q_{k+1}$ by taking one critic gradient step of size $\nu>0$ on the proposed critic loss~(\ref{eq1:Flow_Q_trace_with_POA}) under $\pi_k$.
If (i) the assumptions of Theorem~\ref{theorem3:POA_operator} hold and (ii) there is a finite constant $\Delta$ such that $|Q_k(s,a)|\le\Delta$ for all $k$ and all in-distribution state-action pairs $(s,a)$ with $\beta(a|s)>0$, then
\begin{align*}
    \lim_{k\to\infty}\sum_{a:\beta(a|s)=0}\pi_k(a|s)=0 \qquad\text{for all states }s\text{ with }d^{\mathcal{D}}(s)>0.
\end{align*}
\end{restatable}

Theorem~\ref{theorem3:definition_Support_Constrained_Policy} shows that, in the tabular setting, the actor's probability of proposing OOD actions under the proposed critic loss~(\ref{eq1:Flow_Q_trace_with_POA}) tends to zero at dataset states. 
In this way, the bootstrapping part of the Retrace($\lambda$) backward recursion (\ref{eq1:Recursion_Retrace}) is less affected by overestimated Q values for potential OOD actions from $\pi$, which helps prevent the Retrace($\lambda$) backward recursion from propagating such overestimated values.
All proofs are provided in Appendix~\ref{Appedix:Theoretical_Analysis}.
In practice, although the POA loss discourages OOD action proposals during training, the learned actor may still propose OOD actions. To address this, we introduce density-ratio-based rejection sampling (DRS) at execution time, as described in the following section.

\subsection{Density Ratio based Rejection Sampling and Practical Implementation}
\label{section-3-2:practical_implementation}

\begin{algorithm}[h]
\caption{Flow Q-trace (FQT)}
\label{alg-method:our_method}
\small
\begin{algorithmic}[1]
    \Statex \textbf{Input:} Target policy $\pi_\theta$, BC flow policy $\beta_\psi$, 
critic network $Q_{\phi}$, target network $Q_{\bar{\phi}}$, conditional density ratio network $\Gamma_w$, bias-variance trade-off parameter $\lambda$, OOD identification threshold $\zeta$, dataset $\mathcal{D}$

    \State \textbf{Training:}  
    
    \For{each iteration}
        \State Sample $(s_t,a_t,r_t,s_{t+1},\ldots,r_{t+\ell-1},s_{t+\ell})\sim\mathcal{D} ~(\mbox{drawn from }\beta)$ and $a'\sim\pi_{\theta}(\cdot|s_{t+\ell})$
        
        \State $G=r_{t+\ell-1} + \gamma Q_{\bar{\phi}}(s_{t+\ell},a')$ (pure one-step bootstrap for last transitions)
        
        \For{ $i=\ell-1$ to $1$}  ~~~(Backward recursion)
       
        \State $\rho_{t+i} \leftarrow         \frac{\Gamma_w(s_{t+i},a_{t+i})}{1-\Gamma_w(s_{t+i},a_{t+i})}$
        
        \State $c_{t+i} \leftarrow \lambda \min(1, \rho_{t+i})$   
        
        \State Sample $a'\sim\pi_{\theta}(\cdot|s_{t+i})$
        \State $ G\leftarrow r_{t+i-1}+\gamma\left\{Q_{\bar{\phi}}(s_{t+i},a')+c_{t+i}\left(G-Q_{\bar{\phi}}(s_{t+i},a_{t+i})\right)\right\}$
           
        \EndFor

        \State Update $Q_{\phi}$: $ \min_{\phi}\; \mathbb{E}_{(s_t,a_t)\sim\mathcal{D}}\Big[\eta\,\mathbb{E}_{a\sim\pi_{\theta}(\cdot|s_{t})}\left[\mathrm{1}_{\{\Gamma_w(s_{t},a)\ge \zeta\}} Q_\phi(s_{t},a)\right] + \left(G-Q_\phi(s_t,a_t) \right)^2\Big]$     
        
        \State Update  $\pi_{\theta}$ and $\beta_\psi$ with eqs.~(\ref{eq-method-4:FQL_objective}) and (\ref{eq-preliminary-6:Flow_BC_objective}), respectively.
        
        \State Update $Q_{\bar{\phi}}$: ~$\bar\phi \gets \kappa\phi + (1-\kappa)\bar\phi$ with  some $\kappa \in (0,1)$    
        
        \State Update $\Gamma_w$:~ $\min_w \left\{-\mathbb{E}_{s\sim\mathcal{D}}\left[\mathbb{E}_{a\sim\pi}\left[\log \Gamma_w(s,a)\right]+\mathbb{E}_{a\sim\mathcal{D}}\left[\log(1-\Gamma_w(s,a))\right]\right]\right\}$

    \EndFor

\Statex

\State \textbf{Execution:}

    \For{$t = 0,1,2,\ldots$}
        \State Sample candidate actions $\{a_t^{(i)}\}_{i=1}^{N} \sim \pi_\theta(\cdot|s_t)$ and compute $\Gamma_t^{(i)} = \Gamma_w(s_t,a_t^{(i)})$ for $i=1,\ldots,N$
        \State Define $\mathcal{I}_{\mathrm{ID}} = \{i \in \{1,\ldots,N\} \mid \Gamma_t^{(i)} < \zeta\}$

        \If{$\mathcal{I}_{\mathrm{ID}} \neq \emptyset$}
            \State Select $i^\star = \arg\max_{i \in \mathcal{I}_{\mathrm{ID}}} Q_{\phi}(s_t,a_t^{(i)})$
        \Else
            \State Select $i^\star = \arg\min_{i \in \{1,\ldots,N\}} \Gamma_t^{(i)}$  ~~~(i.e., choose the action closest to the in-distribution region)
        \EndIf

        \State Set $a_t = a_t^{(i^\star)}$ and sample $s_{t+1} \sim P(\cdot|s_t,a_t)$
    \EndFor
    
\end{algorithmic}
\end{algorithm}
\paragraph{Density-ratio-based rejection sampling}
We leverage our density ratio estimator at execution time, which we call Density-ratio-based Rejection Sampling (\textbf{DRS}), as described in Lines 16-26 of Algorithm~\ref{alg-method:our_method}.  Similar to many generative policies, we sample multiple candidate actions but apply rejection sampling based on the density ratio estimator to ensure robust action selection. It is important to note that in general offline RL, increasing the sample size to select the action with maximum learned Q-value does not necessarily improve performance. This is because a larger sample size increases the probability of selecting an OOD action, particularly when Q-values for OOD regions are not sufficiently penalized. By incorporating rejection sampling based on the density ratio, we provide an additional safeguard against OOD actions, complementing our Q-trace with OOD penalization. 

\paragraph{Practical implementation}  
We present \textbf{Flow Q-trace (FQT)}, our offline actor-critic RL algorithm combining  Q-trace with flow-based policies and our OOD action handling techniques (POA and DRS).
Note that Q-trace can be integrated as a critic to  any offline actor via behavior-regularized actor optimization.
Its  implementation is provided in Algorithm~\ref{alg-method:our_method}. 
In summary,  we adopt the one-step flow policy as the actor and train it with a behavior-regularized actor objective~(\ref{eq-method-4:FQL_objective})~\citep{offRL-Flow-1:FQL}, where the BC flow policy for the behavior-regularized actor is learned via the conditional flow matching objective~(\ref{eq-preliminary-6:Flow_BC_objective}).
 The critic network is trained with the objective~(\ref{eq1:Flow_Q_trace_with_POA}), which augments the multi-step critic learning  with pointwise critic penalization.
The density ratio estimator $\Gamma_w$ required for multi-step off-policy correction and OOD action identification is trained using the loss~(\ref{eq2:BCEloss_CDRestimator}).



\section{Related Work}
\label{section-4:related_work}

A central challenge in offline RL is to prevent the actor from exploiting erroneous critic estimates on actions outside the support of the dataset. To prevent this, offline RL methods commonly adopt behavior-regularized actor-critic learning by regularizing the actor toward the behavior policy~\citep{offRL-AR-1:TD3+BC}, learning a conservative critic~\citep{offRL-CP-1:CQL}, or combining both~\citep{offRL-CP+AR-2:ReBRAC}. Recent works adopt expressive flow-based policies to better capture multi-modal behavior distributions. FQL~\citep{offRL-Flow-1:FQL} optimizes a one-step flow policy with behavior-regularized Q-value maximization, but its critic is still trained with the one-step TD target in~(\ref{eq:1TDtarget}). Beyond one-step critic learning, $n$-step FQL trains the critic with the $n$-step target~(\ref{eq:nstepreturn}) without the off-policy correction, and QC-FQL~\citep{offRL-MultiStep-2:QC} introduces Q-chunking, in which the critic evaluates fixed-length action sequences. Our method instead enables corrected multi-step critic learning with expressive policies by estimating conditional density ratios for the Retrace($\lambda$) target~\citep{OnlineRL-MultiStep-4:Retrace} in the offline RL setting and, with the same estimator, identifies OOD actions in a pointwise manner for critic penalization and rejection sampling. A more detailed discussion is provided in Appendix~\ref{appendix-D:MoreRelatedWorks}.

\section{Experiment}
\label{section-5:experiment}
\subsection{Experiment Setup}
\label{section-5-1:experimental_setup}

\paragraph{Benchmark}
We use OGBench task suite~\citep{bench-1:OGBench} as our benchmark, and consider the reward-based singletask variants provided by OGBench for all tasks. Specifically, we evaluate on 10 environments, consisting of 5 \texttt{navigation} environments and 5 \texttt{manipulation} environments, each of which provides 5 singletask variants. The benchmark details are provided in Appendix~\ref{Appendix-Exp-1:benchmark}.

\paragraph{Methods}
We compare our methods against BC and the three flow-policy-based baselines: FQL, $n$-step FQL, and QC-FQL. We also apply our two OOD action handling components, POA and DRS, to each baseline. Detailed hyperparameter configurations are provided in Appendix~\ref{Appendix-Exp-3:Methods}.

\paragraph{Evaluation}
All methods are trained for 1M gradient steps. We use 8 random seeds and report the mean and standard deviation of the success rate of each method.
Details are provided in Appendix~\ref{Appendix-Exp-2:Implementation_details}.

\subsection{Offline RL Results}
\label{section-5-2:offline_RL_results}

\begin{table}[t]
\centering
\caption{\textbf{Offline RL results} on 50~singletasks of OGBench.
For each task category, the results are averaged across its 5~singletasks over 8~seeds, with $\pm$ indicating the standard deviation.
We highlight the best and second-best results.
Full results are provided in Table~\ref{appendix-expriments:ogbench_full_results}.}
\label{expriments:component_analysis_results}

\renewcommand{\arraystretch}{1.1}
\setlength{\tabcolsep}{2.6pt}
\resizebox{\linewidth}{!}{
\Large
\begin{tabular}{
    l
    ccccc
    ccccc
    @{\hspace{5pt}}c
}
    \toprule

    \multicolumn{1}{c}{\textbf{Method}}
    & \multicolumn{1}{c}{\makecell[c]{\textbf{antmaze}\\\textbf{large}}}
    & \multicolumn{1}{c}{\makecell[c]{\textbf{antmaze}\\\textbf{giant}}}
    & \multicolumn{1}{c}{\makecell[c]{\textbf{humanoidmaze}\\\textbf{medium}}}
    & \multicolumn{1}{c}{\makecell[c]{\textbf{humanoidmaze}\\\textbf{large}}}
    & \multicolumn{1}{c}{\makecell[c]{\textbf{antsoccer}\\\textbf{arena}}}
    & \multicolumn{1}{c}{\makecell[c]{\textbf{cube}\\\textbf{single}}}
    & \multicolumn{1}{c}{\makecell[c]{\textbf{cube}\\\textbf{double}}}
    & \multicolumn{1}{c}{\textbf{scene}}
    & \multicolumn{1}{c}{\makecell[c]{\textbf{puzzle}\\\textbf{3x3}}}
    & \multicolumn{1}{c}{\makecell[c]{\textbf{puzzle}\\\textbf{4x4}}}
    & \multicolumn{1}{c}{\textbf{Average}}
    \\

    \midrule

    \textbf{BC}
    & 11
    & 0
    & 2
    & 1
    & 1
    & 5
    & 2
    & 5
    & 2
    & 0
    & 3 \\

    \addlinespace[2pt]
    \midrule
    \addlinespace[2pt]

    \textbf{FQL}
    & 78\normalsize{$\pm$2}
    & 10\normalsize{$\pm$5}
    & 54\normalsize{$\pm$6}
    & 4\normalsize{$\pm$1}
    & \textbf{60}\normalsize{$\pm$2}
    & 96\normalsize{$\pm$1}
    & 30\normalsize{$\pm$3}
    & 58\normalsize{$\pm$3}
    & 29\normalsize{$\pm$2}
    & 19\normalsize{$\pm$1}
    & 44 \\

    \hspace{5pt}\textbf{\tcsky{+POA}}
    & 71\normalsize{$\pm$1}
    & 15\normalsize{$\pm$2}
    & 56\normalsize{$\pm$13}
    & 12\normalsize{$\pm$4}
    & 59\normalsize{$\pm$2}
    & 98\normalsize{$\pm$1}
    & 30\normalsize{$\pm$5}
    & 57\normalsize{$\pm$1}
    & 92\normalsize{$\pm$3}
    & 20\normalsize{$\pm$1}
    & 51 \\

    \hspace{5pt}\textbf{\tcsky{+DRS}}
    & \textbf{82}\normalsize{$\pm$3}
    & 6\normalsize{$\pm$4}
    & 53\normalsize{$\pm$5}
    & 3\normalsize{$\pm$2}
    & 55\normalsize{$\pm$2}
    & 95\normalsize{$\pm$2}
    & 41\normalsize{$\pm$4}
    & 59\normalsize{$\pm$1}
    & 29\normalsize{$\pm$3}
    & 36\normalsize{$\pm$3}
    & 46 \\

    \hspace{5pt}\textbf{\tcsky{+POA\&DRS}}
    & 76\normalsize{$\pm$4}
    & 14\normalsize{$\pm$2}
    & 58\normalsize{$\pm$13}
    & 19\normalsize{$\pm$10}
    & 55\normalsize{$\pm$2}
    & 96\normalsize{$\pm$1}
    & 41\normalsize{$\pm$3}
    & 59\normalsize{$\pm$1}
    & \textbf{99}\normalsize{$\pm$1}
    & 37\normalsize{$\pm$2}
    & \textbf{55} \\

    \addlinespace[2pt]
    \midrule
    \addlinespace[2pt]

    \textbf{$n$-step FQL}
    & 76\normalsize{$\pm$3}
    & 32\normalsize{$\pm$4}
    & 81\normalsize{$\pm$6}
    & 15\normalsize{$\pm$2}
    & 30\normalsize{$\pm$2}
    & 97\normalsize{$\pm$1}
    & 9\normalsize{$\pm$2}
    & 39\normalsize{$\pm$3}
    & 58\normalsize{$\pm$3}
    & 27\normalsize{$\pm$2}
    & 47 \\

    \hspace{5pt}\textbf{\tcsky{+POA}}
    & 72\normalsize{$\pm$3}
    & 27\normalsize{$\pm$2}
    & \textbf{83}\normalsize{$\pm$5}
    & 13\normalsize{$\pm$1}
    & 20\normalsize{$\pm$2}
    & 97\normalsize{$\pm$1}
    & 13\normalsize{$\pm$2}
    & 33\normalsize{$\pm$1}
    & 59\normalsize{$\pm$3}
    & 26\normalsize{$\pm$1}
    & 44 \\

    \hspace{5pt}\textbf{\tcsky{+DRS}}
    & 77\normalsize{$\pm$2}
    & \textbf{44}\normalsize{$\pm$4}
    & 81\normalsize{$\pm$10}
    & \textbf{42}\normalsize{$\pm$3}
    & 27\normalsize{$\pm$2}
    & 95\normalsize{$\pm$1}
    & 10\normalsize{$\pm$2}
    & 37\normalsize{$\pm$3}
    & 75\normalsize{$\pm$4}
    & 33\normalsize{$\pm$4}
    & 52 \\

    \hspace{5pt}\textbf{\tcsky{+POA\&DRS}}
    & 79\normalsize{$\pm$2}
    & \textbf{40}\normalsize{$\pm$3}
    & \textbf{89}\normalsize{$\pm$7}
    & \textbf{41}\normalsize{$\pm$5}
    & 20\normalsize{$\pm$2}
    & 97\normalsize{$\pm$1}
    & 11\normalsize{$\pm$2}
    & 32\normalsize{$\pm$2}
    & 76\normalsize{$\pm$3}
    & 32\normalsize{$\pm$4}
    & 52 \\

    \addlinespace[2pt]
    \midrule
    \addlinespace[2pt]

    \textbf{QC-FQL}
    & 18\normalsize{$\pm$5}
    & 0\normalsize{$\pm$0}
    & 2\normalsize{$\pm$1}
    & 0\normalsize{$\pm$0}
    & 22\normalsize{$\pm$2}
    & 98\normalsize{$\pm$1}
    & 42\normalsize{$\pm$8}
    & \textbf{63}\normalsize{$\pm$5}
    & 53\normalsize{$\pm$2}
    & 26\normalsize{$\pm$2}
    & 33 \\

    \hspace{5pt}\textbf{\tcsky{+POA}}
    & 42\normalsize{$\pm$5}
    & 1\normalsize{$\pm$1}
    & 19\normalsize{$\pm$3}
    & 0\normalsize{$\pm$0}
    & 22\normalsize{$\pm$2}
    & \textbf{99}\normalsize{$\pm$0}
    & 44\normalsize{$\pm$3}
    & 59\normalsize{$\pm$1}
    & 61\normalsize{$\pm$2}
    & 29\normalsize{$\pm$2}
    & 38 \\

    \hspace{5pt}\textbf{\tcsky{+DRS}}
    & 24\normalsize{$\pm$5}
    & 0\normalsize{$\pm$0}
    & 3\normalsize{$\pm$2}
    & 0\normalsize{$\pm$0}
    & 27\normalsize{$\pm$3}
    & 98\normalsize{$\pm$0}
    & \textbf{53}\normalsize{$\pm$4}
    & \textbf{63}\normalsize{$\pm$3}
    & 61\normalsize{$\pm$3}
    & 35\normalsize{$\pm$2}
    & 36 \\

    \hspace{5pt}\textbf{\tcsky{+POA\&DRS}}
    & 53\normalsize{$\pm$3}
    & 2\normalsize{$\pm$1}
    & 25\normalsize{$\pm$4}
    & 0\normalsize{$\pm$0}
    & 29\normalsize{$\pm$2}
    & \textbf{99}\normalsize{$\pm$0}
    & \textbf{55}\normalsize{$\pm$3}
    & 58\normalsize{$\pm$1}
    & 70\normalsize{$\pm$2}
    & \textbf{38}\normalsize{$\pm$2}
    & 43 \\

    \addlinespace[2pt]
    \midrule
    \addlinespace[2pt]

    \textbf{\tcsky{QT-FQL}}
    & 81\normalsize{$\pm$1}
    & 9\normalsize{$\pm$7}
    & 57\normalsize{$\pm$8}
    & 5\normalsize{$\pm$2}
    & \textbf{60}\normalsize{$\pm$4}
    & 96\normalsize{$\pm$1}
    & 30\normalsize{$\pm$3}
    & 58\normalsize{$\pm$2}
    & 30\normalsize{$\pm$2}
    & 19\normalsize{$\pm$2}
    & 45 \\

    \hspace{5pt}\textbf{\tcsky{+POA}}
    & 77\normalsize{$\pm$1}
    & 20\normalsize{$\pm$3}
    & 54\normalsize{$\pm$13}
    & 13\normalsize{$\pm$4}
    & \textbf{60}\normalsize{$\pm$3}
    & \textbf{99}\normalsize{$\pm$1}
    & 30\normalsize{$\pm$2}
    & 57\normalsize{$\pm$1}
    & 98\normalsize{$\pm$1}
    & 20\normalsize{$\pm$1}
    & 53 \\

    \hspace{5pt}\textbf{\tcsky{+DRS}}
    & \textbf{82}\normalsize{$\pm$2}
    & 9\normalsize{$\pm$6}
    & 57\normalsize{$\pm$9}
    & 5\normalsize{$\pm$2}
    & 58\normalsize{$\pm$5}
    & 97\normalsize{$\pm$1}
    & 49\normalsize{$\pm$3}
    & 59\normalsize{$\pm$1}
    & 32\normalsize{$\pm$3}
    & 36\normalsize{$\pm$2}
    & 49 \\

    \hspace{5pt}\textbf{\tcsky{+POA\&DRS} (\tcsky{FQT})}
    & 81\normalsize{$\pm$2}
    & 23\normalsize{$\pm$3}
    & 54\normalsize{$\pm$15}
    & 28\normalsize{$\pm$10}
    & 58\normalsize{$\pm$3}
    & 98\normalsize{$\pm$1}
    & 49\normalsize{$\pm$4}
    & 59\normalsize{$\pm$1}
    & \textbf{100}\normalsize{$\pm$0}
    & \textbf{38}\normalsize{$\pm$3}
    & \textbf{59} \\

    \bottomrule
\end{tabular}
}
\end{table}
Table~\ref{expriments:component_analysis_results} summarizes the results over 50 OGBench singletasks. FQL uses the one-step TD target, and $n$-step FQL and QC-FQL use fixed-length $n$-step targets. QT-FQL replaces the one-step TD target of FQL with the Retrace($\lambda$) target of Q-trace, and FQT is QT-FQL equipped with both POA and DRS.

\paragraph{POA and DRS improve performance}
Applying POA and DRS together raises the average performance from 44 to 55 for FQL, from 47 to 52 for $n$-step FQL, from 33 to 43 for QC-FQL, and from 45 to 59 for QT-FQL.
When used alone, POA and DRS tend to improve different task categories. In particular, POA improves \texttt{puzzle-3x3} from 29 to 92 for FQL and from 30 to 98 for QT-FQL. Their combination retains both the gain of POA on \texttt{puzzle-3x3} and the gains of DRS on \texttt{cube-double} and \texttt{puzzle-4x4}. For $n$-step FQL, the gain comes mainly from DRS.

\paragraph{Corrected multi-step critic learning benefits from OOD action handling}
FQT achieves the highest average performance among all methods.
QT-FQL alone yields only a modest improvement over FQL (44 to 45), which is consistent with Propositions~\ref{theorem2:Analysis_Retrace_Recursion} and~\ref{prop:estimated_trace_support_sensitivity}: without OOD action handling, the Retrace($\lambda$) target still bootstraps from potentially overestimated values of OOD actions.
Once POA and DRS are applied, the corrected multi-step target shows the largest gain in the average performance (45 to 59).
The $n$-step baselines do not perform consistently across task categories. Specifically, $n$-step FQL attains high scores on \texttt{humanoidmaze} but low scores on \texttt{cube-double}, and QC-FQL attains low scores on the navigation tasks. In contrast, FQT does not show such a degradation. Additional results, including ablation studies, are provided in Appendix~\ref{appendix-F:additional_results}.


\section{Conclusion}
\label{section-6:conclusion}

We have proposed Flow Q-trace, an offline RL algorithm that enables corrected multi-step critic learning with expressive flow-based policies and addresses value overestimation on OOD actions.
The key idea is to learn a conditional density ratio estimator, which provides an estimate of the importance sampling ratio for off-policy correction and is also used to test whether an action is OOD in a pointwise manner.
With this estimator, FQT incorporates density-ratio-based critic penalization and rejection sampling, thereby suppressing overestimated OOD values and promoting the selection of in-distribution actions.
Our analysis shows that a deeper multi-step backup can reduce the worst-case contribution of in-distribution critic errors but not that of OOD critic errors.
Across diverse offline RL tasks on OGBench, FQT achieves strong overall performance, and the results demonstrate the benefit of combining corrected multi-step critic learning with our pointwise OOD action handling.


\newpage



\bibliography{references}
\bibliographystyle{iclr2027_conference_arxiv}

\newpage
\appendix

\section{Limitations}
\label{appendix-A:limitations}

Our method introduces additional components beyond standard one-step RL frameworks, including conditional density ratio estimation and multi-step critic learning, which may increase computational cost and require additional hyperparameters. Moreover, since the conditional density ratio estimator is used for off-policy correction and OOD action handling, our method relies on its accuracy. In particular, since the OOD test based on the learned estimator is approximate, some in-distribution actions may be identified as OOD. In addition, the proposed method does not incorporate an explicit exploration mechanism, so its applicability to online RL settings is not established in this work. That said, considering the success of prior multi-step RL methods in online RL, we view extending the proposed framework to the online settings as a promising direction for future work.


\section{Extended Related Work}
\label{appendix-D:MoreRelatedWorks}

\paragraph{Behavior-regularized actor-critic for offline RL}
A central challenge in offline RL is to prevent the actor from exploiting erroneous critic estimates on actions outside the support of the dataset. Existing methods address this challenge through modifications to policy optimization, critic learning, or both. On the actor side, some methods regularize the learned policy through distance or distribution based constraints~\citep{offRL-AR-1:TD3+BC,offRL-SC-1:SupportConstraint,offRL-SC-2:SPOT},
while other methods extract the policy through value-weighted
regression on dataset actions~\citep{offRL-AR-reg-2:AWR,offRL-AR-reg-3:AWAC,offRL-AR-reg-1:IQL, offRL-AR-reg-4:OptiDICE}. On the critic side, conservative critic learning suppresses the value estimates of actions that are poorly supported by the dataset~\citep{offRL-CP-1:CQL,offRL-CP-4:MCQ,offRL-CP-2:SVR,offRL-CP-5:SAC-RND}, while in-sample value learning avoids evaluating out-of-sample actions~\citep{offRL-AR-reg-1:IQL}.
Several methods combine explicit actor regularization with conservative critic learning~\citep{offRL-CP+AR-1:BRAC,offRL-CP+AR-2:ReBRAC,offRL-CP+AR-3:PARS}.
Despite these differences, most of these methods still rely on one-step temporal-difference targets for critic learning.

\paragraph{Offline RL with expressive policies}
As offline datasets become more diverse and exhibit multi-modal action distributions, recent work has increasingly adopted expressive generative policies, mainly based on diffusion and flow models, as alternatives to Gaussian policies.
These methods can be organized by how the critic guides the generative policy.
(i) Explicit Q-value maximization:
Diffusion-based methods maximize the Q-value of generated actions under a behavior-regularized objective~\citep{offRL-Diff-1:DiffusionQL,offRL-Diff-3:SRPO,offRL-Diff-4:CAC}.
With flow policies, backpropagating through the iterative sampling process is costly and unstable.
To address this issue, a one-step actor is trained through Q-value maximization while being regularized toward a behavior-cloning flow policy via distillation~\citep{offRL-Flow-1:FQL}.
Subsequent works explore different extensions of this one-step framework by incorporating conservative critic learning using density estimates obtained from the flow-matching model~\citep{offRL-Flow-3:FAC}, regularizing the actor toward a flow policy trained on high-value dataset actions~\citep{offRL-Flow-12:GFP}, or directly learning mean velocity fields for one-step action generation~\citep{offRL-Flow-9:MVP,offRL-Flow-10:One-stepFQL}. Other approaches retain multi-step flow policies by decoupling value maximization into an action-refinement module~\citep{offRL-Flow-8:DeFlow} or by propagating terminal Q-values to intermediate flow states~\citep{offRL-Flow-14:Q-Flow}.
(ii) Value-weighted regression:
The policy is improved by regression on dataset actions reweighted by their estimated values, with diffusion policies~\citep{offRL-Diff-reg-2:EDP,offRL-Diff-reg-3:QVPO} and flow policies~\citep{offRL-Flow-2:QIPO-OT}.
(iii) Sampling-based extraction:
A generative behavior model proposes candidate actions, which are then resampled according to their learned values~\citep{offRL-Diff-ws-1:SfBC,offRL-Diff-2:IDQL,offRL-Diff-ws-2:AlignIQL}, and learned energy functions can directly guide the diffusion sampling process~\citep{offRL-Diff-reg-1:QGPO}.
Beyond diffusion and flow models, other generative model classes have been adopted for efficient action generation, including self-consistent shortcut models that allow flexible one-step to multi-step generation~\citep{offRL-Flow-4:SORL} and one-step drifting models with attraction-repulsion-based behavior regularization~\citep{offRL-Flow-11:DriftQL}.
A separate line of work uses flow models to parameterize the critic rather than the actor~\citep{offRL-Flow-7:Value_flows,offRL-Flow-6:floq}.
Complementary to these advances in expressive policy modeling, our method enables practical multi-step critic learning with expressive policies, including flow-based policies.

\paragraph{Multi-step RL and off-policy correction}
Multi-step critic learning has been widely studied in online RL to balance the variance of return estimates against the bias introduced by bootstrapping.
In the on-policy setting, $\lambda$-returns can be used directly, for example to reduce the variance of policy-gradient estimates~\citep{OnlineRL-MultiStep-8:GAE}.
In the off-policy setting, methods differ in how they treat the mismatch between the behavior and target policies.
Peng's $Q(\lambda)$~\citep{OnlineRL-MultiStep-1:PQL} applies the $\lambda$-return to behavior-policy trajectories without correction, so its fixed point is that of a mixture policy biased toward the behavior policy~\citep{OnlineRL-MultiStep-2:Revisit_PQL}.
In contrast, off-policy-corrected multi-step targets are designed to account for the mismatch.
These targets incorporate off-policy correction terms into the $\lambda$-return, as in Harutyunyan's $Q(\lambda)$~\citep{OnlineRL-MultiStep-3:HQL}, or introduce policy-dependent trace coefficients~\citep{OnlineRL-MultiStep-0:Treebackup}, often based on truncated or adaptive importance-sampling ratios, as in Retrace($\lambda$)~\citep{OnlineRL-MultiStep-4:Retrace} and related estimators~\citep{OnlineRL-MultiStep-5:ACER,OnlineRL-MultiStep-7:V-trace,OnlineRL-MultiStep-6:alpha-trace}.
Importance-sampling-based corrections require the density ratio between the target and behavior policies, which is not directly available in offline RL.
In offline and goal-conditioned RL, recent work has explored three directions beyond conventional one-step learning.
(i) Horizon reduction:
The effective decision horizon is shortened through hierarchical policies~\citep{offRL-MultiStep-5:SHARSA} or through divide-and-conquer value learning that mitigates the accumulation of bootstrapping bias over long horizons~\citep{offRL-MultiStep-6:TransitiveRL}.
(ii) Action chunking:
The critic evaluates temporally extended action sequences, which accelerates value propagation and reduces the effective backup horizon.
Q-chunking formulates Q-learning over action chunks~\citep{offRL-MultiStep-2:QC}, and subsequent works decouple the policy and critic chunk lengths~\citep{offRL-MultiStep-3:DQC}, combine chunked value learning with distributional value estimation~\citep{offRL-MultiStep-4:DEAS}, use action chunks to mitigate compounding errors of learned dynamics in model-based RL~\citep{offRL-MultiStep-7:MAC}, or regularize a single-step critic toward a chunked critic~\citep{offRL-MultiStep-8:CGQ}.
While these methods use a fixed chunk length, adaptive methods select the chunk length according to the current state by estimating Q-values for multiple candidate lengths~\citep{offRL-MultiStep-10:ACH,offRL-MultiStep-11:ACSAC}, and a related approach adapts the executed chunk length of vision-language-action models at inference time~\citep{offRL-MultiStep-9:AAC}.
(iii) Multi-step bootstrapped targets:
Peng's $Q(\lambda)$ target has been incorporated into conservative value estimation~\citep{offRL-MultiStep-1:CPQL,offRL-CP-1:CQL}, where its mixture-policy fixed point, $Q^{\lambda\beta+(1-\lambda)\pi}$, induces implicit behavior regularization that mitigates excessive pessimism and improves robustness to the conservatism coefficient.
Our method belongs to this third group but takes a distinct approach by using estimated density ratios for off-policy correction in multi-step critic learning, preserving the target-policy fixed point $Q^\pi$, even with expressive policies.

\paragraph{Action-selection strategies for expressive policies}
Expressive generative policies naturally enable multiple candidate actions to be sampled at execution time, motivating value-guided action selection.
Existing strategies differ in how learned values guide action generation and selection.
Best-of-$N$ (BFN) samples multiple candidate actions and executes the one with the highest estimated Q-value~\citep{offRL-MultiStep-2:QC}, and critic-gradient refinement further adjusts the sampled actions before value-based selection~\citep{offRL-Flow-13:Rebrac-v2}.
Sampling-based policy extraction reweights candidates drawn from an expressive behavior model according to their learned value estimates~\citep{offRL-Diff-ws-1:SfBC,offRL-Diff-2:IDQL,offRL-Diff-ws-2:AlignIQL}. A related approach learns a policy over the latent-noise space of a pretrained diffusion policy through reinforcement learning to guide action generation toward higher returns~\citep{offRL-Diff-inference-1:DSRL}.
Our density-ratio-based rejection sampling (DRS) builds on BFN by first filtering out candidate actions identified as potentially OOD using the conditional density ratio and then selecting the action with the highest estimated Q-value among the remaining candidates.

\paragraph{Conditional density ratio estimation in RL}
Density ratios can be estimated without explicit density modeling by training a binary classifier to distinguish samples from two distributions~\citep{DensityEstimate-1:DRE_sugiyama,DensityEstimate-2:GAN}.
This principle has been used in both imitation and reinforcement learning.
In imitation learning, a discriminator distinguishes policy and expert state-action distributions~\citep{DensityEstimate-3:GAIL}, and similar density-ratio-based formulations have been adopted in offline imitation learning~\citep{DensityEstimate-6:DemoDice,DensityEstimate-7:OLLIE}.
In reinforcement learning, the density ratio between the current-policy and replay-buffer action distributions has been used for sample-aware entropy regularization~\citep{DensityEstimate-4:DAC}, and discriminator scores have been used to measure deviation from the dataset distribution and approximate a support constraint in offline reinforcement learning~\citep{DensityEstimate-5:DASCO}.
Our method estimates a conditional density ratio using action samples from the target and behavior policies and employs it for both multi-step off-policy correction and pointwise OOD-action identification.

\newpage

\section{Theoretical Analysis}
\label{Appedix:Theoretical_Analysis}

\subsection{Conditional Density Ratio Estimator}
\label{Appedix:Theoretical_Analysis-1:CDR_estimator}

\CDREstimator*
\begin{proof}
    Let $d^{\mathcal{D}}(s)$ be normalized state distribution over $\mathcal{D}$, then eq.~(\ref{eq2:BCEloss_CDRestimator}) can be rewritten as:
    \begin{align*}
        \mathcal{L}(\Gamma_w)=-\int_{s\in\mathcal{S}}d^{\mathcal{D}}(s)\int_{a\in\mathcal{A}}\pi(a|s)\log \Gamma_w(s,a) + \beta(a|s)\log\left(1-\Gamma_w(s,a)\right)
    \end{align*}
    We set the derivative of eq.~(\ref{eq2:BCEloss_CDRestimator}) to zero:
    \begin{align*}
        \frac{\partial \mathcal{L}(\Gamma_w)}{\partial \Gamma_w}=d^{\mathcal{D}}(s)\left(-\frac{\pi(a|s)}{\Gamma_w(s,a)}+\frac{\beta(a|s)}{1-\Gamma_w(s,a)}\right)=0,
    \end{align*}
    leading to the optimal solution $\Gamma_w^*(s,a)$, which is given by
    \begin{align*}
        \Gamma_w^*(s,a)=\frac{\pi(a|s)}{\pi(a|s)+\beta(a|s)}
    \end{align*}
    Using this solution, we can have the following equation:
    \begin{align*}
        \frac{\Gamma_w^*(s,a)}{1-\Gamma_w^*(s,a)}=\frac{\pi(a|s)}{\beta(a|s)},
    \end{align*}
    which leads to what we want to prove.
    When $\beta(a|s)=0<\pi(a|s)$, the loss $-\pi(a|s)\log\Gamma_w(s,a)$ is minimized at the boundary value $1$, which agrees with the formula, and the case $\pi(a|s)=0<\beta(a|s)$ is symmetric with minimizer $0$.
\end{proof}

\CDREstimatorDetectsOOD*
\begin{proof}
    For any fixed $\pi$, since the probability densities $\pi(a|s)$ and $\beta(a|s)$ are non-negative, the following equation holds: $\lim_{\beta(a|s)\to0} \Gamma_w^*(s,a) = \lim_{\beta(a|s)\to0}\tfrac{\pi(a|s)}{\pi(a|s)+\beta(a|s)} = 1$.
\end{proof}

\OODMarginDetection*
\begin{proof}
For any $(s,a)$ with $\beta(a|s)=0$ and $\pi(a|s)>0$, Lemma~\ref{theorem2:CDR_estimator_detects_OOD} gives $\Gamma_w^*(s,a)=1$. The error bound gives
\begin{align*}
    \Gamma_w(s,a)\ge 1-(1-\zeta)=\zeta.
\end{align*}
\end{proof}

Lemma~\ref{lemma:gamma_margin} is a sufficient condition for having no false negatives on OOD actions.

\subsection{Retrace($\lambda$) with Estimated Conditional Density Ratios}
\label{Appedix:Theoretical_Analysis-2:Retrace_Recursion}

\RetraceEstimatedRatios*
\begin{proof}
Let $\hat{\mathcal{R}}_\ell$ denote the depth-$\ell$ Retrace($\lambda$) target, with $\hat{\mathcal{R}}_\infty=\hat{\mathcal{R}}$. We use $\mathbb{E}_\beta$ to denote the expectation over trajectories that start at $(s_0,a_0)=(s,a)$ and follow $\beta$. We set $P_t=\prod_{j=1}^t\hat c(s_j,a_j)$ and $P_0=1$.

\emph{Step 0 (per-step form).} Using $P_{t+1}=P_t\hat c(s_{t+1},a_{t+1})$, the depth-$\ell$ Retrace($\lambda$) target can be rewritten as:
\begin{equation}\label{eq-appendix:retrace_perstep}
\begin{aligned}
\hat{\mathcal{R}}_\ell Q(s,a)
&=Q(s,a)+\mathbb{E}_\beta\left[\sum_{t=0}^{\ell-1}\gamma^tP_t
\left(r_t+\gamma\mathbb{E}_{b\sim\pi(\cdot|s_{t+1})}Q(s_{t+1},b)
-Q(s_t,a_t)\right)\right]\\
&=\mathbb{E}_\beta\Bigg[\sum_{t=0}^{\ell-1}\gamma^tP_t
\Big(r_t+\gamma\mathbb{E}_{b\sim\pi(\cdot|s_{t+1})}Q(s_{t+1},b)\\
&\hspace{8em}-\gamma\hat c(s_{t+1},a_{t+1})Q(s_{t+1},a_{t+1})\Big)
+\gamma^\ell P_\ell Q(s_\ell,a_\ell)\Bigg].
\end{aligned}
\end{equation}
\emph{Step 1 (fixed point).} Let $H_t=(s_0,a_0,s_1,\ldots,s_t,a_t)$ be the history through $(s_t,a_t)$. Given $H_t$, the environment draws $(r_t,s_{t+1})$. The Bellman equation for $\pi$ gives
\begin{align*}
    \mathbb{E}\left[r_t+\gamma\mathbb{E}_{b\sim\pi(\cdot|s_{t+1})}[Q^\pi(s_{t+1},b)]\;\middle|\;H_t\right]=Q^\pi(s_t,a_t).
\end{align*}
Both $P_t$ and $Q^\pi(s_t,a_t)$ are determined by $H_t$, so
\begin{align*}
&\mathbb{E}\left[P_t\left(
r_t+\gamma\mathbb{E}_{b\sim\pi(\cdot|s_{t+1})}[Q^\pi(s_{t+1},b)]
-Q^\pi(s_t,a_t)\right)\;\middle|\;H_t\right]\\
&\quad=P_t\left(
\mathbb{E}\left[r_t+\gamma\mathbb{E}_{b\sim\pi(\cdot|s_{t+1})}
[Q^\pi(s_{t+1},b)]\;\middle|\;H_t\right]-Q^\pi(s_t,a_t)\right)\\
&\quad=P_t\big(Q^\pi(s_t,a_t)-Q^\pi(s_t,a_t)\big)=0.
\end{align*}
Averaging over the histories generated by $\beta$ gives zero for each weighted TD error in the first equality of~(\ref{eq-appendix:retrace_perstep}). Hence $\hat{\mathcal{R}}_\ell Q^\pi(s,a)=Q^\pi(s,a)$ at every finite depth and in the limit $\ell\to\infty$.

\emph{Step 2 (difference of two critics).} Subtract the per-step forms for $Q_1$ and $Q_2$ and average over $a_{t+1}\sim\beta(\cdot|s_{t+1})$ conditional on the history through $s_{t+1}$. We define $w(s',b)=\pi(b|s')-\beta(b|s')\hat c(s',b)$, with $\beta\hat c=0$ off support. Then
\begin{equation}\label{eq-appendix:retrace_diff}
\begin{aligned}
(\hat{\mathcal{R}}_\ell Q_1-\hat{\mathcal{R}}_\ell Q_2)(s,a)
&=\mathbb{E}_\beta\Bigg[\sum_{t=0}^{\ell-1}\gamma^{t+1}P_t
\int_{\mathcal{A}}w(s_{t+1},b)
\big(Q_1(s_{t+1},b)-Q_2(s_{t+1},b)\big)\,db\\
&~~~~~~~~~~+\gamma^\ell P_\ell\big(Q_1(s_\ell,a_\ell)-Q_2(s_\ell,a_\ell)\big)\Bigg].
\end{aligned}
\end{equation}
\emph{Step 3 (contraction).} On the support of $\beta(\cdot|s')$, the condition $\hat{c}\le\rho$ in (ii) gives
\begin{align*}
    w(s',b)=\beta(b|s')\big(\rho(s',b)-\hat c(s',b)\big)\ge0.
\end{align*}
Off the support, $w(s',b)=\pi(b|s')\ge0$. Since $P_t\ge0$, applying the triangle inequality to~(\ref{eq-appendix:retrace_diff}) gives
\begin{align*}
|(\hat{\mathcal{R}}_\ell Q_1-\hat{\mathcal{R}}_\ell Q_2)(s,a)|
&\le\|Q_1-Q_2\|_\infty
\mathbb{E}_\beta\left[\sum_{t=0}^{\ell-1}\gamma^{t+1}P_t
\int_{\mathcal{A}}|w(s_{t+1},b)|\,db+\gamma^\ell P_\ell\right]\\
&=\|Q_1-Q_2\|_\infty A_\ell(s,a).
\end{align*}
Since $w\ge0$, the last equality uses
\begin{align*}
    A_{\ell}(s,a)=\mathbb{E}_\beta\left[\sum_{t=0}^{\ell-1}\gamma^{t+1}P_t\int_{\mathcal{A}}w(s_{t+1},b)\,db +\gamma^\ell P_{\ell}\right].
\end{align*}

Integrating $w$ gives $\int_{\mathcal{A}}w(s',b)\,db=1-\mathbb{E}_{b\sim\beta(\cdot|s')}[\hat c(s',b)]$. Since the history through $s_{t+1}$ determines $P_t$, averaging over $a_{t+1}\sim\beta(\cdot|s_{t+1})$ gives
\begin{align*}
\mathbb{E}_\beta\left[P_t\int_{\mathcal{A}}w(s_{t+1},b)\,db\right]
&=\mathbb{E}_\beta[P_t]-\mathbb{E}_\beta[P_t\hat c(s_{t+1},a_{t+1})]\\
&=\mathbb{E}_\beta[P_t-P_{t+1}].
\end{align*}
Substituting into $A_\ell(s,a)$ and shifting the index of the $P_{t+1}$ terms gives
\begin{equation}\label{eq-appendix:retrace_A}
\begin{aligned}
A_\ell(s,a)
&=\sum_{t=0}^{\ell-1}\gamma^{t+1}\mathbb{E}_\beta[P_t-P_{t+1}]
   +\gamma^\ell\mathbb{E}_\beta[P_\ell]\\
&=\gamma+\sum_{t=1}^{\ell-1}(\gamma^{t+1}-\gamma^t)\mathbb{E}_\beta[P_t]\\
&=\gamma-(1-\gamma)\Pi_\ell(s,a),
\end{aligned}
\end{equation}
where
\begin{align*}
    \Pi_\ell(s,a):=\sum_{t=1}^{\ell-1}\gamma^t\mathbb{E}_\beta[P_t].
\end{align*}
Since $\Pi_\ell(s,a)\ge0$, we have $A_\ell(s,a)\le\gamma$. Taking the supremum over $(s,a)$ gives
\begin{align*}
    \|\hat{\mathcal{R}}_\ell Q_1-\hat{\mathcal{R}}_\ell Q_2\|_\infty\le\gamma\|Q_1-Q_2\|_\infty.
\end{align*}
Taking $\ell\to\infty$ gives the same bound for $\hat{\mathcal{R}}$.
\end{proof}
Equation~(\ref{eq-appendix:retrace_A}) is the finite-depth form of the weight sum in Theorem~1 and Remark~1 of \citet{OnlineRL-MultiStep-4:Retrace}. Underestimating $\rho$ can preserve the contraction guarantee.

\AnalysisRetraceRecursion*
\begin{proof}
    For a given state $s$, the three sets are disjoint and satisfy:
    \begin{align*}
        &\mathcal{A} = \mathcal{A}_{\beta(\cdot|s)}^{\text{clipped}} \cup \mathcal{A}_{\beta(\cdot|s)}^{\text{non-clipped}} \cup \mathcal{A}_{\beta(\cdot|s)}^{\text{OOD}} \\
        &\text{supp}(\beta(\cdot|s)) = \mathcal{A}_{\beta(\cdot|s)}^{\text{clipped}} \cup \mathcal{A}_{\beta(\cdot|s)}^{\text{non-clipped}},
    \end{align*}
    where $\text{supp}(\beta(\cdot|s))$ is the support of behavior policy $\beta$. We note that in the Retrace($\lambda$) recursion~(\ref{eq1:Recursion_Retrace}), actions in $\mathcal{A}_{\beta(\cdot|s)}^{\text{clipped}}$ provide $c_{t+1}=\lambda$, and an action $a$ in $\mathcal{A}_{\beta(\cdot|s)}^{\text{non-clipped}}$ provides $c_{t+1}=\lambda\pi(a|s)/\beta(a|s)$.

    For notational simplicity, in this proof, we write $s_t, a_t, r_t, s_{t+1}, a_{t+1}$ as $s, a, r, s', a'$, respectively. 
    Averaging the recursion~(\ref{eq1:Recursion_Retrace}) under $\beta$ from $(s,a)$ gives the operator in~(\ref{eq:retraceOperator}).
    \begin{align*}
        \mathcal{R}_{\lambda}^{\pi,\beta}Q(s,a)
        &=\mathbb{E}_{s'\sim P(\cdot|s,a)}\Bigg[r+\gamma\Big\{\mathbb{E}_{b\sim\pi(\cdot|s')}\left[Q(s',b)\right] \\
        &~~~~~~~~~~~~~~~~~~~~~~~~~~~~~+\mathbb{E}_{a'\sim\beta(\cdot|s')}\left[c_{t+1}\left(\mathcal{R}_{\lambda}^{\pi,\beta}Q(s',a')-Q(s',a')\right)\right]\Big\}\Bigg].
    \end{align*}
    For a fixed next state $s'$, the expression inside the outer expectation is
    \allowdisplaybreaks[1]
    \begin{align*}
        &r+\gamma\left\{\mathbb{E}_{b\sim\pi(\cdot|s')}\left[Q(s',b)\right]+\mathbb{E}_{a'\sim\beta(\cdot|s')}\left[c_{t+1}\left(\mathcal{R}_{\lambda}^{\pi,\beta}Q(s',a')-Q(s',a')\right)\right]\right\} \\
        &= r +\gamma\Big\{\int_{b\in\mathcal{A}}\pi(b|s')Q(s',b)+\int_{b\in \mathcal{A}_{\beta(\cdot|s')}^{\text{clipped}}}\beta(b|s')\lambda\left(\mathcal{R}_{\lambda}^{\pi,\beta}Q(s',b)-Q(s',b)\right)\\*
        &~~~~~~~~~~~~~~~~~~+\int_{b\in \mathcal{A}_{\beta(\cdot|s')}^{\text{non-clipped}}}\beta(b|s')\lambda\frac{\pi(b|s')}{\beta(b|s')}\left(\mathcal{R}_{\lambda}^{\pi,\beta}Q(s',b)-Q(s',b)\right)\Big\} \\
        &= r +\gamma\Big\{\int_{b\in\mathcal{A}}\pi(b|s')Q(s',b) - \lambda\int_{b\in \mathcal{A}_{\beta(\cdot|s')}^{\text{clipped}}}\beta(b|s')Q(s',b)\\*
        &~~~~~~~- \lambda\int_{b\in \mathcal{A}_{\beta(\cdot|s')}^{\text{non-clipped}}}\beta(b|s')\frac{\pi(b|s')}{\beta(b|s')}Q(s',b) \\*
        &~~~~~~~+\lambda\int_{b\in \mathcal{A}_{\beta(\cdot|s')}^{\text{clipped}}}\beta(b|s')\mathcal{R}_{\lambda}^{\pi,\beta}Q(s',b) + \lambda\int_{b\in \mathcal{A}_{\beta(\cdot|s')}^{\text{non-clipped}}}\beta(b|s')\frac{\pi(b|s')}{\beta(b|s')}\mathcal{R}_{\lambda}^{\pi,\beta}Q(s',b)\Big\}\\
        &= r +\gamma\Big\{\int_{b\in\mathcal{A}}\pi(b|s')Q(s',b) - \lambda\int_{b\in \mathcal{A}_{\beta(\cdot|s')}^{\text{clipped}}}\pi(b|s')\frac{\beta(b|s')}{\pi(b|s')}Q(s',b)\\*
        &~~~~~~~- \lambda\int_{b\in \mathcal{A}_{\beta(\cdot|s')}^{\text{non-clipped}}}\pi(b|s')Q(s',b) \\*
        &~~~~~~~+ \lambda\int_{b\in \mathcal{A}_{\beta(\cdot|s')}^{\text{clipped}}}\pi(b|s')\frac{\beta(b|s')}{\pi(b|s')}\mathcal{R}_{\lambda}^{\pi,\beta}Q(s',b) + \lambda\int_{b\in \mathcal{A}_{\beta(\cdot|s')}^{\text{non-clipped}}}\pi(b|s')\mathcal{R}_{\lambda}^{\pi,\beta}Q(s',b)\Big\} \\
        &= r +\gamma\Big\{\int_{b\in\mathcal{A}_{\beta(\cdot|s')}^{\text{OOD}}}\pi(b|s')Q(s',b) + \int_{b\in \mathcal{A}_{\beta(\cdot|s')}^{\text{clipped}}}\pi(b|s')\left(1-\lambda\frac{\beta(b|s')}{\pi(b|s')}\right)Q(s',b)\\*
        &~~~~~~~+ \int_{b\in \mathcal{A}_{\beta(\cdot|s')}^{\text{non-clipped}}}\left(1-\lambda\right)\pi(b|s')Q(s',b)\\*
        &~~~~~~~+ \lambda\int_{b\in \mathcal{A}_{\beta(\cdot|s')}^{\text{clipped}}}\pi(b|s')\frac{\beta(b|s')}{\pi(b|s')}\mathcal{R}_{\lambda}^{\pi,\beta}Q(s',b) + \lambda\int_{b\in \mathcal{A}_{\beta(\cdot|s')}^{\text{non-clipped}}}\pi(b|s')\mathcal{R}_{\lambda}^{\pi,\beta}Q(s',b)\Big\} \\
        &= r +\gamma\Big\{\int_{b\in\mathcal{A}_{\beta(\cdot|s')}^{\text{OOD}}}\pi(b|s')Q(s',b) \\*
        &~~~~~~~~~~~~~+ \int_{b\in \mathcal{A}_{\beta(\cdot|s')}^{\text{non-clipped}}}\pi(b|s')\left(\left(1-\lambda\right)Q(s',b)+\lambda\mathcal{R}_{\lambda}^{\pi,\beta}Q(s',b)\right)\\*
        &~~~~~~~~~~~~~+ \int_{b\in \mathcal{A}_{\beta(\cdot|s')}^{\text{clipped}}}\pi(b|s')\left(\left(1-\lambda\frac{\beta(b|s')}{\pi(b|s')}\right)Q(s',b)+\lambda\frac{\beta(b|s')}{\pi(b|s')}\mathcal{R}_{\lambda}^{\pi,\beta}Q(s',b)\right) \Big\}
    \end{align*}
    Taking the expectation over $s'\sim P(\cdot|s,a)$ yields the desired result.

\end{proof}

\RetraceEstimatedErrorWeights*
\begin{proof}
\emph{Step 1 (the worst-case error bound).}
We use $\mathcal{A}_{\beta(\cdot|s')}^{\mathrm{ID}}=\{b:\beta(b|s')>0\}$ to denote the ID action set.
Use the trajectory starting at $(s,a)$ and the trace products
$P_t=\prod_{j=1}^t\hat c(s_j,a_j)$ with $P_0=1$ as in the proof of Proposition~\ref{prop:retrace_robustness}.
By the assumption $\hat c\le\rho$ on the ID set, $w$ in~(\ref{eq-appendix:retrace_diff}) satisfies
\begin{align*}
    w(s',b)=\pi(b|s')-\beta(b|s')\hat c(s',b)=\beta(b|s')\big(\rho(s',b)-\hat c(s',b)\big)\ge0.
\end{align*}
On the OOD set, $w(s',b)=\pi(b|s')\ge0$ because $\beta(b|s')=0$.
Since $\hat{\mathcal{R}}_\ell Q^\pi=Q^\pi$, setting $Q_1=Q$ and $Q_2=Q^\pi$ in~(\ref{eq-appendix:retrace_diff}) expresses the target error in terms of $Q-Q^\pi$.
Take absolute values and use $\varepsilon_{\mathrm{ID}}$ and $\varepsilon_{\mathrm{OOD}}$ to bound the critic error on their respective action sets.
At the terminal pair, use $\varepsilon_{\mathrm{ID}}$ because $a_\ell$ is drawn from $\beta(\cdot|s_\ell)$.
Thus, with $i\in\{\mathrm{ID},\mathrm{OOD}\}$,
\begin{align*}
|\hat{\mathcal{R}}_\ell Q(s,a)-Q^\pi(s,a)|
&\le\sum_i\varepsilon_i\sum_{t=0}^{\ell-1}\gamma^{t+1}\mathbb{E}_\beta\left[
P_t\int_{\mathcal{A}_{\beta(\cdot|s_{t+1})}^{i}}
w(s_{t+1},b)\,db
\right]+\varepsilon_{\mathrm{ID}}\gamma^\ell\mathbb{E}_\beta[P_\ell]\\
&=\hat w_{\mathrm{ID},\ell}(s,a)\varepsilon_{\mathrm{ID}}
+\hat w_{\mathrm{OOD},\ell}(s,a)\varepsilon_{\mathrm{OOD}}.
\end{align*}
The coefficient of $\varepsilon_i$ defines $\hat w_{i,\ell}(s,a)$.

\emph{Step 2 (OOD comparison across depths).}
Using $w(s',b)=\pi(b|s')$ on the OOD set gives
\begin{align*}
    \hat w_{\mathrm{OOD},\ell}(s,a)=\sum_{t=0}^{\ell-1}\gamma^{t+1}\mathbb{E}_\beta\left[P_t\int_{\mathcal{A}_{\beta(\cdot|s_{t+1})}^{\mathrm{OOD}}}\pi(b|s_{t+1})\,db\right].
\end{align*}
Subtracting the weight at depth $\ell$ from the weight at depth $\ell+1$ cancels the terms for $t<\ell$, giving
\begin{align*}
    \hat w_{\mathrm{OOD},\ell+1}(s,a)-\hat w_{\mathrm{OOD},\ell}(s,a)=\gamma^{\ell+1}\mathbb{E}_\beta\left[P_\ell\int_{\mathcal{A}_{\beta(\cdot|s_{\ell+1})}^{\mathrm{OOD}}}\pi(b|s_{\ell+1})\,db\right]\ge0.
\end{align*}

\emph{Step 3 (ID comparison across depths).}
In the ID weight from Step~1, subtracting the expressions at depths $\ell+1$ and $\ell$ leaves the integral at $t=\ell$ and the two terminal weights. Since $P_{\ell+1}=P_\ell\hat c(s_{\ell+1},a_{\ell+1})$, averaging over $a_{\ell+1}\sim\beta(\cdot|s_{\ell+1})$ adds $\beta\hat c$ to $w$ inside the ID integral. This gives
\begin{align*}
\hat w_{\mathrm{ID},\ell+1}(s,a)-\hat w_{\mathrm{ID},\ell}(s,a)
&=\gamma^{\ell+1}\mathbb{E}_\beta\left[
P_\ell\int_{\mathcal{A}_{\beta(\cdot|s_{\ell+1})}^{\mathrm{ID}}}w(s_{\ell+1},b)\,db
+P_{\ell+1}\right]-\gamma^\ell\mathbb{E}_\beta[P_\ell]\\
&=\gamma^{\ell+1}\mathbb{E}_\beta\left[
P_\ell\int_{\mathcal{A}_{\beta(\cdot|s_{\ell+1})}^{\mathrm{ID}}}\pi(b|s_{\ell+1})\,db
\right]-\gamma^\ell\mathbb{E}_\beta[P_\ell]\\
&\le-(1-\gamma)\gamma^\ell\mathbb{E}_\beta[P_\ell]\le0,
\end{align*}
where the inequality uses that $\pi$ assigns at most unit mass to the ID set.
The ID weight is therefore nonincreasing. Applying the same bound at $\ell=1$ and using $P_1=\hat c(s_1,a_1)$ gives, for every $\ell\ge2$,
\begin{align*}
    \hat w_{\mathrm{ID},\ell}(s,a)\le\hat w_{\mathrm{ID},2}(s,a)\le\hat w_{\mathrm{ID},1}(s,a)-\gamma(1-\gamma)\mathbb{E}_{s',a'}[\hat c(s',a')].
\end{align*}
Since $P_t\le\lambda^t$ and both $w$ and $\pi$ integrate to at most one on the respective action sets, the weight series converge and $\gamma^\ell\mathbb{E}_\beta[P_\ell]\to0$ as $\ell\to\infty$.
Using the infinite-depth limit of~(\ref{eq-appendix:retrace_perstep}), the error bound and weight comparisons extend to $\ell=\infty$.
\end{proof}

\subsection{Penalizing Out-of-Distribution Actions Objective}
\label{Appedix:Theoretical_Analysis-3:POA}

\POAOperator*
\begin{proof}
For a fixed target policy $\pi$, the Retrace($\lambda$) target $\mathcal{R}_\lambda^{\pi,\beta}Q$ in~(\ref{eq1:Flow_Q_trace_with_POA}) is treated as a constant when differentiating with respect to $Q_\phi$. Expanding the expectations gives
\begin{align}\label{eq-appendix-1:poa_loss}
\mathcal{L}(Q_\phi)=\sum_{s\in\mathcal{S}}d^{\mathcal{D}}(s)\sum_{a\in\mathcal{A}}
\left[\beta(a|s)\big(Q_\phi(s,a)-\mathcal{R}_\lambda^{\pi,\beta}Q(s,a)\big)^2
+\eta\pi(a|s)\mathrm{1}_{\{\Gamma_w(s,a)\ge\zeta\}}Q_\phi(s,a)\right].
\end{align}
Differentiating with respect to $Q_\phi(s,a)$ gives
\begin{align*}
    \frac{\partial\mathcal{L}}{\partial Q_\phi(s,a)}
=d^{\mathcal{D}}(s)\left[2\beta(a|s)\big(Q_\phi(s,a)-\mathcal{R}_\lambda^{\pi,\beta}Q(s,a)\big)
+\eta\pi(a|s)\mathrm{1}_{\{\Gamma_w(s,a)\ge\zeta\}}\right].
\end{align*}
Now consider the following cases:

(i) For $(s,a)$ with $\beta(a|s)>0$, the loss is convex in $Q_\phi(s,a)$. Since $2d^{\mathcal{D}}(s)\beta(a|s)>0$, setting the derivative to zero gives the unique minimizer in (i).

(ii) For $(s,a)$ with $\beta(a|s)=0<\pi(a|s)$, we have $\Gamma_w(s,a)\ge\zeta$ by the assumption, so $\mathrm{1}_{\{\Gamma_w(s,a)\ge\zeta\}}=1$. The derivative is $d^{\mathcal{D}}(s)\eta\pi(a|s)$, so a gradient step decreases $Q_\phi(s,a)$ by $\nu d^{\mathcal{D}}(s)\eta\pi(a|s)$.

(iii) For $(s,a)$ with $\beta(a|s)=\pi(a|s)=0$, both terms for $(s,a)$ in the loss vanish, so the loss is independent of $Q_\phi(s,a)$.
\end{proof}

Before showing that the actor's probability of proposing out-of-distribution actions tends to zero at each dataset state in Theorem~\ref{theorem3:definition_Support_Constrained_Policy}, we use the POA update from Theorem~\ref{theorem3:POA_operator} to prove the following lemma. The lemma provides sufficient conditions for the boundedness of Q-values on in-distribution state-action pairs when Retrace($\lambda$) targets are recomputed from the current critic.

\begin{lemma}
\label{lemma:insupport_bound_partial_coverage}
In a finite tabular setting, let $J_k$ be the actor objective~(\ref{eq:generalActorDesign}) with critic $Q_k$, $D\ge0$, and $D(\beta,\beta)=0$.
At each update round $k$, an unrestricted tabular actor $\pi_k$ satisfies $J_k(\pi_k)\ge\sup_\pi J_k(\pi)-\epsilon$ for a fixed $\epsilon\ge0$.
The critic $Q_{k+1}$ is obtained by one gradient step of size $\nu$ on the loss~(\ref{eq1:Flow_Q_trace_with_POA}) with $Q_\phi=Q_k$.
The expected depth-$\ell$ Retrace($\lambda$) target in the critic loss is computed from $Q_k$ and held fixed.
The target uses $\hat c_k=\lambda\min\{1,\hat\rho_k\}$, where $\hat\rho_k\ge0$ estimates $\rho_k=\pi_k/\beta$ on $\mathrm{supp}(\beta)$.
Assume that $\hat c_k\le\rho_k$ on $\mathrm{supp}(\beta)$ for every $k$.
Suppose $\gamma\in(0,1)$, the initial critic $Q_0$ and rewards $r(s,a)$ are finite, and a critic gradient step size $\nu$ satisfies
\begin{align*}
    0<\nu\le\frac{1}{2\max_{s,a} d^{\mathcal{D}}(s)\beta(a|s)}.
\end{align*}
Then there exist finite constants $L,U$ such that $L\le Q_k(s,a)\le U$ for all $k$, $(s,a)$ with $\beta(a|s)>0$.
\end{lemma}
\begin{proof}
We first define the following constants:
\begin{align*}
d_{\min}^{+}&:=\min_{s:\,d^{\mathcal{D}}(s)>0}d^{\mathcal{D}}(s),&
\beta_{\min}^{+}&:=\min_{s,a:\,d^{\mathcal{D}}(s)\beta(a|s)>0}\beta(a|s),\\
e&:=\frac{\epsilon}{d_{\min}^{+}},&
b&:=\frac{\eta}{2\beta_{\min}^{+}}.
\end{align*}
Let $r_{\min}$ and $r_{\max}$ be the minimum and maximum of $r(s,a)$ over all state-action pairs. Set
\begin{align*}
L&:=\min\left\{
\min_{s,a}Q_0(s,a),\,
\frac{r_{\min}-\gamma e-b}{1-\gamma}
\right\},\\
U&:=\max\left\{\max_{s,a}Q_0(s,a),\,\frac{r_{\max}}{1-\gamma}\right\}.
\end{align*}

\emph{Step 0 (upper bound for OOD actions).} For any OOD pair $(s,a)$ with $\beta(a|s)=0$, the proof of Theorem~\ref{theorem3:POA_operator} provides
\begin{align*}
    Q_{k+1}(s,a)=Q_k(s,a)-\nu\eta d^{\mathcal D}(s)\pi_k(a|s)\mathrm{1}_{\{\Gamma_{w_k}(s,a)\ge\zeta\}}\le Q_k(s,a).
\end{align*}
Thus $Q_k(s,a)\le Q_0(s,a)\le U$ on all OOD pairs.

We now prove by induction on the update round $k$ that $L\le Q_k(s,a)\le U$ on all in-distribution (ID) pairs.
The claim holds at $k=0$ by the definitions of $L$ and $U$. Assuming it holds at round $k$, we show that it holds at round $k+1$.

\emph{Step 1 (actor comparison at dataset states).}
For a dataset state $s$ with $d^{\mathcal D}(s)>0$, let $\pi_k^{(s)}$ agree with $\pi_k$ except at $s$, where it equals $\beta$:
\begin{align*}
    \pi_k^{(s)}(\cdot|x)=
    \begin{cases}
    \beta(\cdot|s), & x=s,\\
    \pi_k(\cdot|x), & x\ne s.
    \end{cases}
\end{align*}
This policy is admissible because the tabular actor is unrestricted.
By $\epsilon$-optimality, cancellation at all other states, and $D(\beta,\beta)=0$,
\begin{align*}
\epsilon
&\ge \sup_\pi J_k(\pi) - J_k(\pi_k) \ge J_k(\pi_k^{(s)})-J_k(\pi_k)\\
&=d^{\mathcal D}(s)\left[
\sum_a\big(\beta(a|s)-\pi_k(a|s)\big)Q_k(s,a)
+\alpha D\big(\pi_k(\cdot|s),\beta(\cdot|s)\big)\right].
\end{align*}
Since $\alpha D\ge0$ and $\epsilon/d^{\mathcal D}(s)\le e$, it follows that
\begin{align*}
\sum_a\pi_k(a|s)Q_k(s,a)
&\ge\sum_a\beta(a|s)Q_k(s,a)
-\frac{\epsilon}{d^{\mathcal D}(s)}
\ge\sum_a\beta(a|s)Q_k(s,a)-e.
\end{align*}

\emph{Step 2 (target bounds for in-distribution actions).}
Following~(\ref{eq-appendix:retrace_perstep}) in the proof of Proposition~\ref{prop:retrace_robustness}, we define the depth-$\ell$ target for $(s_0,a_0)=(s,a)$ by
\begin{align*}
\hat{\mathcal{R}}_\ell Q_k(s,a)
&:=Q_k(s,a)+\mathbb E_\beta\Bigg[\sum_{t=0}^{\ell-1}\gamma^t
\left(\prod_{j=1}^t\hat c_k(s_j,a_j)\right)\Big(r_t+\gamma\sum_{a'}\pi_k(a'|s_{t+1})Q_k(s_{t+1},a')\\
&\hspace{12em}-Q_k(s_t,a_t)\Big)\Bigg].
\end{align*}
Rewriting the above depth-$\ell$ target in the recursive form of~(\ref{eq1:Recursion_Retrace}), with $\beta\hat c_k=0$ off the support, gives
\begin{align*}
\frac{\hat{\mathcal{R}}_\ell Q_k(s,a)-r(s,a)}{\gamma}
&=\mathbb E_{s'\sim P(\cdot|s,a)}\Bigg[
\sum_{a'}\big(\pi_k(a'|s')-\beta(a'|s')\hat c_k(s',a')\big)Q_k(s',a')\\
&~~~~~~~~~~~~~~~~~~~+\sum_{a'}\beta(a'|s')\hat c_k(s',a')
\hat{\mathcal{R}}_{\ell-1}Q_k(s',a')\Bigg].
\end{align*}
We prove $L+b\le\hat{\mathcal{R}}_\ell Q_k(s,a)\le U$ by induction on $\ell\ge1$.
At depth zero, $\hat{\mathcal{R}}_0Q_k=Q_k$ lies in $[L,U]$ on the behavior support at round $k$.
Suppose $\hat{\mathcal{R}}_{\ell-1}Q_k$ lies in $[L,U]$ there.
Since $\hat c_k\le\rho_k$ on the support, $0\le\beta\hat c_k\le\pi_k$ everywhere.
The weights in the two sums are therefore nonnegative and sum to one.

For the upper bound, the expression inside the expectation is at most $U$ since $Q_k\le U$ everywhere and the second sum uses only ID pairs, where $\hat{\mathcal{R}}_{\ell-1}Q_k\le U$.

For the lower bound, consider first a state $s'$ with $d^{\mathcal D}(s')=0$.
The critic loss can be ignored at every round, so $Q_k(s',a')=Q_0(s',a')\ge L$ for all $a'$. The second sum involves only targets on the behavior support. Thus, the expression inside the expectation is at least $L$.
We next consider a state $s'$ with $d^{\mathcal D}(s')>0$.
Subtracting $\sum_{a'}\beta(a'|s')\hat c_k(s',a')Q_k(s',a')$ from both sides of the inequality in Step~1 gives
\begin{align*}
    &\sum_{a'}\big(\pi_k(a'|s')-\beta(a'|s')\hat c_k(s',a')\big)Q_k(s',a')\\
    &\quad\ge \sum_{a':\,\beta(a'|s')>0}\beta(a'|s')\big(1-\hat c_k(s',a')\big)Q_k(s',a')-e.
\end{align*}
Thus, we have
\begin{align*}
&\sum_{a'}
\Big[(\pi_k(a'|s')-\beta(a'|s')\hat c_k(s',a'))Q_k(s',a')
+\beta(a'|s')\hat c_k(s',a')\hat{\mathcal{R}}_{\ell-1}Q_k(s',a')\Big]\\
&~~~~~~\ge \sum_{a':\,\beta(a'|s')>0}\beta(a'|s')
\Big[(1-\hat c_k(s',a'))Q_k(s',a')
+\hat c_k(s',a')\hat{\mathcal{R}}_{\ell-1}Q_k(s',a')\Big]-e\\
&~~~~~~\ge \sum_{a':\,\beta(a'|s')>0}\beta(a'|s')L-e=L-e.
\end{align*}
Taking the next-state expectation and using the definitions of $L$ and $U$ gives
\begin{align*}
    L\le L+b\le r_{\min}+\gamma(L-e)\le \hat{\mathcal{R}}_\ell Q_k(s,a)\le r_{\max}+\gamma U\le U.
\end{align*}

\emph{Step 3 (critic bounds after the update).}
Consider $(s,a)$ with $\beta(a|s)>0$.
With the target held fixed, one gradient step on the loss~(\ref{eq-appendix-1:poa_loss}) gives
\begin{align*}
Q_{k+1}(s,a)
&=Q_k(s,a)-\nu\left.\frac{\partial\mathcal L}{\partial Q_\phi(s,a)}\right|_{Q_\phi=Q_k}\\
&=Q_k(s,a)-\nu d^{\mathcal D}(s)\Big[2\beta(a|s)\big(Q_k(s,a)-\hat{\mathcal R}_\ell Q_k(s,a)\big)\\
&\hspace{11em}+\eta\pi_k(a|s)\mathrm{1}_{\{\Gamma_{w_k}(s,a)\ge\zeta\}}\Big].
\end{align*}
If $d^{\mathcal D}(s)=0$, the partial derivative vanishes, so $Q_{k+1}(s,a)=Q_k(s,a)\in[L,U]$.
Otherwise, i.e., $d^{\mathcal D}(s)>0$,
\begin{align*}
Q_{k+1}(s,a)
&=\big(1-2\nu d^{\mathcal D}(s)\beta(a|s)\big)Q_k(s,a)\\
&\quad+2\nu d^{\mathcal D}(s)\beta(a|s)
\left[\hat{\mathcal{R}}_\ell Q_k(s,a)-\frac{\eta\pi_k(a|s)}{2\beta(a|s)}\mathrm{1}_{\{\Gamma_{w_k}(s,a)\ge\zeta\}}\right].
\end{align*}
Since $\beta(a|s)\ge\beta_{\min}^{+}$, the penalty term in brackets lies in $[0,b]$. Thus, by Step~2 and the definition of $b$,
\begin{align*}
 L=(L+b)-b\le \hat{\mathcal{R}}_\ell Q_k(s,a)-\frac{\eta\pi_k(a|s)}{2\beta(a|s)}\mathrm{1}_{\{\Gamma_{w_k}(s,a)\ge\zeta\}}\le U.
\end{align*}
By the step-size assumption, $0<2\nu d^{\mathcal D}(s)\beta(a|s)\le1$, so $Q_{k+1}(s,a)$ is a convex combination of two terms in $[L,U]$.
This proves the claim at round $k+1$ and completes the induction.
\end{proof}

\POAprovidesSCPolicy*
\begin{proof}
For a dataset state $s$ and an OOD action $a\in\mathcal{A}_{\beta(\cdot|s)}^{\mathrm{OOD}}$ with $\beta(a|s)=0$, Theorem~\ref{theorem3:POA_operator} gives, at each update round $j$,
\begin{align*}
    Q_{j+1}(s,a)-Q_j(s,a)=-\nu\eta d^{\mathcal{D}}(s)\pi_j(a|s).
\end{align*}
Summing the increments yields
\begin{equation}\label{eq-appendix:ood_accumulated_penalty}
\begin{aligned}
Q_k(s,a)
&=Q_0(s,a)+\sum_{j=0}^{k-1}\big(Q_{j+1}(s,a)-Q_j(s,a)\big)\\
&=Q_0(s,a)-\nu\eta d^{\mathcal{D}}(s)\sum_{j=0}^{k-1}\pi_j(a|s),
\end{aligned}
\end{equation}
where $Q_0$ denotes the initial critic. In particular, $Q_k(s,a)\le Q_0(s,a)$ on OOD pairs.

Define the common upper bound
\begin{align*}
    M:=\max\left\{\Delta,\;\max_{(s,a):\,d^{\mathcal{D}}(s)>0}Q_0(s,a)\right\}<\infty.
\end{align*}
At dataset state $s$, $Q_k(s,a)\le\Delta$ on ID pairs and $Q_k(s,a)\le Q_0(s,a)$ on OOD pairs by~(\ref{eq-appendix:ood_accumulated_penalty}). Hence $M-Q_k(s,a)\ge0$ for all actions at these states.

The behavior policy $\beta$ belongs to the tabular policy class and assigns probability only to ID actions. Using $D\ge0$, $D(\beta,\beta)=0$, and the $\epsilon$-optimality of $\pi_k$ gives
\begin{align*}
\mathbb{E}_{s\sim d^{\mathcal{D}},\,a\sim\pi_k}\left[Q_k(s,a)\right]
&\ge J_k(\pi_k)\ge J_k(\beta)-\epsilon\\
&=\mathbb{E}_{s\sim d^{\mathcal{D}},\,a\sim\beta}\left[Q_k(s,a)\right]-\epsilon
\ge-\Delta-\epsilon.
\end{align*}
Set $B:=M+\Delta+\epsilon$. Then
\begin{align*}
    \mathbb{E}_{s\sim d^{\mathcal{D}},\,a\sim\pi_k}\left[M-Q_k(s,a)\right]=M-\mathbb{E}_{s\sim d^{\mathcal{D}},\,a\sim\pi_k}\left[Q_k(s,a)\right]\le B.
\end{align*}
For a dataset state $s$ and an OOD action $a$, keep the term for $(s,a)$ and substitute~(\ref{eq-appendix:ood_accumulated_penalty}) to obtain
\begin{equation}\label{eq-appendix:actor_ineq}
\begin{aligned}
B&\ge d^{\mathcal{D}}(s)\pi_k(a|s)\big(M-Q_k(s,a)\big)\\
&=d^{\mathcal{D}}(s)\pi_k(a|s)\big(M-Q_0(s,a)\big)
+\nu\eta\big(d^{\mathcal{D}}(s)\big)^2\pi_k(a|s)\sum_{j=0}^{k-1}\pi_j(a|s)\\
&\ge\nu\eta\big(d^{\mathcal{D}}(s)\big)^2\pi_k(a|s)\sum_{j=0}^{k-1}\pi_j(a|s).
\end{aligned}
\end{equation}
The last inequality follows from $M\ge Q_0(s,a)$. There are two cases as $k\to\infty$.

\emph{(i)} If $\sum_{j=0}^{k-1}\pi_j(a|s)\to\infty$, then for sufficiently large $k$,
\begin{align*}
    0\le\pi_k(a|s)\le\frac{B}{\nu\eta\big(d^{\mathcal{D}}(s)\big)^2\sum_{j=0}^{k-1}\pi_j(a|s)}\longrightarrow0.
\end{align*}

\emph{(ii)} If $\sum_{j=0}^{\infty}\pi_j(a|s)<\infty$, then $\pi_k(a|s)\to0$ because it is a term of a convergent series.

Therefore,
\begin{align*}
    \lim_{k\to\infty}\sum_{a\in\mathcal{A}_{\beta(\cdot|s)}^{\mathrm{OOD}}}\pi_k(a|s)
    =\sum_{a\in\mathcal{A}_{\beta(\cdot|s)}^{\mathrm{OOD}}}\lim_{k\to\infty}\pi_k(a|s)=0.
\end{align*}
\end{proof}

In practice, POA identifies OOD actions using the learned estimator $\Gamma_w$. If the error bound in Lemma~\ref{lemma:gamma_margin} holds at each round, OOD actions proposed by the actor receive the penalty and the cumulative update~(\ref{eq-appendix:ood_accumulated_penalty}) still holds. Under the same tabular assumptions and boundedness on in-distribution critic values, the actor's OOD probability again tends to zero.

\newpage
\section{Additional Results}
\label{appendix-F:additional_results}

\begin{table}[h]
\centering
\caption{\textbf{Full task-level offline RL results on OGBench}, corresponding to Table~\ref{expriments:component_analysis_results}. The corresponding hyperparameters are provided in Table~\ref{appendix-experiment-table:Ours_hyperparameters2}.
For each singletask, results are averaged over 8 seeds, with $\pm$ indicating the standard deviation.
$(*)$ indicates the default task in each task category.
}
\label{appendix-expriments:ogbench_full_results}
\renewcommand{\arraystretch}{1.05}
\setlength{\tabcolsep}{2.8pt}

\resizebox{\textwidth}{!}{%
\Large
\begin{tabular}{l|c|cccc|cccc|cccc|cccc}
\toprule
\multicolumn{1}{c}{} & \multicolumn{1}{c}{} & \multicolumn{4}{c}{FQL Variants} & \multicolumn{4}{c}{$n$-step FQL Variants} & \multicolumn{4}{c}{QC-FQL Variants} & \multicolumn{4}{c}{QT-FQL Variants} \\
\cmidrule(lr){3-6} \cmidrule(lr){7-10} \cmidrule(lr){11-14} \cmidrule(lr){15-18}
\textbf{Task} & \textbf{BC} & \textbf{FQL} & \textbf{\tcsky{+POA}} & \textbf{\tcsky{+DRS}} & \textbf{\tcsky{+POA\&DRS}} & \textbf{$n$-step FQL} & \textbf{\tcsky{+POA}} & \textbf{\tcsky{+DRS}} & \textbf{\tcsky{+POA\&DRS}} & \textbf{QC-FQL} & \textbf{\tcsky{+POA}} & \textbf{\tcsky{+DRS}} & \textbf{\tcsky{+POA\&DRS}} & \textbf{\tcsky{QT-FQL}} & \textbf{\tcsky{+POA}} & \textbf{\tcsky{+DRS}} & \textbf{\tcsky{FQT}} \\
\midrule
antmaze-large-navigate-singletask-task1-v0 $(*)$ & 0 & 76\normalsize{$\pm$12} & 58\normalsize{$\pm$11} & 71\normalsize{$\pm$17} & 52\normalsize{$\pm$16} & 77\normalsize{$\pm$5} & 68\normalsize{$\pm$7} & \textbf{81}\normalsize{$\pm$7} & \textbf{84}\normalsize{$\pm$6} & 20\normalsize{$\pm$7} & 46\normalsize{$\pm$9} & 33\normalsize{$\pm$11} & 59\normalsize{$\pm$6} & 79\normalsize{$\pm$6} & 72\normalsize{$\pm$2} & 71\normalsize{$\pm$11} & 69\normalsize{$\pm$6} \\
antmaze-large-navigate-singletask-task2-v0 & 6 & 60\normalsize{$\pm$5} & 49\normalsize{$\pm$8} & \textbf{80}\normalsize{$\pm$4} & 74\normalsize{$\pm$5} & 45\normalsize{$\pm$16} & 47\normalsize{$\pm$7} & 49\normalsize{$\pm$8} & 64\normalsize{$\pm$6} & 1\normalsize{$\pm$1} & 8\normalsize{$\pm$4} & 0\normalsize{$\pm$0} & 25\normalsize{$\pm$6} & 66\normalsize{$\pm$4} & 60\normalsize{$\pm$7} & \textbf{79}\normalsize{$\pm$5} & 78\normalsize{$\pm$5} \\
antmaze-large-navigate-singletask-task3-v0 & 29 & 93\normalsize{$\pm$2} & 92\normalsize{$\pm$2} & \textbf{96}\normalsize{$\pm$2} & 94\normalsize{$\pm$2} & 91\normalsize{$\pm$4} & 89\normalsize{$\pm$3} & 91\normalsize{$\pm$2} & 92\normalsize{$\pm$1} & 39\normalsize{$\pm$12} & 63\normalsize{$\pm$7} & 50\normalsize{$\pm$10} & 68\normalsize{$\pm$8} & 94\normalsize{$\pm$3} & 92\normalsize{$\pm$2} & \textbf{95}\normalsize{$\pm$3} & 94\normalsize{$\pm$2} \\
antmaze-large-navigate-singletask-task4-v0 & 8 & \textbf{80}\normalsize{$\pm$5} & \textbf{80}\normalsize{$\pm$4} & 76\normalsize{$\pm$8} & 78\normalsize{$\pm$5} & \textbf{81}\normalsize{$\pm$3} & 77\normalsize{$\pm$6} & 78\normalsize{$\pm$3} & 74\normalsize{$\pm$3} & 7\normalsize{$\pm$3} & 41\normalsize{$\pm$6} & 7\normalsize{$\pm$5} & 53\normalsize{$\pm$5} & 79\normalsize{$\pm$2} & \textbf{80}\normalsize{$\pm$4} & 79\normalsize{$\pm$5} & \textbf{80}\normalsize{$\pm$3} \\
antmaze-large-navigate-singletask-task5-v0 & 10 & 82\normalsize{$\pm$4} & 76\normalsize{$\pm$3} & 85\normalsize{$\pm$4} & 79\normalsize{$\pm$4} & 84\normalsize{$\pm$4} & 77\normalsize{$\pm$4} & \textbf{87}\normalsize{$\pm$3} & 83\normalsize{$\pm$3} & 25\normalsize{$\pm$13} & 49\normalsize{$\pm$9} & 31\normalsize{$\pm$16} & 57\normalsize{$\pm$9} & 85\normalsize{$\pm$2} & 81\normalsize{$\pm$4} & \textbf{87}\normalsize{$\pm$3} & 86\normalsize{$\pm$4} \\
\midrule
antmaze-giant-navigate-singletask-task1-v0 $(*)$ & 0 & 10\normalsize{$\pm$8} & 3\normalsize{$\pm$3} & 9\normalsize{$\pm$9} & 3\normalsize{$\pm$2} & 7\normalsize{$\pm$5} & 6\normalsize{$\pm$5} & 10\normalsize{$\pm$4} & 9\normalsize{$\pm$4} & 0\normalsize{$\pm$0} & 0\normalsize{$\pm$0} & 0\normalsize{$\pm$0} & 0\normalsize{$\pm$0} & \textbf{13}\normalsize{$\pm$9} & 5\normalsize{$\pm$3} & \textbf{19}\normalsize{$\pm$13} & 6\normalsize{$\pm$5} \\
antmaze-giant-navigate-singletask-task2-v0 & 0 & 14\normalsize{$\pm$9} & 6\normalsize{$\pm$3} & 1\normalsize{$\pm$1} & 3\normalsize{$\pm$3} & 85\normalsize{$\pm$6} & 64\normalsize{$\pm$8} & \textbf{90}\normalsize{$\pm$3} & \textbf{87}\normalsize{$\pm$4} & 0\normalsize{$\pm$0} & 1\normalsize{$\pm$1} & 0\normalsize{$\pm$0} & 1\normalsize{$\pm$1} & 14\normalsize{$\pm$14} & 12\normalsize{$\pm$5} & 6\normalsize{$\pm$6} & 11\normalsize{$\pm$5} \\
antmaze-giant-navigate-singletask-task3-v0 & 0 & 0\normalsize{$\pm$0} & 0\normalsize{$\pm$0} & 0\normalsize{$\pm$0} & 2\normalsize{$\pm$2} & 8\normalsize{$\pm$3} & 2\normalsize{$\pm$1} & \textbf{42}\normalsize{$\pm$8} & \textbf{21}\normalsize{$\pm$9} & 0\normalsize{$\pm$0} & 0\normalsize{$\pm$0} & 0\normalsize{$\pm$0} & 0\normalsize{$\pm$0} & 0\normalsize{$\pm$0} & 1\normalsize{$\pm$1} & 0\normalsize{$\pm$0} & 2\normalsize{$\pm$2} \\
antmaze-giant-navigate-singletask-task4-v0 & 0 & 3\normalsize{$\pm$6} & 21\normalsize{$\pm$9} & 2\normalsize{$\pm$5} & 26\normalsize{$\pm$12} & 42\normalsize{$\pm$10} & 37\normalsize{$\pm$5} & \textbf{55}\normalsize{$\pm$10} & \textbf{52}\normalsize{$\pm$11} & 0\normalsize{$\pm$0} & 0\normalsize{$\pm$0} & 0\normalsize{$\pm$0} & 0\normalsize{$\pm$0} & 12\normalsize{$\pm$20} & 30\normalsize{$\pm$12} & 13\normalsize{$\pm$25} & 40\normalsize{$\pm$14} \\
antmaze-giant-navigate-singletask-task5-v0 & 1 & 25\normalsize{$\pm$27} & 44\normalsize{$\pm$9} & 18\normalsize{$\pm$21} & 35\normalsize{$\pm$7} & 20\normalsize{$\pm$6} & 24\normalsize{$\pm$8} & 25\normalsize{$\pm$15} & 29\normalsize{$\pm$8} & 0\normalsize{$\pm$0} & 6\normalsize{$\pm$5} & 0\normalsize{$\pm$0} & 9\normalsize{$\pm$8} & 7\normalsize{$\pm$17} & \textbf{51}\normalsize{$\pm$7} & 8\normalsize{$\pm$20} & \textbf{54}\normalsize{$\pm$9} \\
\midrule
humanoidmaze-medium-navigate-singletask-task1-v0 $(*)$ & 1 & 26\normalsize{$\pm$17} & 38\normalsize{$\pm$24} & 28\normalsize{$\pm$18} & 40\normalsize{$\pm$30} & 74\normalsize{$\pm$15} & \textbf{85}\normalsize{$\pm$11} & 76\normalsize{$\pm$24} & \textbf{91}\normalsize{$\pm$6} & 0\normalsize{$\pm$0} & 11\normalsize{$\pm$6} & 0\normalsize{$\pm$0} & 19\normalsize{$\pm$9} & 17\normalsize{$\pm$14} & 47\normalsize{$\pm$25} & 21\normalsize{$\pm$17} & 52\normalsize{$\pm$27} \\
humanoidmaze-medium-navigate-singletask-task2-v0 & 1 & 96\normalsize{$\pm$3} & 76\normalsize{$\pm$24} & 97\normalsize{$\pm$2} & 74\normalsize{$\pm$26} & \textbf{98}\normalsize{$\pm$1} & \textbf{98}\normalsize{$\pm$1} & \textbf{98}\normalsize{$\pm$2} & \textbf{98}\normalsize{$\pm$1} & 1\normalsize{$\pm$1} & 20\normalsize{$\pm$5} & 1\normalsize{$\pm$1} & 25\normalsize{$\pm$5} & 86\normalsize{$\pm$21} & 70\normalsize{$\pm$32} & 88\normalsize{$\pm$21} & 70\normalsize{$\pm$33} \\
humanoidmaze-medium-navigate-singletask-task3-v0 & 6 & 46\normalsize{$\pm$33} & 33\normalsize{$\pm$31} & 36\normalsize{$\pm$32} & 26\normalsize{$\pm$33} & \textbf{81}\normalsize{$\pm$19} & 80\normalsize{$\pm$18} & \textbf{82}\normalsize{$\pm$31} & 78\normalsize{$\pm$20} & 0\normalsize{$\pm$0} & 16\normalsize{$\pm$10} & 0\normalsize{$\pm$0} & 19\normalsize{$\pm$13} & 79\normalsize{$\pm$22} & 43\normalsize{$\pm$33} & 75\normalsize{$\pm$25} & 36\normalsize{$\pm$34} \\
humanoidmaze-medium-navigate-singletask-task4-v0 & 0 & 14\normalsize{$\pm$15} & 41\normalsize{$\pm$14} & 14\normalsize{$\pm$17} & \textbf{58}\normalsize{$\pm$25} & 54\normalsize{$\pm$24} & 56\normalsize{$\pm$21} & 51\normalsize{$\pm$42} & \textbf{79}\normalsize{$\pm$30} & 0\normalsize{$\pm$0} & 3\normalsize{$\pm$3} & 0\normalsize{$\pm$0} & 9\normalsize{$\pm$5} & 5\normalsize{$\pm$6} & 19\normalsize{$\pm$19} & 2\normalsize{$\pm$3} & 21\normalsize{$\pm$25} \\
humanoidmaze-medium-navigate-singletask-task5-v0 & 2 & 88\normalsize{$\pm$23} & 91\normalsize{$\pm$15} & 91\normalsize{$\pm$18} & 91\normalsize{$\pm$19} & \textbf{99}\normalsize{$\pm$1} & \textbf{99}\normalsize{$\pm$1} & \textbf{99}\normalsize{$\pm$1} & \textbf{99}\normalsize{$\pm$1} & 11\normalsize{$\pm$5} & 46\normalsize{$\pm$5} & 16\normalsize{$\pm$9} & 53\normalsize{$\pm$5} & 98\normalsize{$\pm$1} & 89\normalsize{$\pm$16} & \textbf{99}\normalsize{$\pm$1} & 89\normalsize{$\pm$17} \\
\midrule
humanoidmaze-large-navigate-singletask-task1-v0 $(*)$ & 0 & 3\normalsize{$\pm$2} & 17\normalsize{$\pm$8} & 3\normalsize{$\pm$3} & 28\normalsize{$\pm$13} & 14\normalsize{$\pm$3} & 11\normalsize{$\pm$2} & \textbf{39}\normalsize{$\pm$5} & \textbf{42}\normalsize{$\pm$8} & 0\normalsize{$\pm$0} & 0\normalsize{$\pm$0} & 0\normalsize{$\pm$0} & 0\normalsize{$\pm$0} & 3\normalsize{$\pm$3} & 15\normalsize{$\pm$7} & 5\normalsize{$\pm$3} & 32\normalsize{$\pm$21} \\
humanoidmaze-large-navigate-singletask-task2-v0 & 0 & 0\normalsize{$\pm$0} & 0\normalsize{$\pm$0} & 0\normalsize{$\pm$0} & 0\normalsize{$\pm$0} & 0\normalsize{$\pm$0} & 0\normalsize{$\pm$0} & 0\normalsize{$\pm$0} & \textbf{2}\normalsize{$\pm$1} & 0\normalsize{$\pm$0} & 0\normalsize{$\pm$0} & 0\normalsize{$\pm$0} & 0\normalsize{$\pm$0} & 0\normalsize{$\pm$0} & 0\normalsize{$\pm$0} & 0\normalsize{$\pm$0} & 0\normalsize{$\pm$0} \\
humanoidmaze-large-navigate-singletask-task3-v0 & 1 & 14\normalsize{$\pm$5} & 19\normalsize{$\pm$9} & 12\normalsize{$\pm$9} & 30\normalsize{$\pm$21} & 24\normalsize{$\pm$10} & 27\normalsize{$\pm$4} & \textbf{72}\normalsize{$\pm$10} & \textbf{70}\normalsize{$\pm$8} & 0\normalsize{$\pm$0} & 0\normalsize{$\pm$0} & 0\normalsize{$\pm$0} & 0\normalsize{$\pm$0} & 20\normalsize{$\pm$7} & 26\normalsize{$\pm$11} & 18\normalsize{$\pm$9} & 52\normalsize{$\pm$25} \\
humanoidmaze-large-navigate-singletask-task4-v0 & 1 & 1\normalsize{$\pm$1} & 8\normalsize{$\pm$7} & 0\normalsize{$\pm$0} & 10\normalsize{$\pm$18} & 18\normalsize{$\pm$4} & 13\normalsize{$\pm$3} & \textbf{51}\normalsize{$\pm$7} & \textbf{40}\normalsize{$\pm$11} & 0\normalsize{$\pm$0} & 0\normalsize{$\pm$0} & 0\normalsize{$\pm$0} & 0\normalsize{$\pm$0} & 1\normalsize{$\pm$2} & 14\normalsize{$\pm$8} & 0\normalsize{$\pm$0} & 33\normalsize{$\pm$23} \\
humanoidmaze-large-navigate-singletask-task5-v0 & 0 & 1\normalsize{$\pm$2} & 14\normalsize{$\pm$12} & 1\normalsize{$\pm$3} & 27\normalsize{$\pm$24} & 18\normalsize{$\pm$6} & 12\normalsize{$\pm$3} & \textbf{48}\normalsize{$\pm$5} & \textbf{50}\normalsize{$\pm$8} & 0\normalsize{$\pm$0} & 0\normalsize{$\pm$0} & 0\normalsize{$\pm$0} & 0\normalsize{$\pm$0} & 2\normalsize{$\pm$2} & 13\normalsize{$\pm$10} & 3\normalsize{$\pm$5} & 24\normalsize{$\pm$21} \\
\midrule
antsoccer-arena-navigate-singletask-task1-v0 & 2 & \textbf{80}\normalsize{$\pm$2} & \textbf{80}\normalsize{$\pm$4} & 77\normalsize{$\pm$2} & 74\normalsize{$\pm$4} & 49\normalsize{$\pm$7} & 37\normalsize{$\pm$3} & 44\normalsize{$\pm$6} & 38\normalsize{$\pm$6} & 45\normalsize{$\pm$4} & 47\normalsize{$\pm$3} & 49\normalsize{$\pm$6} & 51\normalsize{$\pm$4} & 77\normalsize{$\pm$4} & 77\normalsize{$\pm$5} & 75\normalsize{$\pm$6} & 73\normalsize{$\pm$3} \\
antsoccer-arena-navigate-singletask-task2-v0 & 2 & \textbf{91}\normalsize{$\pm$1} & \textbf{92}\normalsize{$\pm$2} & 85\normalsize{$\pm$4} & 86\normalsize{$\pm$4} & 26\normalsize{$\pm$4} & 14\normalsize{$\pm$3} & 23\normalsize{$\pm$3} & 15\normalsize{$\pm$4} & 20\normalsize{$\pm$4} & 18\normalsize{$\pm$4} & 26\normalsize{$\pm$6} & 30\normalsize{$\pm$8} & 89\normalsize{$\pm$2} & 88\normalsize{$\pm$2} & 84\normalsize{$\pm$4} & 85\normalsize{$\pm$5} \\
antsoccer-arena-navigate-singletask-task3-v0 & 0 & \textbf{53}\normalsize{$\pm$5} & 49\normalsize{$\pm$4} & \textbf{53}\normalsize{$\pm$4} & 48\normalsize{$\pm$11} & 33\normalsize{$\pm$4} & 28\normalsize{$\pm$4} & 35\normalsize{$\pm$4} & 25\normalsize{$\pm$5} & 21\normalsize{$\pm$4} & 23\normalsize{$\pm$4} & 30\normalsize{$\pm$4} & 29\normalsize{$\pm$7} & 52\normalsize{$\pm$6} & 52\normalsize{$\pm$4} & 50\normalsize{$\pm$5} & \textbf{56}\normalsize{$\pm$3} \\
antsoccer-arena-navigate-singletask-task4-v0 $(*)$ & 1 & \textbf{43}\normalsize{$\pm$6} & 42\normalsize{$\pm$8} & 35\normalsize{$\pm$5} & 39\normalsize{$\pm$7} & 21\normalsize{$\pm$5} & 14\normalsize{$\pm$3} & 16\normalsize{$\pm$1} & 14\normalsize{$\pm$2} & 18\normalsize{$\pm$4} & 18\normalsize{$\pm$3} & 19\normalsize{$\pm$5} & 20\normalsize{$\pm$4} & \textbf{43}\normalsize{$\pm$6} & \textbf{43}\normalsize{$\pm$4} & 38\normalsize{$\pm$6} & \textbf{43}\normalsize{$\pm$6} \\
antsoccer-arena-navigate-singletask-task5-v0 & 0 & 35\normalsize{$\pm$9} & 34\normalsize{$\pm$6} & 26\normalsize{$\pm$10} & 29\normalsize{$\pm$7} & 22\normalsize{$\pm$5} & 9\normalsize{$\pm$2} & 18\normalsize{$\pm$2} & 9\normalsize{$\pm$1} & 8\normalsize{$\pm$2} & 7\normalsize{$\pm$1} & 12\normalsize{$\pm$4} & 15\normalsize{$\pm$4} & \textbf{42}\normalsize{$\pm$9} & 39\normalsize{$\pm$9} & \textbf{40}\normalsize{$\pm$10} & 36\normalsize{$\pm$10} \\
\midrule
cube-single-play-singletask-task1-v0 & 10 & 97\normalsize{$\pm$2} & 98\normalsize{$\pm$2} & 95\normalsize{$\pm$2} & 96\normalsize{$\pm$2} & 97\normalsize{$\pm$3} & 98\normalsize{$\pm$1} & 97\normalsize{$\pm$1} & 98\normalsize{$\pm$1} & \textbf{99}\normalsize{$\pm$2} & \textbf{99}\normalsize{$\pm$1} & \textbf{99}\normalsize{$\pm$1} & \textbf{99}\normalsize{$\pm$1} & 98\normalsize{$\pm$1} & 98\normalsize{$\pm$1} & 98\normalsize{$\pm$2} & 98\normalsize{$\pm$2} \\
cube-single-play-singletask-task2-v0 $(*)$ & 3 & 98\normalsize{$\pm$1} & 99\normalsize{$\pm$1} & 95\normalsize{$\pm$2} & 96\normalsize{$\pm$3} & 98\normalsize{$\pm$1} & 99\normalsize{$\pm$1} & 98\normalsize{$\pm$1} & 99\normalsize{$\pm$1} & 99\normalsize{$\pm$1} & \textbf{100}\normalsize{$\pm$0} & 99\normalsize{$\pm$0} & \textbf{100}\normalsize{$\pm$0} & 97\normalsize{$\pm$2} & 99\normalsize{$\pm$2} & 97\normalsize{$\pm$1} & 97\normalsize{$\pm$2} \\
cube-single-play-singletask-task3-v0 & 9 & 99\normalsize{$\pm$1} & 99\normalsize{$\pm$1} & 97\normalsize{$\pm$1} & 98\normalsize{$\pm$2} & 99\normalsize{$\pm$1} & 99\normalsize{$\pm$1} & 97\normalsize{$\pm$2} & 99\normalsize{$\pm$1} & \textbf{100}\normalsize{$\pm$0} & \textbf{100}\normalsize{$\pm$0} & \textbf{100}\normalsize{$\pm$0} & \textbf{100}\normalsize{$\pm$0} & 99\normalsize{$\pm$1} & \textbf{100}\normalsize{$\pm$0} & 99\normalsize{$\pm$1} & 99\normalsize{$\pm$1} \\
cube-single-play-singletask-task4-v0 & 2 & 94\normalsize{$\pm$3} & 98\normalsize{$\pm$1} & 95\normalsize{$\pm$4} & 96\normalsize{$\pm$2} & 96\normalsize{$\pm$1} & 95\normalsize{$\pm$2} & 92\normalsize{$\pm$3} & 95\normalsize{$\pm$3} & 98\normalsize{$\pm$1} & \textbf{99}\normalsize{$\pm$1} & 97\normalsize{$\pm$1} & \textbf{99}\normalsize{$\pm$1} & 95\normalsize{$\pm$3} & 98\normalsize{$\pm$1} & 96\normalsize{$\pm$2} & 97\normalsize{$\pm$1} \\
cube-single-play-singletask-task5-v0 & 3 & 93\normalsize{$\pm$2} & 95\normalsize{$\pm$2} & 91\normalsize{$\pm$3} & 93\normalsize{$\pm$2} & 95\normalsize{$\pm$2} & 94\normalsize{$\pm$3} & 92\normalsize{$\pm$3} & 95\normalsize{$\pm$2} & 94\normalsize{$\pm$3} & \textbf{97}\normalsize{$\pm$2} & 96\normalsize{$\pm$1} & \textbf{97}\normalsize{$\pm$1} & 92\normalsize{$\pm$3} & \textbf{98}\normalsize{$\pm$1} & 95\normalsize{$\pm$2} & \textbf{97}\normalsize{$\pm$2} \\
\midrule
cube-double-play-singletask-task1-v0 & 8 & 64\normalsize{$\pm$5} & 63\normalsize{$\pm$7} & 63\normalsize{$\pm$5} & 55\normalsize{$\pm$9} & 25\normalsize{$\pm$7} & 28\normalsize{$\pm$9} & 26\normalsize{$\pm$6} & 22\normalsize{$\pm$8} & 66\normalsize{$\pm$6} & 77\normalsize{$\pm$5} & \textbf{80}\normalsize{$\pm$5} & \textbf{81}\normalsize{$\pm$6} & 67\normalsize{$\pm$5} & 72\normalsize{$\pm$3} & 72\normalsize{$\pm$7} & 71\normalsize{$\pm$7} \\
cube-double-play-singletask-task2-v0 $(*)$ & 0 & 37\normalsize{$\pm$6} & 37\normalsize{$\pm$8} & 50\normalsize{$\pm$7} & 50\normalsize{$\pm$6} & 8\normalsize{$\pm$3} & 13\normalsize{$\pm$4} & 8\normalsize{$\pm$3} & 10\normalsize{$\pm$3} & 44\normalsize{$\pm$15} & 41\normalsize{$\pm$9} & 53\normalsize{$\pm$10} & 58\normalsize{$\pm$5} & 41\normalsize{$\pm$8} & 39\normalsize{$\pm$6} & \textbf{62}\normalsize{$\pm$5} & \textbf{64}\normalsize{$\pm$6} \\
cube-double-play-singletask-task3-v0 & 0 & 23\normalsize{$\pm$6} & 23\normalsize{$\pm$6} & 45\normalsize{$\pm$8} & 51\normalsize{$\pm$7} & 6\normalsize{$\pm$2} & 9\normalsize{$\pm$2} & 5\normalsize{$\pm$3} & 8\normalsize{$\pm$1} & 41\normalsize{$\pm$13} & 38\normalsize{$\pm$7} & \textbf{56}\normalsize{$\pm$9} & \textbf{58}\normalsize{$\pm$4} & 28\normalsize{$\pm$8} & 22\normalsize{$\pm$4} & 55\normalsize{$\pm$6} & 54\normalsize{$\pm$8} \\
cube-double-play-singletask-task4-v0 & 0 & 6\normalsize{$\pm$2} & 5\normalsize{$\pm$2} & 9\normalsize{$\pm$3} & 8\normalsize{$\pm$4} & 1\normalsize{$\pm$1} & 1\normalsize{$\pm$1} & 1\normalsize{$\pm$1} & 1\normalsize{$\pm$1} & 9\normalsize{$\pm$3} & 10\normalsize{$\pm$4} & \textbf{14}\normalsize{$\pm$4} & \textbf{12}\normalsize{$\pm$3} & 6\normalsize{$\pm$3} & 5\normalsize{$\pm$3} & \textbf{12}\normalsize{$\pm$4} & \textbf{12}\normalsize{$\pm$5} \\
cube-double-play-singletask-task5-v0 & 0 & 18\normalsize{$\pm$10} & 21\normalsize{$\pm$15} & 37\normalsize{$\pm$15} & 40\normalsize{$\pm$18} & 8\normalsize{$\pm$3} & 14\normalsize{$\pm$6} & 9\normalsize{$\pm$4} & 15\normalsize{$\pm$5} & 51\normalsize{$\pm$13} & 54\normalsize{$\pm$4} & \textbf{61}\normalsize{$\pm$5} & \textbf{68}\normalsize{$\pm$6} & 9\normalsize{$\pm$5} & 10\normalsize{$\pm$4} & 47\normalsize{$\pm$10} & 43\normalsize{$\pm$10} \\
\midrule
scene-play-singletask-task1-v0 & 19 & \textbf{100}\normalsize{$\pm$0} & \textbf{100}\normalsize{$\pm$0} & \textbf{100}\normalsize{$\pm$0} & \textbf{100}\normalsize{$\pm$0} & 98\normalsize{$\pm$2} & 99\normalsize{$\pm$1} & 97\normalsize{$\pm$1} & 99\normalsize{$\pm$1} & \textbf{100}\normalsize{$\pm$0} & \textbf{100}\normalsize{$\pm$0} & \textbf{100}\normalsize{$\pm$0} & \textbf{100}\normalsize{$\pm$0} & \textbf{100}\normalsize{$\pm$0} & \textbf{100}\normalsize{$\pm$0} & \textbf{100}\normalsize{$\pm$0} & \textbf{100}\normalsize{$\pm$0} \\
scene-play-singletask-task2-v0 $(*)$ & 1 & 81\normalsize{$\pm$10} & 81\normalsize{$\pm$8} & 95\normalsize{$\pm$3} & 97\normalsize{$\pm$3} & 58\normalsize{$\pm$12} & 29\normalsize{$\pm$10} & 45\normalsize{$\pm$14} & 22\normalsize{$\pm$10} & \textbf{99}\normalsize{$\pm$1} & \textbf{99}\normalsize{$\pm$1} & \textbf{99}\normalsize{$\pm$1} & \textbf{100}\normalsize{$\pm$0} & 84\normalsize{$\pm$7} & 82\normalsize{$\pm$6} & 97\normalsize{$\pm$2} & 96\normalsize{$\pm$1} \\
scene-play-singletask-task3-v0 & 1 & 96\normalsize{$\pm$2} & 97\normalsize{$\pm$2} & 96\normalsize{$\pm$3} & 97\normalsize{$\pm$1} & 41\normalsize{$\pm$9} & 37\normalsize{$\pm$9} & 43\normalsize{$\pm$5} & 38\normalsize{$\pm$9} & 93\normalsize{$\pm$5} & 94\normalsize{$\pm$3} & 93\normalsize{$\pm$2} & 92\normalsize{$\pm$4} & 97\normalsize{$\pm$2} & \textbf{98}\normalsize{$\pm$1} & \textbf{98}\normalsize{$\pm$2} & \textbf{98}\normalsize{$\pm$2} \\
scene-play-singletask-task4-v0 & 2 & 13\normalsize{$\pm$7} & 7\normalsize{$\pm$4} & 2\normalsize{$\pm$2} & 1\normalsize{$\pm$1} & 0\normalsize{$\pm$0} & 0\normalsize{$\pm$0} & 0\normalsize{$\pm$0} & 0\normalsize{$\pm$0} & \textbf{22}\normalsize{$\pm$22} & 1\normalsize{$\pm$1} & \textbf{22}\normalsize{$\pm$13} & 1\normalsize{$\pm$1} & 7\normalsize{$\pm$6} & 6\normalsize{$\pm$4} & 1\normalsize{$\pm$1} & 2\normalsize{$\pm$3} \\
scene-play-singletask-task5-v0 & 0 & 0\normalsize{$\pm$0} & 0\normalsize{$\pm$0} & 0\normalsize{$\pm$0} & 0\normalsize{$\pm$0} & 0\normalsize{$\pm$0} & 0\normalsize{$\pm$0} & 0\normalsize{$\pm$0} & 0\normalsize{$\pm$0} & 0\normalsize{$\pm$0} & 0\normalsize{$\pm$0} & 0\normalsize{$\pm$0} & 0\normalsize{$\pm$0} & 0\normalsize{$\pm$0} & 0\normalsize{$\pm$0} & 0\normalsize{$\pm$0} & 0\normalsize{$\pm$0} \\
\midrule
puzzle-3x3-play-singletask-task1-v0 & 5 & 91\normalsize{$\pm$3} & 99\normalsize{$\pm$1} & 99\normalsize{$\pm$1} & \textbf{100}\normalsize{$\pm$0} & 98\normalsize{$\pm$2} & 98\normalsize{$\pm$1} & 99\normalsize{$\pm$1} & 99\normalsize{$\pm$2} & 97\normalsize{$\pm$1} & 99\normalsize{$\pm$1} & 99\normalsize{$\pm$1} & 99\normalsize{$\pm$1} & 90\normalsize{$\pm$5} & 99\normalsize{$\pm$1} & 96\normalsize{$\pm$2} & \textbf{100}\normalsize{$\pm$0} \\
puzzle-3x3-play-singletask-task2-v0 & 1 & 14\normalsize{$\pm$4} & 97\normalsize{$\pm$2} & 4\normalsize{$\pm$2} & 99\normalsize{$\pm$1} & 62\normalsize{$\pm$9} & 66\normalsize{$\pm$8} & 85\normalsize{$\pm$8} & 92\normalsize{$\pm$4} & 62\normalsize{$\pm$4} & 69\normalsize{$\pm$4} & 73\normalsize{$\pm$7} & 81\normalsize{$\pm$2} & 17\normalsize{$\pm$3} & \textbf{100}\normalsize{$\pm$0} & 14\normalsize{$\pm$3} & \textbf{100}\normalsize{$\pm$0} \\
puzzle-3x3-play-singletask-task3-v0 & 1 & 9\normalsize{$\pm$3} & 84\normalsize{$\pm$8} & 4\normalsize{$\pm$3} & \textbf{98}\normalsize{$\pm$2} & 46\normalsize{$\pm$5} & 52\normalsize{$\pm$4} & 66\normalsize{$\pm$8} & 67\normalsize{$\pm$5} & 30\normalsize{$\pm$7} & 46\normalsize{$\pm$5} & 38\normalsize{$\pm$7} & 59\normalsize{$\pm$4} & 12\normalsize{$\pm$2} & 97\normalsize{$\pm$1} & 9\normalsize{$\pm$4} & \textbf{100}\normalsize{$\pm$0} \\
puzzle-3x3-play-singletask-task4-v0 $(*)$ & 1 & 12\normalsize{$\pm$5} & 88\normalsize{$\pm$6} & 22\normalsize{$\pm$10} & \textbf{99}\normalsize{$\pm$1} & 46\normalsize{$\pm$8} & 41\normalsize{$\pm$6} & 58\normalsize{$\pm$9} & 60\normalsize{$\pm$8} & 33\normalsize{$\pm$3} & 47\normalsize{$\pm$5} & 43\normalsize{$\pm$5} & 57\normalsize{$\pm$5} & 13\normalsize{$\pm$2} & 96\normalsize{$\pm$3} & 21\normalsize{$\pm$7} & \textbf{100}\normalsize{$\pm$0} \\
puzzle-3x3-play-singletask-task5-v0 & 1 & 19\normalsize{$\pm$6} & 90\normalsize{$\pm$2} & 16\normalsize{$\pm$12} & \textbf{99}\normalsize{$\pm$1} & 40\normalsize{$\pm$5} & 40\normalsize{$\pm$9} & 66\normalsize{$\pm$11} & 63\normalsize{$\pm$6} & 43\normalsize{$\pm$6} & 47\normalsize{$\pm$4} & 52\normalsize{$\pm$7} & 53\normalsize{$\pm$6} & 20\normalsize{$\pm$5} & 97\normalsize{$\pm$2} & 22\normalsize{$\pm$11} & \textbf{100}\normalsize{$\pm$0} \\
\midrule
puzzle-4x4-play-singletask-task1-v0 & 1 & 38\normalsize{$\pm$3} & 38\normalsize{$\pm$3} & \textbf{67}\normalsize{$\pm$8} & \textbf{68}\normalsize{$\pm$9} & 43\normalsize{$\pm$4} & 41\normalsize{$\pm$6} & 48\normalsize{$\pm$8} & 48\normalsize{$\pm$7} & 43\normalsize{$\pm$5} & 46\normalsize{$\pm$6} & 63\normalsize{$\pm$6} & 65\normalsize{$\pm$6} & 34\normalsize{$\pm$6} & 40\normalsize{$\pm$2} & 66\normalsize{$\pm$6} & 65\normalsize{$\pm$7} \\
puzzle-4x4-play-singletask-task2-v0 & 0 & 15\normalsize{$\pm$3} & 15\normalsize{$\pm$3} & 7\normalsize{$\pm$3} & 6\normalsize{$\pm$4} & \textbf{22}\normalsize{$\pm$4} & \textbf{22}\normalsize{$\pm$4} & \textbf{22}\normalsize{$\pm$6} & \textbf{23}\normalsize{$\pm$5} & 16\normalsize{$\pm$4} & 18\normalsize{$\pm$4} & 19\normalsize{$\pm$4} & 18\normalsize{$\pm$2} & 15\normalsize{$\pm$3} & 15\normalsize{$\pm$3} & 14\normalsize{$\pm$3} & 13\normalsize{$\pm$6} \\
puzzle-4x4-play-singletask-task3-v0 & 0 & 21\normalsize{$\pm$3} & 22\normalsize{$\pm$3} & \textbf{74}\normalsize{$\pm$5} & \textbf{80}\normalsize{$\pm$7} & 34\normalsize{$\pm$6} & 34\normalsize{$\pm$6} & 54\normalsize{$\pm$4} & 46\normalsize{$\pm$7} & 41\normalsize{$\pm$4} & 45\normalsize{$\pm$3} & 56\normalsize{$\pm$4} & 57\normalsize{$\pm$5} & 21\normalsize{$\pm$4} & 21\normalsize{$\pm$4} & 68\normalsize{$\pm$7} & 71\normalsize{$\pm$5} \\
puzzle-4x4-play-singletask-task4-v0 $(*)$ & 0 & 11\normalsize{$\pm$3} & 13\normalsize{$\pm$3} & 28\normalsize{$\pm$10} & 27\normalsize{$\pm$7} & 21\normalsize{$\pm$4} & 19\normalsize{$\pm$3} & 27\normalsize{$\pm$6} & 25\normalsize{$\pm$4} & 18\normalsize{$\pm$3} & 21\normalsize{$\pm$4} & 24\normalsize{$\pm$3} & \textbf{30}\normalsize{$\pm$4} & 12\normalsize{$\pm$2} & 12\normalsize{$\pm$3} & 26\normalsize{$\pm$5} & \textbf{29}\normalsize{$\pm$5} \\
puzzle-4x4-play-singletask-task5-v0 & 0 & 12\normalsize{$\pm$3} & 10\normalsize{$\pm$3} & 4\normalsize{$\pm$3} & 5\normalsize{$\pm$2} & 16\normalsize{$\pm$3} & 16\normalsize{$\pm$5} & 16\normalsize{$\pm$4} & \textbf{19}\normalsize{$\pm$6} & 13\normalsize{$\pm$2} & 14\normalsize{$\pm$3} & 16\normalsize{$\pm$4} & \textbf{19}\normalsize{$\pm$2} & 11\normalsize{$\pm$2} & 10\normalsize{$\pm$2} & 10\normalsize{$\pm$3} & 12\normalsize{$\pm$3} \\
\bottomrule
\end{tabular}%
}
\end{table}

\newpage

\subsection{Learning Curves}
\label{appendix-expriments:learning_curves}

\begin{figure}[!ht]
\centering
\includegraphics[width=\textwidth]{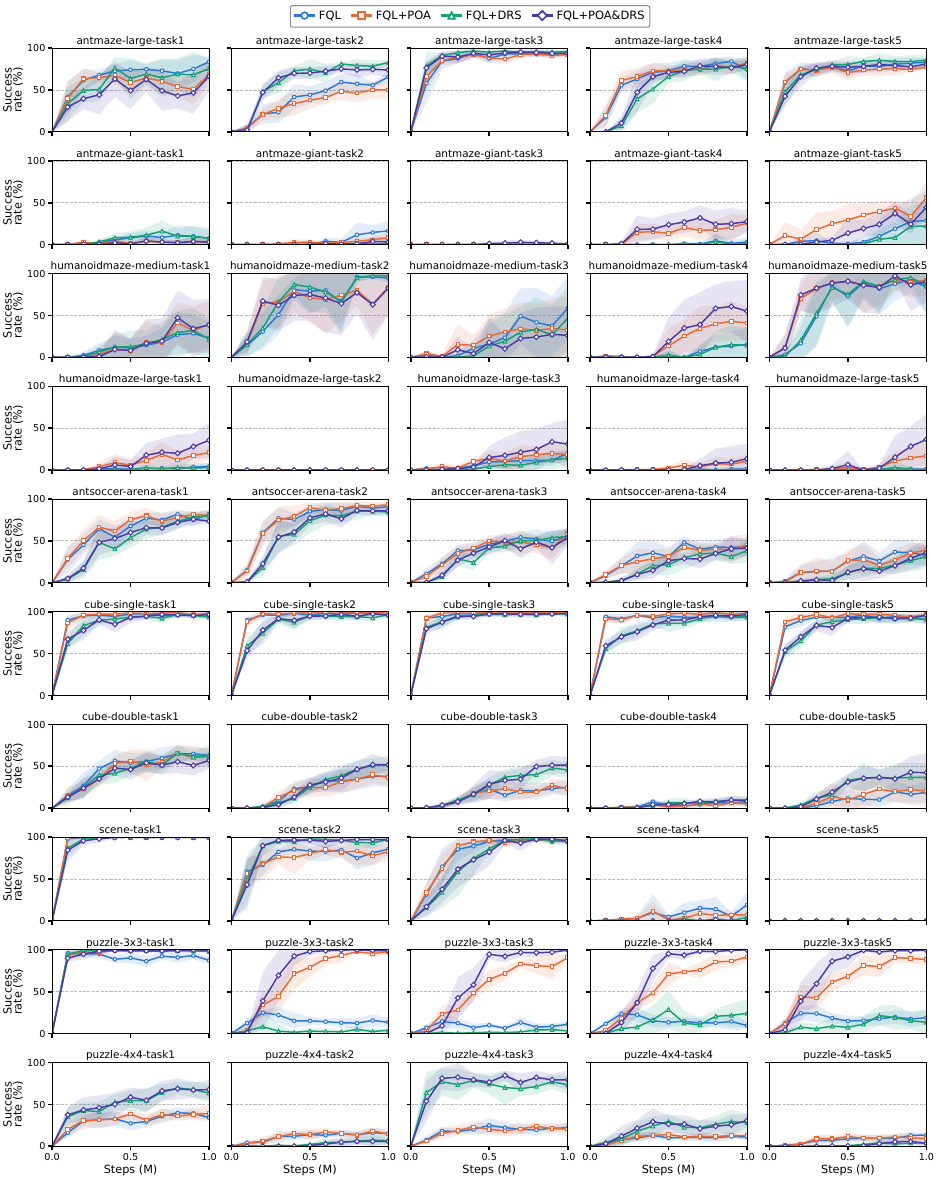}
\caption{\textbf{Task-level learning curves of the FQL variants}, corresponding to the \emph{FQL Variants} columns of Table~\ref{appendix-expriments:ogbench_full_results}.}
\label{appendix-expriments:curve_task_fql}
\end{figure}

\begin{figure}[!ht]
\centering
\includegraphics[width=\textwidth]{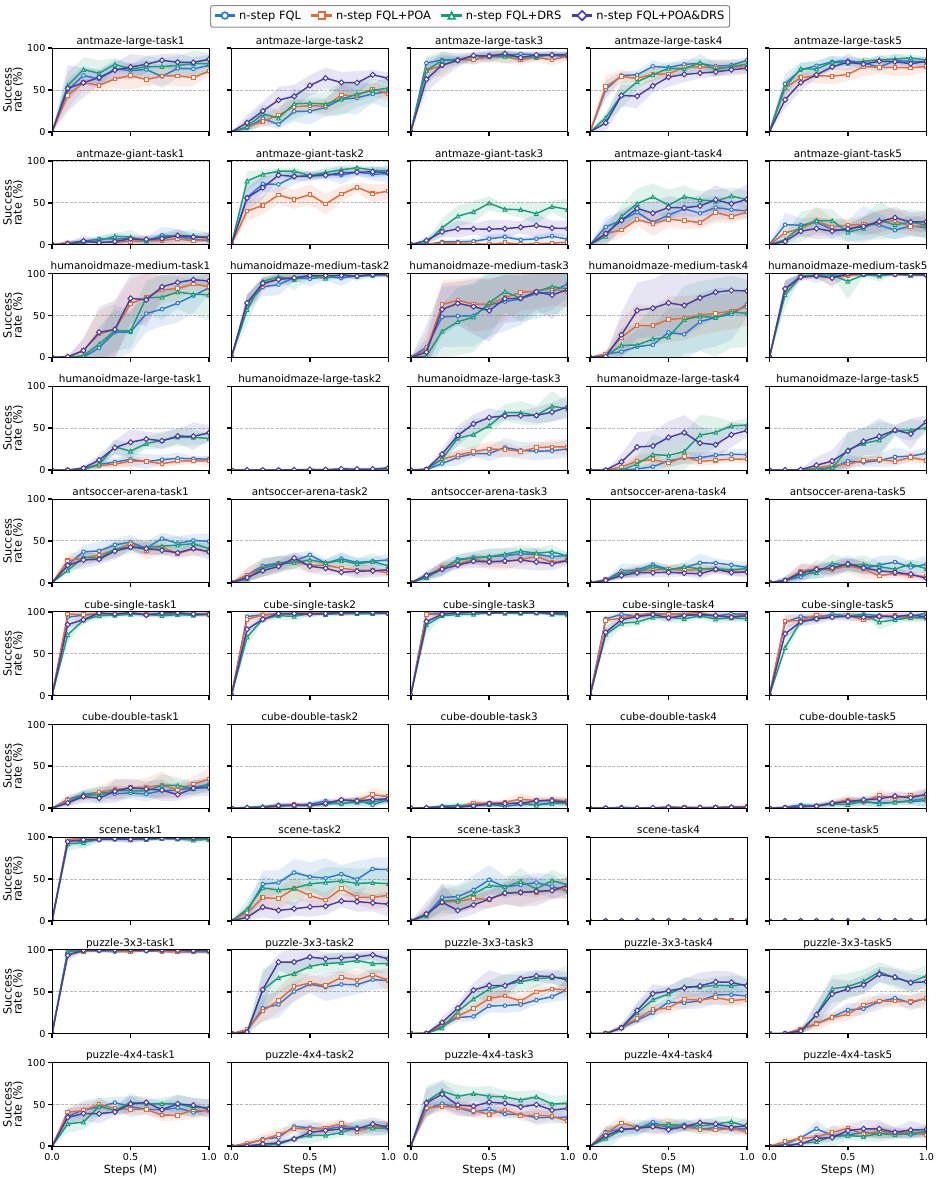}
\caption{\textbf{Task-level learning curves of the $n$-step FQL variants}, corresponding to the \emph{$n$-step FQL Variants} columns of Table~\ref{appendix-expriments:ogbench_full_results}.}
\label{appendix-expriments:curve_task_nstepfql}
\end{figure}

\begin{figure}[!ht]
\centering
\includegraphics[width=\textwidth]{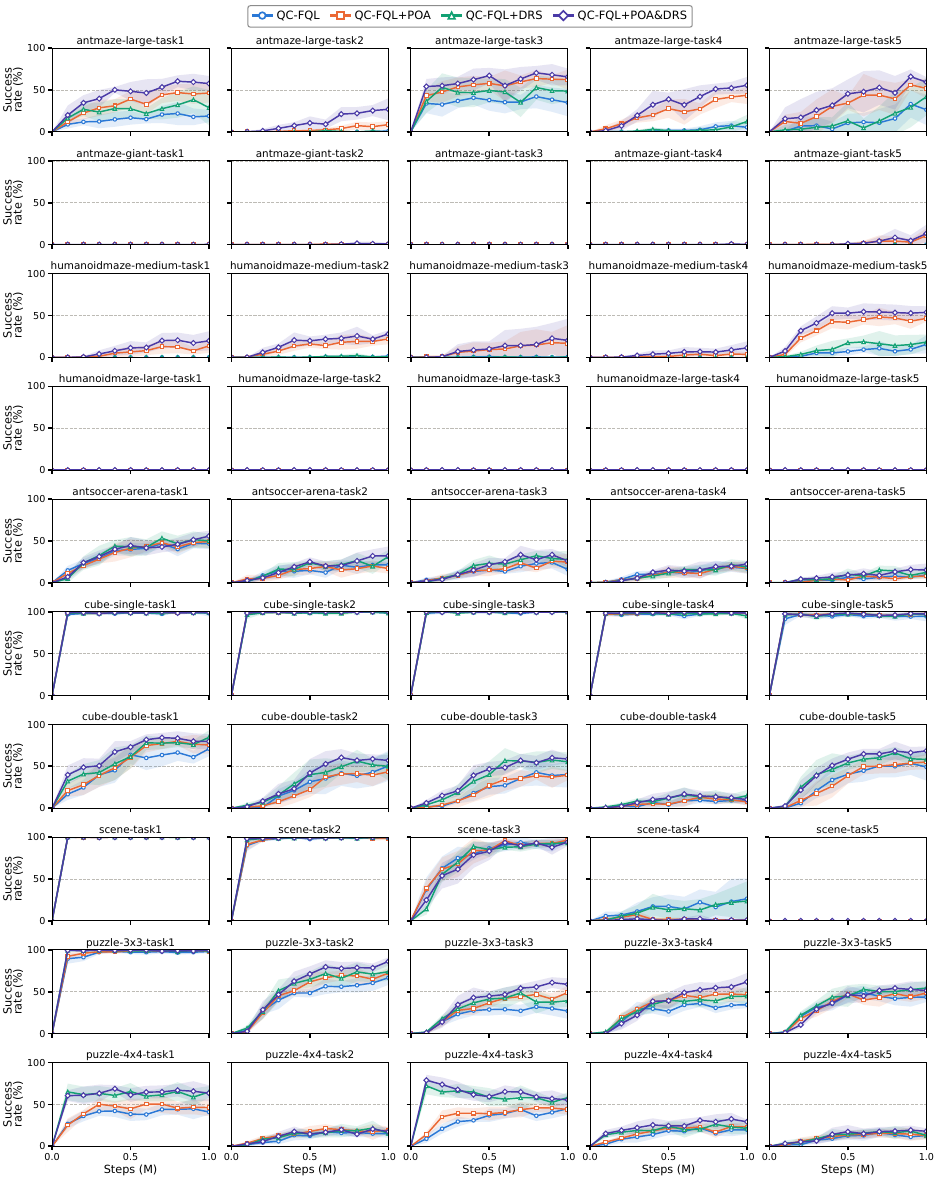}
\caption{\textbf{Task-level learning curves of the QC-FQL variants}, corresponding to the \emph{QC-FQL Variants} columns of Table~\ref{appendix-expriments:ogbench_full_results}.}
\label{appendix-expriments:curve_task_qcfql}
\end{figure}

\begin{figure}[!ht]
\centering
\includegraphics[width=\textwidth]{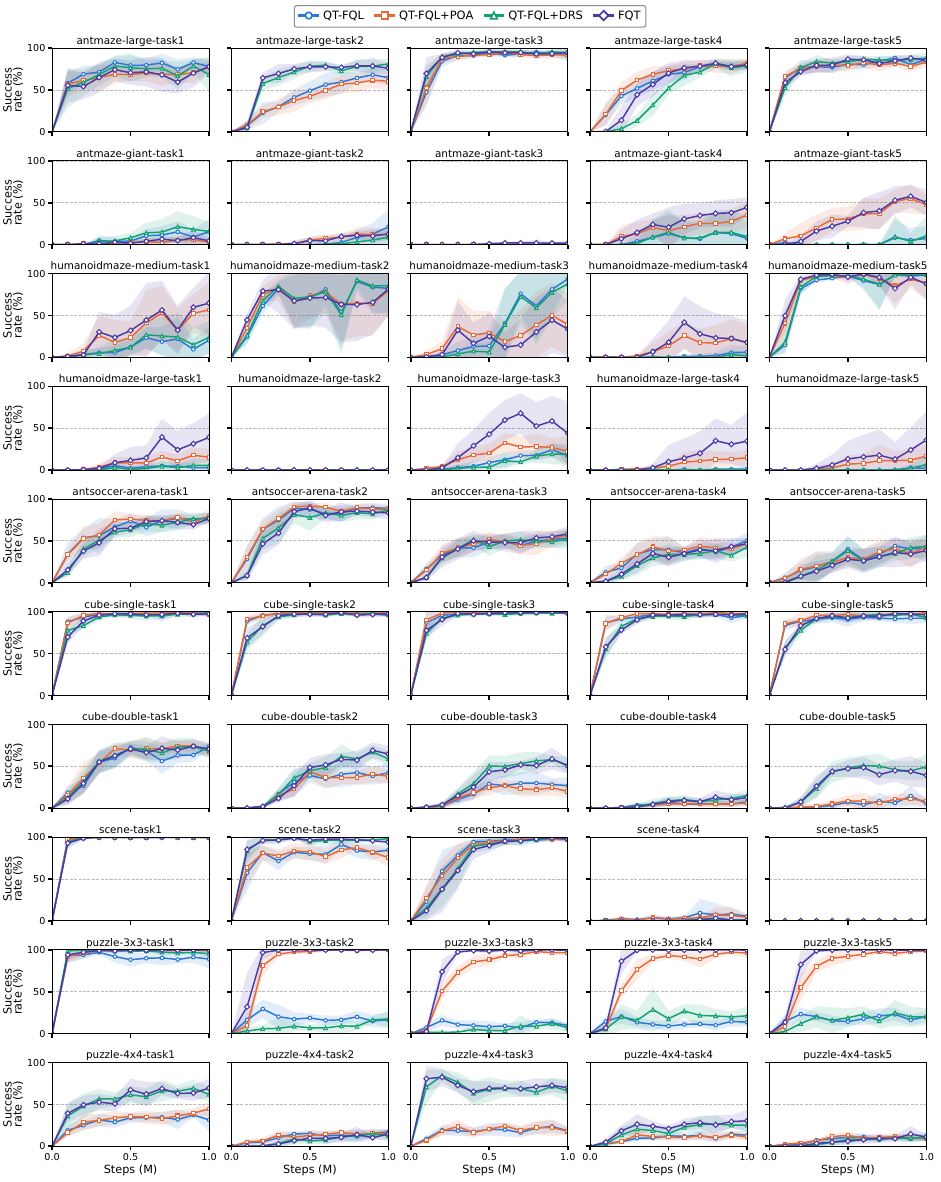}
\caption{\textbf{Task-level learning curves of the QT-FQL variants}, where QT-FQL+POA\&DRS is FQT, corresponding to the \emph{QT-FQL Variants} columns of Table~\ref{appendix-expriments:ogbench_full_results}.}
\label{appendix-expriments:curve_task_qtfql}
\end{figure}

We provide task-level learning curves for the offline RL methods reported in Tables~\ref{expriments:component_analysis_results} and~\ref{appendix-expriments:ogbench_full_results}: the FQL variants (Figure~\ref{appendix-expriments:curve_task_fql}), the $n$-step FQL variants (Figure~\ref{appendix-expriments:curve_task_nstepfql}), the QC-FQL variants (Figure~\ref{appendix-expriments:curve_task_qcfql}), and the QT-FQL variants (Figure~\ref{appendix-expriments:curve_task_qtfql}).
All curves use the configurations of the corresponding columns of Table~\ref{appendix-expriments:ogbench_full_results} and show the averaged performances over 8~random seeds, with shaded regions indicating the standard deviation.

\newpage

\newpage

\newpage

\newpage
\subsection{Ablation Studies}
\label{appendix-ablation-2:ablated_FQT}

\begin{figure}[h]
    \centering
    \begin{subfigure}[t]{0.32\textwidth}
        \centering
        \includegraphics[width=\linewidth]{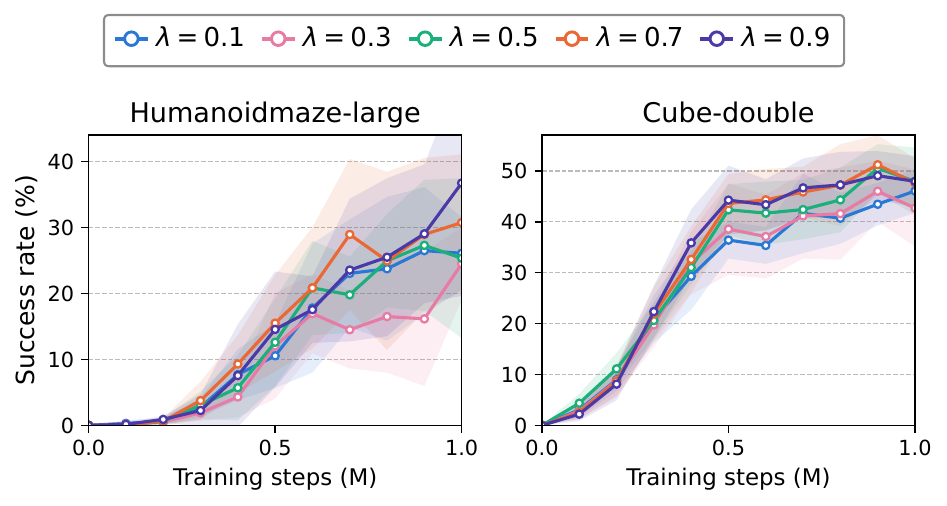}
        \vspace{-0.6cm}
        \caption{Across $\lambda$}
        \label{subfig:ablation_lambda}
    \end{subfigure}
    \begin{subfigure}[t]{0.32\textwidth}
        \centering
        \includegraphics[width=\linewidth]{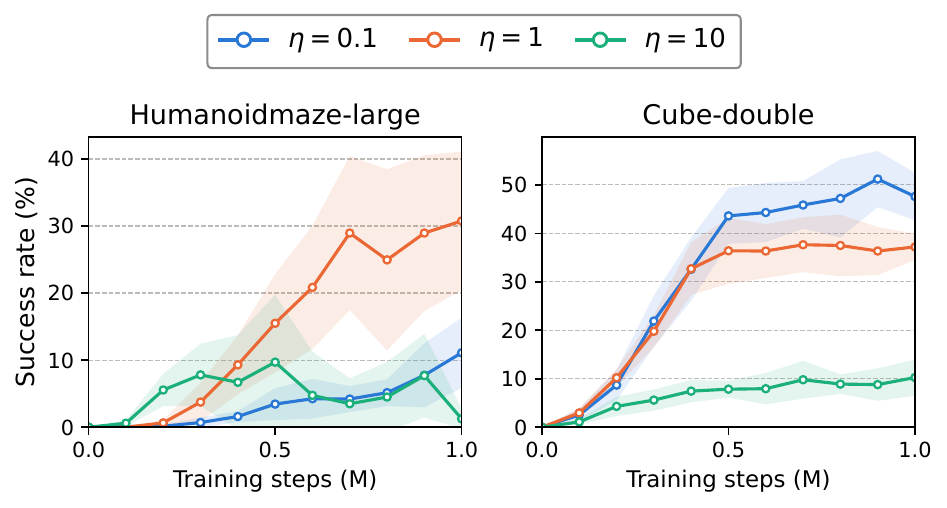}
        \vspace{-0.6cm}
        \caption{Across $\eta$}
        \label{subfig:ablation_eta}
    \end{subfigure}
    \begin{subfigure}[t]{0.32\textwidth}
        \centering
        \includegraphics[width=\linewidth]{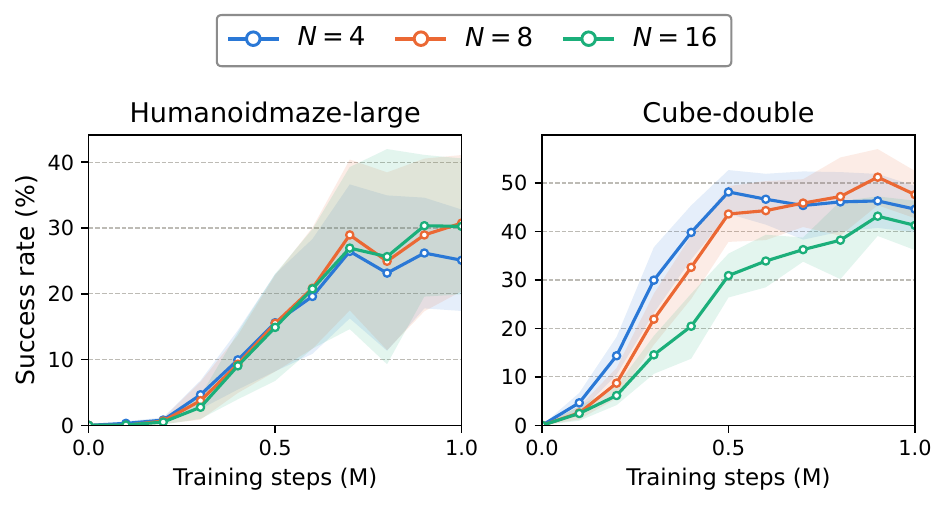}
        \vspace{-0.6cm}
        \caption{Across $N$}
        \label{subfig:ablation_N}
    \end{subfigure}

    \vspace{0.1cm}
    \begin{subfigure}[t]{0.32\textwidth}
        \centering
        \includegraphics[width=\linewidth]{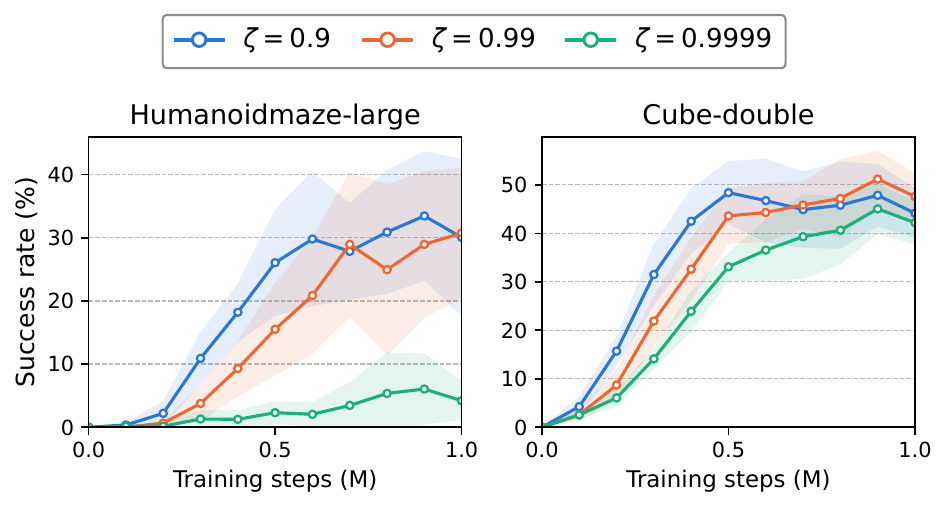}
        \vspace{-0.6cm}
        \caption{Across $\zeta$}
        \label{subfig:ablation_zeta}
    \end{subfigure}
    \begin{subfigure}[t]{0.32\textwidth}
        \centering
        \includegraphics[width=\linewidth]{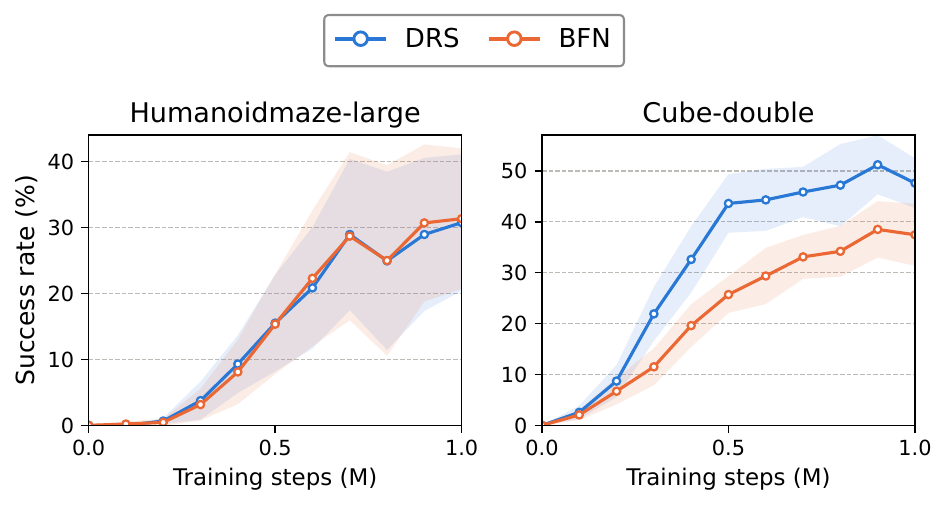}
        \vspace{-0.6cm}
        \caption{DRS vs.\ BFN}
        \label{subfig:ablation_drs_bfn}
    \end{subfigure}
    \begin{subfigure}[t]{0.32\textwidth}
        \centering
        \includegraphics[width=\linewidth]{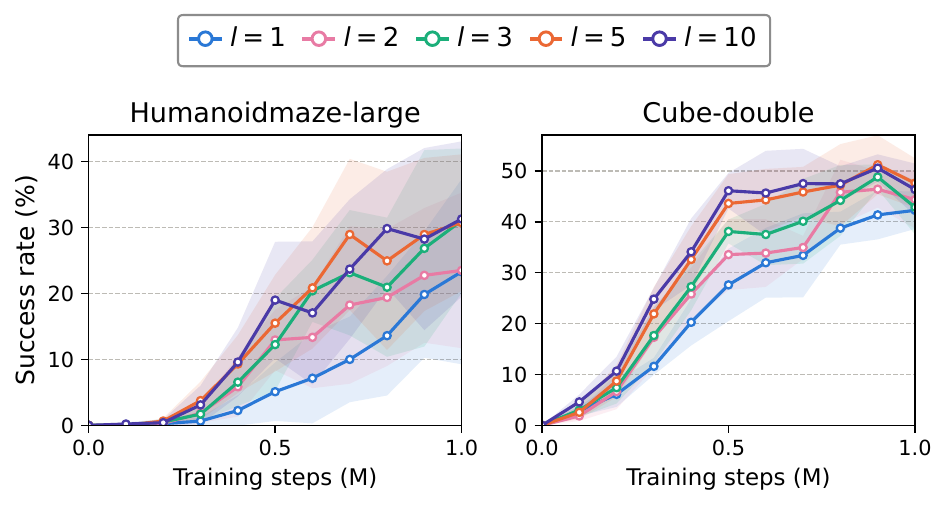}
        \vspace{-0.6cm}
        \caption{Across $\ell$}
        \label{subfig:ablation_length}
    \end{subfigure}

    \caption{\textbf{Sensitivity and action-selection analysis} of FQT on \texttt{humanoidmaze-large} and \texttt{cube-double}:
    (a) trace-decay parameter $\lambda$,
    (b) critic penalization coefficient $\eta$ for POA,
    (c) number of candidate actions $N$ for DRS,
    (d) OOD identification threshold $\zeta$,
    (e) comparison of DRS with best-of-$N$ (BFN), which selects the highest-Q candidate without density-ratio-based OOD filtering,
    and (f) sub-trajectory length $\ell$ for multi-step critic learning.
    For each task category, curves indicate the mean performance over 8~random seeds averaged across 5~singletasks, with shaded regions indicating the standard deviation.}
    \label{fig:ablation_hyperparameters}
\end{figure}
Figure~\ref{fig:ablation_hyperparameters} shows the sensitivity of FQT to key hyperparameters, as well as the effect of DRS compared with best-of-$N$ (BFN) action selection, which directly selects the candidate action with the highest Q-value without using the conditional density ratio estimator for OOD filtering.

In Figure~\ref{subfig:ablation_lambda}, FQT tends to be robust to $\lambda$ on both task categories, maintaining comparable performance even with large $\lambda$ values.
In Figure~\ref{subfig:ablation_eta}, selecting an appropriate critic penalization coefficient $\eta$ is important. Moderate penalization performs best on \texttt{humanoidmaze-large}, whereas weaker penalization is preferred on \texttt{cube-double}, while overly strong penalization degrades performance on both task categories.
In Figure~\ref{subfig:ablation_N}, increasing $N$ tends to improve performance on \texttt{humanoidmaze-large}, whereas on \texttt{cube-double}, further increasing $N$ does not consistently improve performance. These results suggest that an appropriate choice of $N$ can be important for DRS.
In Figure~\ref{subfig:ablation_zeta}, an overly large $\zeta$ degrades performance, particularly on \texttt{humanoidmaze-large}. Since a larger $\zeta$ makes the OOD criterion more permissive, an appropriate choice of $\zeta$ is important for effectively handling potentially OOD actions.
Lemma~\ref{lemma:gamma_margin} offers an explanation: OOD actions are guaranteed to be identified only when the estimation error of $\Gamma_w$ is at most the margin $1-\zeta$, so an overly large $\zeta$ may leave OOD actions undetected.
In Figure~\ref{subfig:ablation_drs_bfn}, DRS outperforms BFN on \texttt{cube-double} while achieving comparable performance on \texttt{humanoidmaze-large}. This may support the benefit of filtering potentially OOD candidate actions using the conditional density ratio estimator before Q-value-based action selection.
In Figure~\ref{subfig:ablation_length}, we vary the sub-trajectory length $\ell$ used for the multi-step target, where $\ell=1$ reduces FQT to one-step critic learning (FQL+POA\&DRS). Longer sub-trajectories consistently accelerate learning on both task categories, and $\ell=1$ is the slowest and lowest-performing setting throughout training. On \texttt{humanoidmaze-large}, performance improves up to $\ell=3$ and then remains comparable for $\ell\in\{3,5,10\}$, while on \texttt{cube-double}, $\ell\in\{5,10\}$ learns fastest and reaches the highest final performance.

\newpage
\subsubsection{Joint Hyperparameter Sensitivity}
\label{appendix-ablation-2:joint_sensitivity}

\begin{figure}[h]
    \centering
    \begin{subfigure}[t]{\textwidth}
        \centering
        \includegraphics[width=0.7\linewidth]{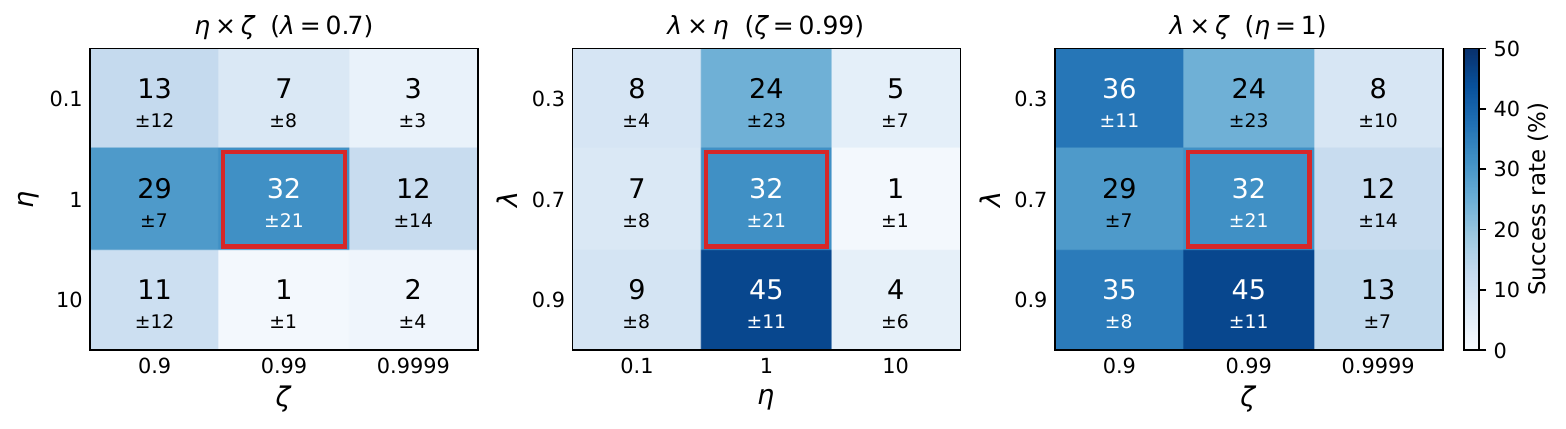}
        \caption{humanoidmaze-large-navigate-singletask-task1-v0}
        \label{subfig:joint_sensitivity_humanoidmaze_large}
    \end{subfigure}

    \vspace{0.1cm}
    \begin{subfigure}[t]{\textwidth}
        \centering
        \includegraphics[width=0.7\linewidth]{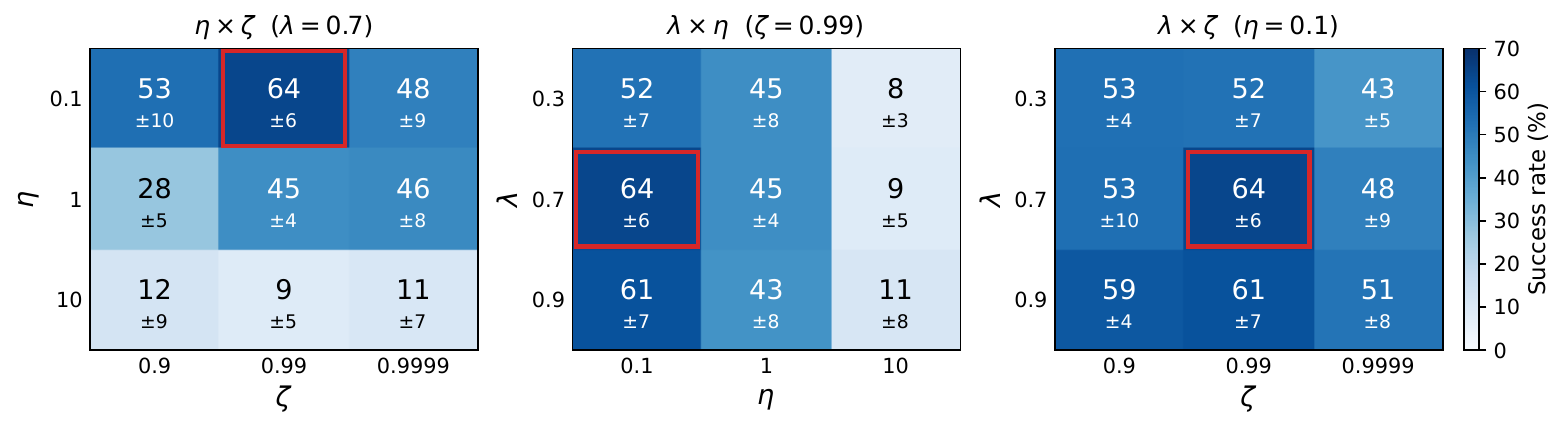}
        \caption{cube-double-play-singletask-task2-v0}
        \label{subfig:joint_sensitivity_cube_double}
    \end{subfigure}
    \caption{\textbf{Joint hyperparameter sensitivity} of FQT on the default tasks of \texttt{humanoidmaze-large} and \texttt{cube-double}. Each panel varies two of $(\lambda,\eta,\zeta)$ jointly while the third is fixed to its default value. Each cell reports the success rate (\%) averaged over the last three evaluations (800K, 900K, and 1M gradient steps), as mean $\pm$ standard deviation over 8~seeds. The red box marks the default configuration, $(\lambda,\eta,\zeta)=(0.7,1.0,0.99)$ for \texttt{humanoidmaze-large} and $(0.7,0.1,0.99)$ for \texttt{cube-double}.}
    \label{fig:joint_sensitivity}
\end{figure}

The ablations in Figure~\ref{fig:ablation_hyperparameters} vary one hyperparameter at a time. To examine whether the hyperparameters of FQT interact, we additionally vary each pair of $(\lambda,\eta,\zeta)$ jointly on a $3\times3$ grid on the default tasks of \texttt{humanoidmaze-large} and \texttt{cube-double}, with the remaining one fixed to its default value (Figure~\ref{fig:joint_sensitivity}).
The same trends hold on both tasks: $\eta$ is the dominant factor, and its best value ($\eta=1$ on \texttt{humanoidmaze-large} and $\eta=0.1$ on \texttt{cube-double}) remains the best for every $\lambda$ and $\zeta$, while an overly permissive $\zeta=0.9999$ lowers performance for every $\lambda$, and $\lambda$ has a comparatively small effect.

\newpage
\subsection{Analysis of the Conditional Density Ratio Estimator}
\label{appendix-ablation-1:gamma_w}
The conditional density ratio estimator $\Gamma_w$ is used in three parts of FQT: estimating the importance-sampling ratio, identifying OOD actions for POA, and filtering OOD candidate actions for DRS.
We analyze whether the learned $\Gamma_w$ provides meaningful signals for multi-step trace weighting and pointwise OOD action identification.
\begin{figure}[h]
    \centering
    \begin{subfigure}[t]{0.62\textwidth}
        \centering
        \includegraphics[width=\linewidth]{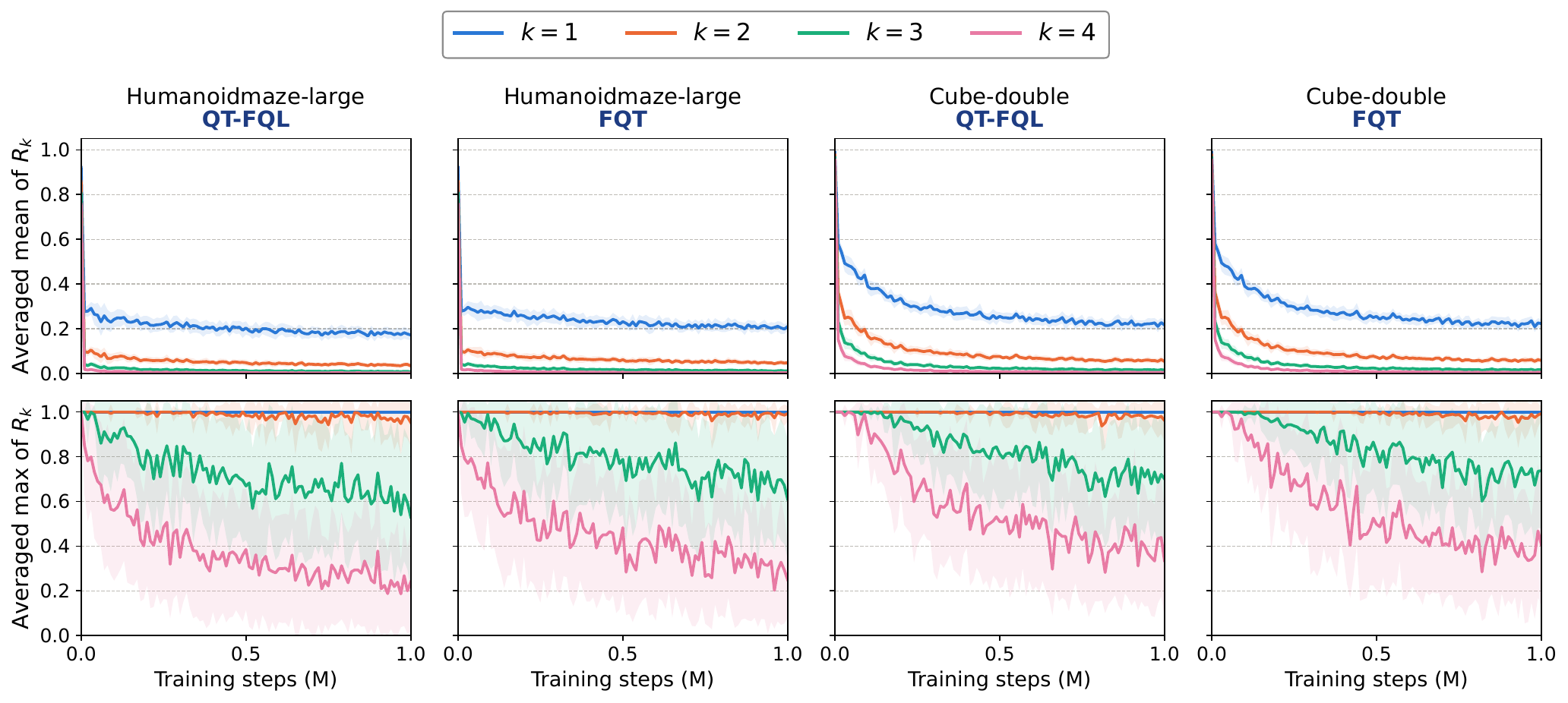}
        \vspace{-0.6cm}
        \caption{Ratio-dependent trace weights $R_k$}
        \label{subfig:cdr_trace_weights}
    \end{subfigure}
    \hfill
    \begin{subfigure}[t]{0.36\textwidth}
        \centering
        \includegraphics[width=\linewidth]{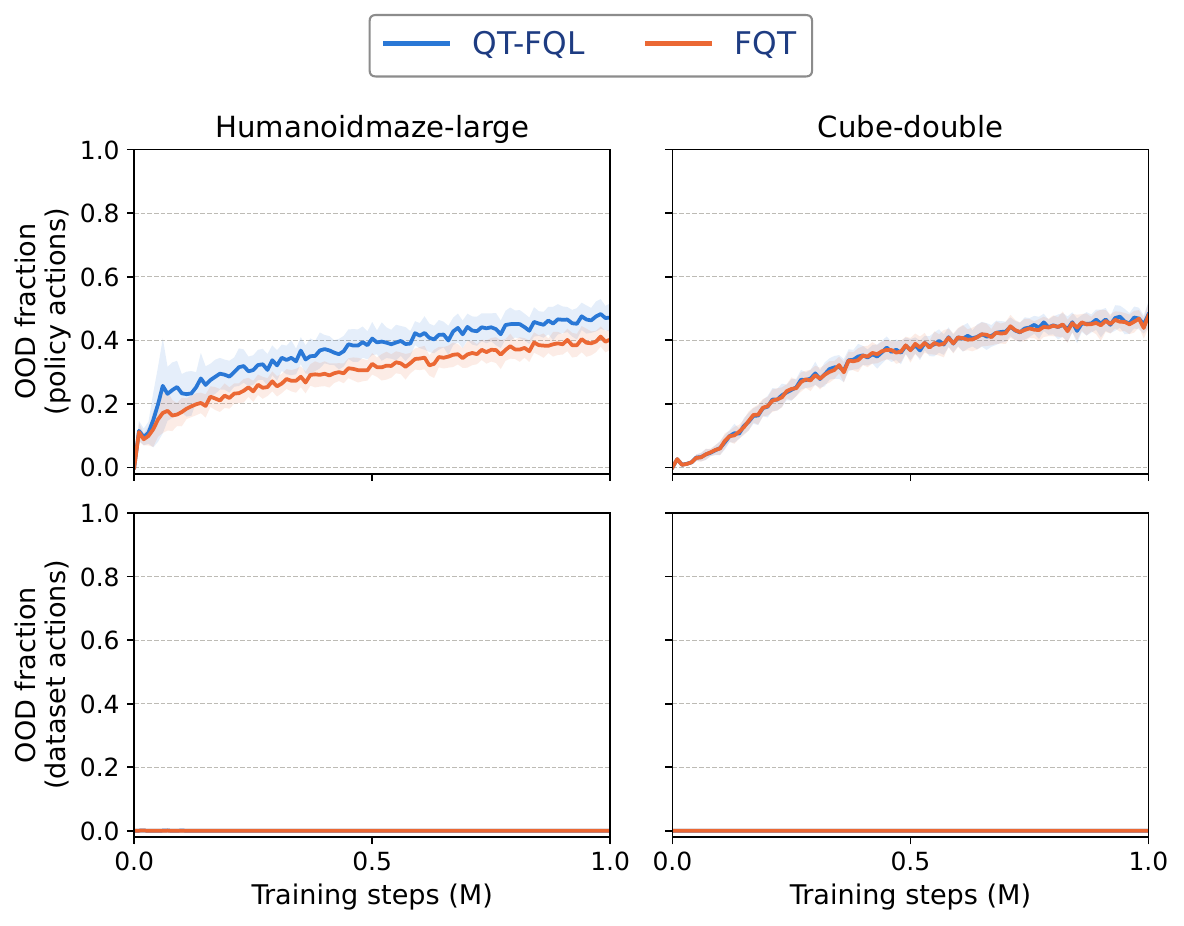}
        \vspace{-0.6cm}
        \caption{Fraction of actions identified as OOD}
        \label{subfig:cdr_ood_fraction}
    \end{subfigure}

    \caption{\textbf{Analysis of the conditional density ratio estimator $\Gamma_w$}
    for QT-FQL and FQT on \texttt{humanoidmaze-large} and \texttt{cube-double}.
    (a) Ratio-dependent cumulative trace weight $R_k=\lambda^{-k}\prod_{i=1}^{k}\hat{c}_{t+i}=\prod_{i=1}^{k}\min\left(1,\tfrac{\Gamma_w(s_{t+i},a_{t+i})}{1-\Gamma_w(s_{t+i},a_{t+i})}\right)$
    at backup depth $k$. The mean (top) and maximum (bottom) are computed over sampled sub-trajectories and then averaged over 40~runs, consisting of 5~singletasks over 8~seeds.
    (b) Fraction of learned-policy actions (top) and dataset actions (bottom) identified as OOD by $\Gamma_w(s,a)\geq\zeta$, averaged over the same 40~runs.
    }
    \label{fig:cdr_analysis}
\end{figure}
\paragraph{Ratio-dependent cumulative trace weights}
To examine how the estimated density ratios affect the effective backup depth, we consider the cumulative trace-weight $\prod_{i=1}^{k}c_{t+i}$, where $c_{t+i}=\lambda\min(1,\pi(a_{t+i}|s_{t+i})/\beta(a_{t+i}|s_{t+i}))$. Since this weight contains the deterministic decay factor $\lambda^k$, it is upper-bounded by $\lambda^k$.
We therefore report $R_k=\lambda^{-k}\prod_{i=1}^{k}\hat{c}_{t+i}=\prod_{i=1}^{k}\min(1,\tfrac{\Gamma_w(s_{t+i},a_{t+i})}{1-\Gamma_w(s_{t+i},a_{t+i})})$,
which removes this deterministic decay factor and isolates the contribution of the estimated density ratios.
We report the averaged mean and maximum of $R_k$ for the successive trace depths used in our finite-depth Retrace($\lambda$) target, as specified in Algorithm~\ref{alg-method:our_method}.

Figure~\ref{subfig:cdr_trace_weights} shows that the mean $R_k$ decreases with backup depth and also tends to decrease over training, indicating that deeper trace terms are increasingly attenuated by the estimated density ratios.
This behavior may be consistent with the learned policy gradually deviating from the behavior policy of dataset.
Nevertheless, the averaged maximum $R_k$ remains non-negligible even at the deepest backup depth, showing that some sampled sub-trajectories retain substantial multi-step trace weights.
Thus, our multi-step critic target adaptively weights different backup depths according to the estimated density ratios rather than collapsing to purely one-step critic learning.

\paragraph{OOD identification}
Figure~\ref{subfig:cdr_ood_fraction} shows the fraction of learned-policy and dataset actions identified as OOD by $\Gamma_w(s,a)\geq\zeta$.
The fraction of learned-policy actions identified as OOD steadily increases over training, whereas dataset actions are almost never classified as OOD, 
indicating a clear separation between learned-policy and dataset actions in terms of OOD identification.

    
\newpage

\subsection{Comparison with Multi-Step Critic Targets}
\label{appendix-F-1:comparison_with_multi_step_baselines}

In Table~\ref{expriments:component_analysis_results}, $n$-step FQL, which uses the uncorrected $n$-step target $\mathcal{T}_{n}^{\pi,\beta}$, performs relatively well on some task categories, e.g., \texttt{humanoidmaze-large}, but poorly on others, e.g., \texttt{cube-double}.
To investigate this more closely, we consider two multi-step critic targets that use the $\lambda$-return of $n$-step targets without importance-sampling-based correction, Peng's $Q(\lambda)$ and Harutyunyan's $Q(\lambda)$, and compare them with the Retrace($\lambda$) target of QT-FQL under the same policy extraction procedure.
In this ablation, we do not use our OOD handling components, POA and DRS, in any of the three variants to isolate the effect of the critic target.
The three variants differ in how they handle trajectories collected by the behavior policy $\beta$.

\begin{itemize}
    \item \textbf{PQL-FQL} uses Peng's $Q(\lambda)$ target~\citep{OnlineRL-MultiStep-1:PQL}, which is constructed from an uncorrected $\lambda$-return from behavior-policy trajectories. The fixed point of its infinite-depth operator is $Q^{\lambda\beta+(1-\lambda)\pi}$~\citep{OnlineRL-MultiStep-2:Revisit_PQL}.

    \item \textbf{HQL-FQL} uses Harutyunyan's $Q(\lambda)$ target, which corresponds to setting $c_{t+k}=\lambda$ in eq.~(\ref{eq:retraceOperator}). Its fixed point is $Q^\pi$, and the operator is guaranteed to be a contraction if $\lambda\gamma\max_s\|\pi(\cdot|s)-\beta(\cdot|s)\|_1 < 1-\gamma$~\citep{OnlineRL-MultiStep-3:HQL}. This sufficient condition is harder to satisfy with larger $\lambda$ or greater policy mismatch.

    \item \textbf{QT-FQL} uses Retrace($\lambda$) target~\citep{OnlineRL-MultiStep-4:Retrace}, whose trace coefficient is $c_{t+k}=\lambda\min\left(1,\frac{\Gamma_w(s_{t+k}, a_{t+k})}{1 - \Gamma_w(s_{t+k}, a_{t+k})}\right)$ in eq.~(\ref{eq:retraceOperator}). By Proposition~\ref{prop:retrace_robustness}, $Q^\pi$ is a fixed point of this operator for any $\Gamma_w$ and all $\lambda\in[0,1]$, and the operator is a $\gamma$-contraction with fixed point $Q^\pi$ if $c_{t+k}\leq\frac{\pi(a_{t+k}|s_{t+k})}{\beta(a_{t+k}|s_{t+k})}$.
\end{itemize}

We sweep $\lambda\in\{0.1,0.3,0.5,0.7,0.9\}$ on \texttt{humanoidmaze-large} and \texttt{cube-double}.

\begin{table}[h]
\centering
\caption{Success rate for multi-step critic targets on \texttt{humanoidmaze-large} and \texttt{cube-double} across $\lambda$.
For each task category, results are averaged across its 5~singletasks over 8~seeds, with $\pm$ indicating the standard deviation.
Task-level learning curves are shown in Figure~\ref{appendix-fig:multistep_baselines_env}.}
\label{appendix-table:multistep_baselines}
\renewcommand{\arraystretch}{1.1}
\resizebox{0.6\linewidth}{!}{
\Large
\begin{tabular}{lcccc}
    \toprule
    \multicolumn{1}{c}{\textbf{Task Category}} & & \textbf{PQL-FQL} & \textbf{HQL-FQL} & \textbf{\tcsky{QT-FQL}} \\
    \midrule
    \multirow{5}{*}{humanoidmaze-large-navigate} & $\lambda=0.1$ & 6\normalsize{$\pm$2} & 5\normalsize{$\pm$2} & 3\normalsize{$\pm$2} \\
     & $\lambda=0.3$ & 9\normalsize{$\pm$3} & 5\normalsize{$\pm$2} & 4\normalsize{$\pm$2} \\
     & $\lambda=0.5$ & 12\normalsize{$\pm$4} & 4\normalsize{$\pm$2} & 4\normalsize{$\pm$2} \\
     & $\lambda=0.7$ & 15\normalsize{$\pm$3} & 4\normalsize{$\pm$1} & 5\normalsize{$\pm$2} \\
     & $\lambda=0.9$ & 16\normalsize{$\pm$3} & 1\normalsize{$\pm$1} & 4\normalsize{$\pm$2} \\
    \midrule
    \multirow{5}{*}{cube-double-play} & $\lambda=0.1$ & 23\normalsize{$\pm$2} & 27\normalsize{$\pm$3} & 27\normalsize{$\pm$4} \\
     & $\lambda=0.3$ & 9\normalsize{$\pm$1} & 27\normalsize{$\pm$2} & 27\normalsize{$\pm$4} \\
     & $\lambda=0.5$ & 3\normalsize{$\pm$1} & 27\normalsize{$\pm$2} & 29\normalsize{$\pm$4} \\
     & $\lambda=0.7$ & 4\normalsize{$\pm$1} & 23\normalsize{$\pm$3} & 30\normalsize{$\pm$3} \\
     & $\lambda=0.9$ & 4\normalsize{$\pm$1} & 20\normalsize{$\pm$2} & 30\normalsize{$\pm$3} \\
    \bottomrule
\end{tabular}}
\end{table}

Table~\ref{appendix-table:multistep_baselines} shows the sensitivity of the three critic targets to $\lambda$.
QT-FQL tends to maintain comparable performance across the tested $\lambda$ values in both task categories.
For HQL-FQL, the results suggest that performance degrades at larger $\lambda$ values in the two categories.
This may be related to the more restrictive convergence condition at larger $\lambda$.

For PQL-FQL, increasing $\lambda$ tends to improve performance on \texttt{humanoidmaze-large}. On \texttt{cube-double}, performance is higher at the smallest tested $\lambda$.
The improvement on \texttt{humanoidmaze-large} at larger $\lambda$ suggests that implicit behavior regularization induced by the greater weight on the behavior policy in the fixed point of Peng's $Q(\lambda)$ can be beneficial in offline RL, as also explored in CPQL~\citep{offRL-MultiStep-1:CPQL}.

\newpage
\begin{figure}[h]
    \centering
    \includegraphics[width=0.9\linewidth]{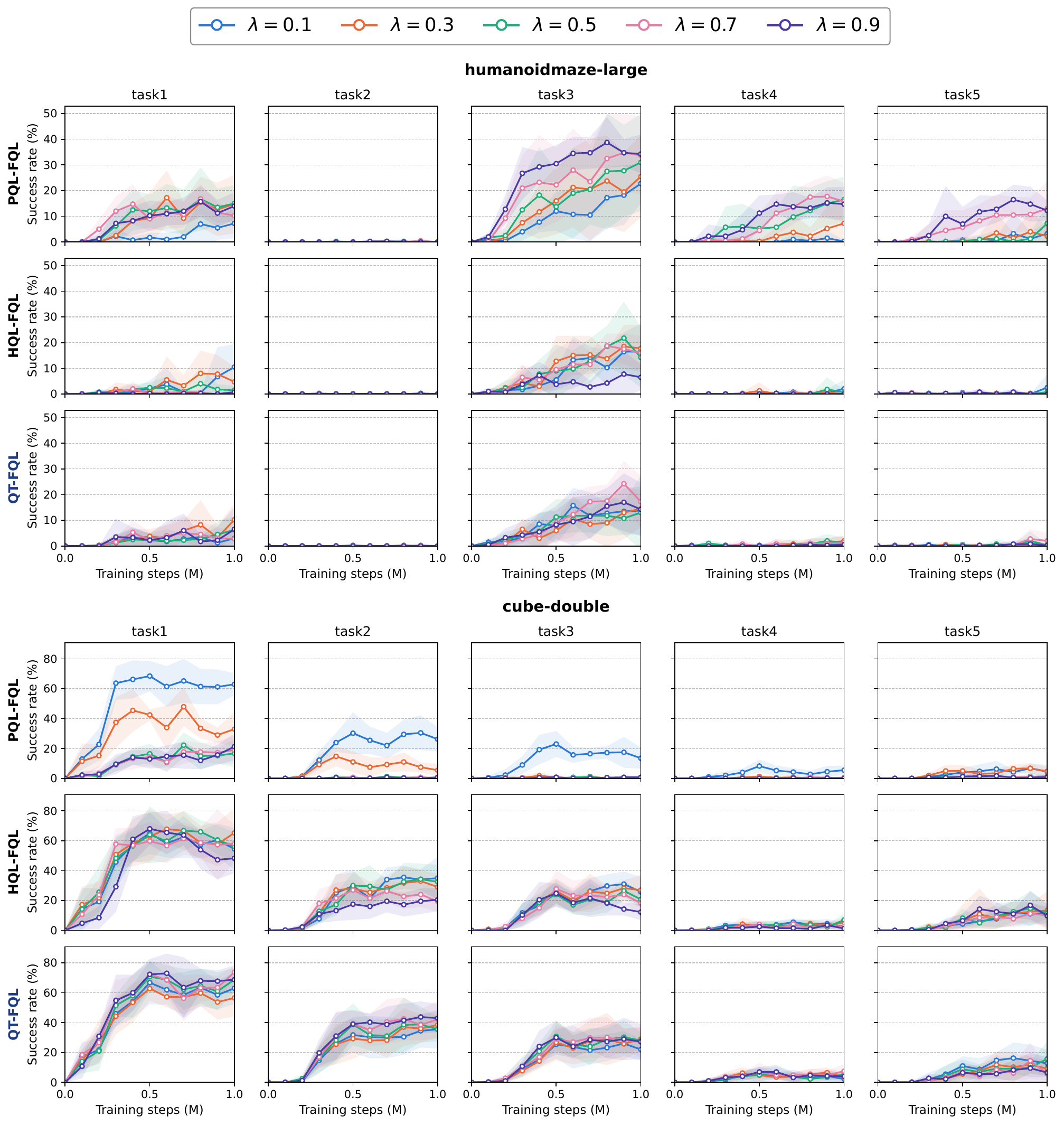}
    \caption{Task-level learning curves of multi-step critic targets across $\lambda$ on \texttt{humanoidmaze-large} (top) and \texttt{cube-double} (bottom).
    Curves show the mean success rate over 8~seeds, with shaded regions indicating the standard deviation.}
    \label{appendix-fig:multistep_baselines_env}
\end{figure}


\newpage
\subsection{Effect of the Discount Factor}
\label{appendix-F-3:discount_factor}
To examine the effect of the discount factor, for the task categories that use $\gamma=0.99$, i.e., \texttt{antmaze-large}, \texttt{cube-\{single, double\}}, \texttt{scene}, and \texttt{puzzle-\{3x3, 4x4\}}, we additionally tried a larger discount factor $\gamma=0.995$ and tuned the remaining hyperparameters. We found performance improvements on all of these task categories except \texttt{cube-\{single, double\}}, and report the results on the four improved task categories in Table~\ref{appendix-expriments:gamma0995_ogbench_full_results}, with the corresponding hyperparameters in Table~\ref{appendix-experiment-table:Ours_hyperparameters3}. These results suggest that the choice of the discount factor is also important on these tasks.
\begin{table}[h]
\centering
\caption{\textbf{Additional task-level results under the discount factor $\gamma=0.995$}. We report results for \texttt{antmaze-large}, \texttt{scene}, \texttt{puzzle-3x3}, and \texttt{puzzle-4x4} categories, for which the results in Table~\ref{appendix-expriments:ogbench_full_results} use the discount factor $\gamma=0.99$.
The corresponding hyperparameters are provided in Table~\ref{appendix-experiment-table:Ours_hyperparameters3}.
For each singletask, results are averaged over 8 seeds, with $\pm$ indicating the standard deviation. \texttt{Average} rows are averaged across the 5~singletasks of each category. $(*)$ indicates the default task in each task category.
}
\label{appendix-expriments:gamma0995_ogbench_full_results}
\renewcommand{\arraystretch}{1.05}
\setlength{\tabcolsep}{3.5pt}

\resizebox{0.8\textwidth}{!}{%
\Large
\begin{tabular}{lcccc|cccc}
\toprule
& \multicolumn{4}{c}{FQL Variants} & \multicolumn{4}{c}{QT-FQL Variants} \\
\cmidrule(lr){2-5} \cmidrule(lr){6-9}
\textbf{Task} & \textbf{FQL} & \textbf{\tcsky{+POA}} & \textbf{\tcsky{+DRS}} & \textbf{\tcsky{+POA\&DRS}} & \textbf{\tcsky{QT-FQL}} & \textbf{\tcsky{+POA}} & \textbf{\tcsky{+DRS}} & \textbf{\tcsky{FQT}} \\
\midrule
antmaze-large-navigate-singletask-task1-v0 $(*)$ & \textbf{93}\normalsize{$\pm$2} & 92\normalsize{$\pm$1} & 91\normalsize{$\pm$1} & 91\normalsize{$\pm$3} & \textbf{93}\normalsize{$\pm$4} & \textbf{93}\normalsize{$\pm$3} & 91\normalsize{$\pm$3} & 90\normalsize{$\pm$4} \\
antmaze-large-navigate-singletask-task2-v0 & 76\normalsize{$\pm$19} & 80\normalsize{$\pm$9} & 77\normalsize{$\pm$20} & 80\normalsize{$\pm$9} & 84\normalsize{$\pm$4} & 85\normalsize{$\pm$3} & \textbf{88}\normalsize{$\pm$3} & \textbf{89}\normalsize{$\pm$3} \\
antmaze-large-navigate-singletask-task3-v0 & 93\normalsize{$\pm$2} & 93\normalsize{$\pm$4} & 94\normalsize{$\pm$1} & \textbf{96}\normalsize{$\pm$2} & \textbf{95}\normalsize{$\pm$2} & \textbf{95}\normalsize{$\pm$3} & \textbf{95}\normalsize{$\pm$1} & \textbf{95}\normalsize{$\pm$3} \\
antmaze-large-navigate-singletask-task4-v0 & 89\normalsize{$\pm$2} & \textbf{90}\normalsize{$\pm$2} & 86\normalsize{$\pm$2} & 86\normalsize{$\pm$3} & 89\normalsize{$\pm$2} & \textbf{90}\normalsize{$\pm$3} & 87\normalsize{$\pm$4} & 86\normalsize{$\pm$3} \\
antmaze-large-navigate-singletask-task5-v0 & 92\normalsize{$\pm$2} & 91\normalsize{$\pm$3} & 90\normalsize{$\pm$4} & 92\normalsize{$\pm$1} & 92\normalsize{$\pm$2} & \textbf{94}\normalsize{$\pm$2} & 91\normalsize{$\pm$3} & \textbf{93}\normalsize{$\pm$2} \\
\cmidrule{1-9}
\multicolumn{1}{c}{\textbf{Average (antmaze-large)}} & 89\normalsize{$\pm$3} & 89\normalsize{$\pm$3} & 88\normalsize{$\pm$4} & 89\normalsize{$\pm$3} & \textbf{91}\normalsize{$\pm$1} & \textbf{91}\normalsize{$\pm$1} & 90\normalsize{$\pm$1} & \textbf{91}\normalsize{$\pm$1} \\
\midrule
scene-play-singletask-task1-v0 & 100\normalsize{$\pm$0} & 100\normalsize{$\pm$0} & 100\normalsize{$\pm$0} & 100\normalsize{$\pm$0} & 100\normalsize{$\pm$0} & 100\normalsize{$\pm$0} & 100\normalsize{$\pm$0} & 100\normalsize{$\pm$0} \\
scene-play-singletask-task2-v0 $(*)$ & 93\normalsize{$\pm$5} & 96\normalsize{$\pm$3} & 96\normalsize{$\pm$3} & 97\normalsize{$\pm$2} & 95\normalsize{$\pm$4} & 96\normalsize{$\pm$2} & \textbf{98}\normalsize{$\pm$3} & \textbf{98}\normalsize{$\pm$2} \\
scene-play-singletask-task3-v0 & 95\normalsize{$\pm$4} & 96\normalsize{$\pm$2} & 95\normalsize{$\pm$5} & 94\normalsize{$\pm$3} & 96\normalsize{$\pm$1} & \textbf{97}\normalsize{$\pm$1} & \textbf{97}\normalsize{$\pm$1} & 96\normalsize{$\pm$3} \\
scene-play-singletask-task4-v0 & 53\normalsize{$\pm$31} & 57\normalsize{$\pm$31} & 49\normalsize{$\pm$34} & 53\normalsize{$\pm$39} & \textbf{77}\normalsize{$\pm$18} & 71\normalsize{$\pm$26} & \textbf{75}\normalsize{$\pm$20} & 74\normalsize{$\pm$30} \\
scene-play-singletask-task5-v0 & 0\normalsize{$\pm$0} & \textbf{2}\normalsize{$\pm$1} & 0\normalsize{$\pm$0} & 0\normalsize{$\pm$0} & \textbf{1}\normalsize{$\pm$0} & \textbf{1}\normalsize{$\pm$2} & 0\normalsize{$\pm$0} & 0\normalsize{$\pm$0} \\
\cmidrule{1-9}
\multicolumn{1}{c}{\textbf{Average (scene)}} & 68\normalsize{$\pm$6} & 70\normalsize{$\pm$7} & 68\normalsize{$\pm$6} & 69\normalsize{$\pm$8} & \textbf{74}\normalsize{$\pm$4} & 73\normalsize{$\pm$5} & \textbf{74}\normalsize{$\pm$4} & \textbf{74}\normalsize{$\pm$7} \\
\midrule
puzzle-3x3-play-singletask-task1-v0 & \textbf{100}\normalsize{$\pm$0} & \textbf{100}\normalsize{$\pm$0} & \textbf{100}\normalsize{$\pm$0} & \textbf{100}\normalsize{$\pm$0} & 98\normalsize{$\pm$2} & 99\normalsize{$\pm$1} & 99\normalsize{$\pm$1} & \textbf{100}\normalsize{$\pm$0} \\
puzzle-3x3-play-singletask-task2-v0 & 89\normalsize{$\pm$12} & \textbf{100}\normalsize{$\pm$0} & 99\normalsize{$\pm$1} & \textbf{100}\normalsize{$\pm$0} & 91\normalsize{$\pm$3} & 99\normalsize{$\pm$1} & 99\normalsize{$\pm$1} & \textbf{100}\normalsize{$\pm$0} \\
puzzle-3x3-play-singletask-task3-v0 & 85\normalsize{$\pm$4} & 93\normalsize{$\pm$9} & 96\normalsize{$\pm$2} & 96\normalsize{$\pm$7} & 85\normalsize{$\pm$5} & \textbf{98}\normalsize{$\pm$2} & 96\normalsize{$\pm$4} & \textbf{98}\normalsize{$\pm$2} \\
puzzle-3x3-play-singletask-task4-v0 $(*)$ & 94\normalsize{$\pm$5} & \textbf{100}\normalsize{$\pm$0} & 97\normalsize{$\pm$4} & 99\normalsize{$\pm$2} & 96\normalsize{$\pm$3} & \textbf{100}\normalsize{$\pm$0} & 98\normalsize{$\pm$2} & \textbf{100}\normalsize{$\pm$0} \\
puzzle-3x3-play-singletask-task5-v0 & 98\normalsize{$\pm$2} & \textbf{99}\normalsize{$\pm$1} & \textbf{99}\normalsize{$\pm$1} & \textbf{99}\normalsize{$\pm$2} & 98\normalsize{$\pm$1} & \textbf{99}\normalsize{$\pm$1} & 97\normalsize{$\pm$3} & \textbf{99}\normalsize{$\pm$1} \\
\cmidrule{1-9}
\multicolumn{1}{c}{\textbf{Average (puzzle-3x3)}} & 93\normalsize{$\pm$4} & 98\normalsize{$\pm$2} & 98\normalsize{$\pm$1} & \textbf{99}\normalsize{$\pm$1} & 93\normalsize{$\pm$2} & \textbf{99}\normalsize{$\pm$1} & 98\normalsize{$\pm$2} & \textbf{99}\normalsize{$\pm$1} \\
\midrule
puzzle-4x4-play-singletask-task1-v0 & 41\normalsize{$\pm$4} & 46\normalsize{$\pm$7} & \textbf{80}\normalsize{$\pm$5} & \textbf{84}\normalsize{$\pm$4} & 39\normalsize{$\pm$4} & 46\normalsize{$\pm$5} & 72\normalsize{$\pm$6} & \textbf{80}\normalsize{$\pm$6} \\
puzzle-4x4-play-singletask-task2-v0 & \textbf{20}\normalsize{$\pm$4} & 14\normalsize{$\pm$2} & 9\normalsize{$\pm$5} & \textbf{21}\normalsize{$\pm$5} & 16\normalsize{$\pm$3} & 18\normalsize{$\pm$3} & 18\normalsize{$\pm$2} & \textbf{20}\normalsize{$\pm$4} \\
puzzle-4x4-play-singletask-task3-v0 & 26\normalsize{$\pm$3} & 26\normalsize{$\pm$6} & \textbf{86}\normalsize{$\pm$3} & \textbf{78}\normalsize{$\pm$6} & 23\normalsize{$\pm$4} & 25\normalsize{$\pm$4} & 77\normalsize{$\pm$4} & 76\normalsize{$\pm$6} \\
puzzle-4x4-play-singletask-task4-v0 $(*)$ & 12\normalsize{$\pm$2} & 13\normalsize{$\pm$4} & 23\normalsize{$\pm$6} & 25\normalsize{$\pm$5} & 15\normalsize{$\pm$3} & 15\normalsize{$\pm$3} & \textbf{27}\normalsize{$\pm$4} & \textbf{28}\normalsize{$\pm$7} \\
puzzle-4x4-play-singletask-task5-v0 & 11\normalsize{$\pm$2} & 12\normalsize{$\pm$3} & 6\normalsize{$\pm$3} & 15\normalsize{$\pm$2} & 11\normalsize{$\pm$4} & 13\normalsize{$\pm$2} & \textbf{16}\normalsize{$\pm$4} & \textbf{30}\normalsize{$\pm$8} \\
\cmidrule{1-9}
\multicolumn{1}{c}{\textbf{Average (puzzle-4x4)}} & 22\normalsize{$\pm$1} & 22\normalsize{$\pm$2} & 41\normalsize{$\pm$2} & \textbf{44}\normalsize{$\pm$1} & 21\normalsize{$\pm$2} & 23\normalsize{$\pm$2} & 42\normalsize{$\pm$2} & \textbf{47}\normalsize{$\pm$3} \\
\bottomrule
\end{tabular}%
}
\end{table}

\begin{table}[!ht]
\centering
\caption{Additional task-specific hyperparameters under the discount factor $\gamma=0.995$, used for the results in Table~\ref{appendix-expriments:gamma0995_ogbench_full_results}.}
\label{appendix-experiment-table:Ours_hyperparameters3}
\renewcommand{\arraystretch}{1.1}

\resizebox{0.67\linewidth}{!}{
\footnotesize
\begin{tabular}{lcc}
    \toprule
    \multicolumn{1}{c}{\textbf{Task Category}} & \textbf{FQL\tcsky{+POA\&DRS}} & \textbf{\tcsky{QT-FQL+POA\&DRS} (i.e., \tcsky{FQT}}) \\
     & $\alpha + (\eta, N)$ & $(\alpha, \lambda) + (\eta, N)$ \\
    \midrule
    antmaze-large-navigate-singletask-task\{1,2,3,4,5\} & 30 + (0.1, 4) & (30, 0.7) + (0.1, 4) \\
    
    \hline   

    scene-play-singletask-task\{1,2,3,4,5\} & 300 + (0.1, 4) & (300, 0.7) + (0.1, 4) \\

    \hline
    
    puzzle-3x3-play-singletask-task\{1,2,3,4,5\} & 300 + (1.0, 8) & (300, 0.5) + (1.0, 8) \\

    \hline
    
    puzzle-4x4-play-singletask-task\{1,2,3,4,5\} & 3000 + (10.0, 8) & (3000, 0.5) + (10.0, 8) \\

    \bottomrule
\end{tabular}
}
\end{table}

\newpage
\subsection{Computational Costs}
\label{appendix-F-2:computational_costs}
\vspace{-0.1cm}
\begin{figure}[h]
    \centering
    \includegraphics[width=\linewidth]{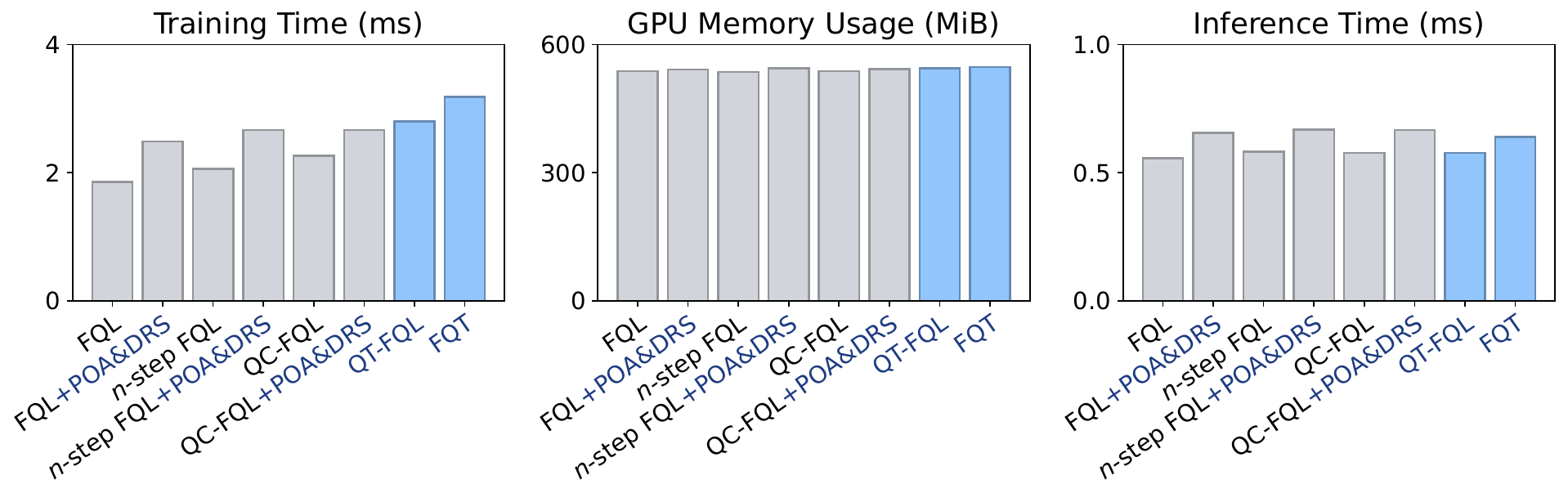}
    \caption{Computational cost comparisons. 
    }
    \label{fig:computational_cost}
\end{figure}

Figure~\ref{fig:computational_cost} compares the computational costs of FQL, $n$-step FQL, QC-FQL, and QT-FQL, each without and with POA and DRS, on \texttt{cube-double-play}, in terms of training time, GPU memory usage, and inference time. All methods are evaluated on the same machine with a single RTX 3090 GPU. Training time is measured as the wall-clock time per gradient step with a batch size of 256, and inference time is measured as the time required to select a single action. DRS uses $N=8$ candidate actions for all methods, and QC-FQL returns an action chunk in one action selection.

QT-FQL and FQT require additional training time compared with the other methods, mainly due to the backward recursion required to construct the Retrace($\lambda$) target. The methods with POA and DRS also require additional training time, due to the penalizing OOD action (POA) loss term in the critic objective and, for FQL, $n$-step FQL, and QC-FQL, the training of the conditional density ratio estimator $\Gamma_w$. Nevertheless, GPU memory usage remains comparable across all methods.

At inference time, the methods with DRS sample $N$ candidate actions and apply density-ratio-based rejection sampling (DRS). This results in only a modest increase in action-selection time, indicating that DRS introduces limited inference overhead.

\newpage
\section{Experimental Details}
\label{appendix-G:experiment_details}
We implement the proposed algorithm in JAX~\citep{etc:JAX} on top of an official implementation of FQL~\citep{offRL-Flow-1:FQL}.

\subsection{Benchmarks}
\label{Appendix-Exp-1:benchmark}
We evaluated offline RL algorithms on 50~state-based singletasks of OGBench~\citep{bench-1:OGBench}.
Specifically, we considered the following tasks from 10 \texttt{navigation} and \texttt{manipulation} environments:
{\small
\begin{itemize}
    \item \texttt{antmaze-large-navigate-singletask-task\{1,2,3,4,5\}-v0}
    \item \texttt{antmaze-giant-navigate-singletask-task\{1,2,3,4,5\}-v0}
    \item \texttt{humanoidmaze-medium-navigate-singletask-task\{1,2,3,4,5\}-v0}
    \item \texttt{humanoidmaze-large-navigate-singletask-task\{1,2,3,4,5\}-v0}
    \item \texttt{antsoccer-arena-navigate-singletask-task\{1,2,3,4,5\}-v0}
    
    \item \texttt{cube-single-play-singletask-task\{1,2,3,4,5\}-v0}
    \item \texttt{cube-double-play-singletask-task\{1,2,3,4,5\}-v0}
    \item \texttt{scene-play-singletask-task\{1,2,3,4,5\}-v0}
    \item \texttt{puzzle-3x3-play-singletask-task\{1,2,3,4,5\}-v0}
    \item \texttt{puzzle-4x4-play-singletask-task\{1,2,3,4,5\}-v0}
\end{itemize}
}

OGBench~\citep{bench-1:OGBench} provides a benchmark suite of environments and datasets for offline goal-conditioned RL. In this work, we use datasets from 10 environments, consisting of 5 \texttt{navigation} environments (\texttt{antmaze-large}, \texttt{antmaze-giant}, \texttt{humanoidmaze-medium}, \texttt{humanoidmaze-large}, and \texttt{antsoccer-arena}) and 5 \texttt{manipulation} environments (\texttt{cube-single}, \texttt{cube-double}, \texttt{scene}, \texttt{puzzle-3x3}, and \texttt{puzzle-4x4}). Each environment provides five singletask variants. For offline RL evaluation, we use the reward-based singletask variants, where the rewards in the dataset transitions are relabeled to match the corresponding singletask specification. 
In the \texttt{navigation} tasks, a sparse reward is used: the agent receives a reward of $0$ upon successfully reaching the goal and $-1$ otherwise. 
In the \texttt{manipulation} tasks, a semi-sparse reward is used: each singletask consists of multiple subtasks, and the reward is defined as the negative number of unsuccessful subtasks.

The \texttt{navigation} environments include \texttt{antmaze} and \texttt{humanoidmaze}, where a quadrupedal agent and a humanoid agent, respectively, must navigate a maze to reach a goal location; \texttt{antsoccer}, where a quadrupedal agent is required to dribble a ball to a target position. 
The \texttt{manipulation} environments include \texttt{cube}, where a robotic arm must pick and place colored cubes; \texttt{scene}, where a robotic arm performs a sequence of manipulation subtasks; \texttt{puzzle}, where a robotic arm solves a lights-out puzzle.

\subsection{Implementation Details}
\label{Appendix-Exp-2:Implementation_details}

\paragraph{Network architectures}
We use a [512, 512, 512, 512]-sized MLP for all neural networks. We apply layer normalization \citep{etc:LayerNormalization} to critic  networks. The critic network $Q_{\phi}$ takes a state-action pair $(s,a)$ as input and outputs a scalar estimate of the expected return under the one-step flow policy $\pi_{\theta}$. The behavior cloning flow policy $\beta_{\psi}$ takes state $s$, Gaussian noise $z\in\mathbb{R}^{d_{\mathcal{A}}}$, and flow time $u\in[0,1]$ as input and outputs the velocity field $v_u$. The one-step flow policy $\pi_{\theta}$ takes state $s$ and Gaussian noise $z$ and then outputs a single action $a_{\theta}(s,z)$. The conditional density ratio estimator $\Gamma_w(s,a)$ takes a state-action pair $(s,a)$ as input and outputs a logit $\gamma_w(s,a)$ for the density ratio estimates.

\paragraph{Conditional density ratio estimation}
We train a conditional density ratio estimator with the binary cross entropy objective~(\ref{eq2:BCEloss_CDRestimator}). In practice, the estimator outputs a logit $\gamma_w(s,a)$, and we compute the density ratio by $\Gamma_w(s,a) = \sigma\left(\gamma_w(s,a)\right) \in[0,1]$, which approximates $\Gamma_w^*(s,a)=\tfrac{\pi(a|s)}{\pi(a|s)+\beta(a|s)}$, where $\sigma(x)$ is sigmoid function $\frac{1}{1+e^{-x}}$. Using this logit $\gamma_w$, we can easily compute the binary cross entropy loss~(\ref{eq2:BCEloss_CDRestimator}):
\begin{align*}
    L(\Gamma_w) &= -\mathbb{E}_{s\sim\mathcal{D}}\left[\mathbb{E}_{a\sim\pi}\left[\log \Gamma_w(s,a)\right] + \mathbb{E}_{a\sim\beta}\left[\log(1-\Gamma_w(s,a))\right]\right]\\
    &=-\mathbb{E}_{s\sim\mathcal{D}}\left[\mathbb{E}_{a\sim\pi}\left[\log\sigma\left(\gamma_w(s,a)\right)\right] + \mathbb{E}_{a\sim\mathcal{D}}\left[\log\sigma\left(-\gamma_w(s,a)\right)\right]\right],
\end{align*}
and off-policy importance sampling correction can also be computed as $\hat{\rho}(s,a)=\frac{\Gamma_w(s,a)}{1-\Gamma_w(s,a)}=\frac{\sigma\left(\gamma_w(s,a)\right)}{1-\sigma\left(\gamma_w(s,a)\right)}=\frac{1}{1+e^{-\gamma_w(s,a)}}\cdot\frac{1+e^{-\gamma_w(s,a)}}{e^{-\gamma_w(s,a)}}=\exp\left(\gamma_w(s,a)\right)$, which approximates $\frac{\pi(a|s)}{\beta(a|s)}$.

\paragraph{Flow matching}
We train a flow matching model with the flow matching objective~(\ref{eq-preliminary-6:Flow_BC_objective})~\citep{cnf-2:FlowMatching, offRL-Flow-1:FQL}. We use the Euler method with 10 steps to sample actions $a_{\psi}(s,z)$ from behavior cloning flow policy $\beta_{\psi}(a|s)$, which serves as an approximated behavior policy of the dataset for actor regularization in the objective~(\ref{eq-method-4:FQL_objective}).

\paragraph{Value learning}
We use twin critic networks to improve stability \citep{OnlineRL-1:TD3}. Practically, we can aggregate them either by the arithmetic mean of the two $Q$ values or by their minimization. We present the aggregation choices in Table \ref{appendix-experiment-table:Ours_hyperparameters1}.

\paragraph{Training and evaluation}
For offline RL results, we train the RL algorithms for 1M gradient steps on all the state-based tasks of OGBench. We evaluate them every 100K gradient steps using 50 episodes. Following the evaluation scheme~\citep{bench-1:OGBench, offRL-Flow-1:FQL}, we report the average success rates across the last three evaluation epochs (800K, 900K, and 1M gradient steps).

\subsection{Methods and Hyperparameters}
\label{Appendix-Exp-3:Methods}

In this paper, we consider behavior cloning (BC) and three flow-policy-based offline RL baselines: FQL~\citep{offRL-Flow-1:FQL}, $n$-step FQL, and QC-FQL~\citep{offRL-MultiStep-2:QC}. For each flow-policy-based method, we select the best hyperparameter configuration on the default task of each task category and use the selected configuration for the remaining tasks in the same category, unless otherwise mentioned, with the same discount factor, network size, and other common hyperparameters in Table~\ref{appendix-experiment-table:Ours_hyperparameters1}.
For all reproduced offline RL results, we report the mean and standard deviation over 8 random seeds.

For BC, the results in Tables~\ref{expriments:component_analysis_results} and~\ref{appendix-expriments:ogbench_full_results} are the performance reported by \citet{offRL-Flow-1:FQL}. For FQL, $n$-step FQL, and QC-FQL, we follow the hyperparameter tuning protocols described below.

\paragraph{Flow Q-Learning (FQL)}
For FQL~\citep{offRL-Flow-1:FQL}, we search over values of the behavior-regularization coefficient $\alpha$ in the actor objective obtained by multiplying the task-specific value reported in the FQL paper by $\{1/10,1/3,1,3,10\}$. The selected hyperparameters are provided in Table~\ref{appendix-experiment-table:Ours_hyperparameters2}.

\paragraph{Flow Q-Learning with two OOD Action Handling Techniques (FQL\tcsky{+POA\&DRS})}
We augment the standard one-step RL method, FQL, with the two OOD action handling techniques introduced in our method, Penalizing OOD Actions (POA) and Density-ratio-based Rejection Sampling (DRS), using the proposed conditional density ratio estimator. This variant serves as a one-step counterpart to QT-FQL and FQT, allowing us to assess whether the improvements from POA and DRS alone can account for the performance of our multi-step method. We reuse the behavior-regularization coefficient $\alpha$ selected for FQL without further tuning, and consider the critic penalization coefficient $\eta\in\{0.1,1,10\}$ for POA and the number of candidate actions $N\in\{4,8,16\}$ for DRS. The resulting hyperparameter configurations are provided in Table~\ref{appendix-experiment-table:Ours_hyperparameters2}.

\paragraph{$n$-step Target with Wasserstein Distance Behavior Constraint ($n$-step FQL)}
$n$-step FQL is a variant of FQL~\citep{offRL-Flow-1:FQL} that replaces its standard one-step temporal-difference (TD) target with the uncorrected $n$-step target $\mathcal{T}_{n}^{\pi,\beta}$ in Section~\ref{section-2:preliminaries}, computed on sub-trajectories sampled from the dataset. Following QC-FQL, we use $n=5$. For the behavior-regularization coefficient $\alpha$, we search over values obtained by multiplying the task-specific value of FQL by $\{1/10,1/3,1,3,10\}$. For \texttt{cube-double}, where the best value lies at the lower end of this range, we additionally test two smaller values, $\alpha\in\{3,10\}$, which do not improve the performance.

\paragraph{$n$-step FQL with two OOD Action Handling Techniques ($n$-step FQL\tcsky{+POA\&DRS})}
As for FQL+POA\&DRS, we augment $n$-step FQL with POA and DRS using the proposed conditional density ratio estimator and the OOD identification threshold $\zeta=0.99$. We reuse the behavior-regularization coefficient $\alpha$ selected for $n$-step FQL without further tuning, and consider the critic penalization coefficient $\eta\in\{0.1,1,10\}$ for POA and the number of candidate actions $N\in\{4,8,16\}$ for DRS. The resulting hyperparameter configurations are provided in Table~\ref{appendix-experiment-table:Ours_hyperparameters2}.

\paragraph{Q-Chunking with Wasserstein Distance Behavior Constraint (QC-FQL)}
We implement QC-FQL based on the official open-source implementation of Q-chunking~\citep{offRL-MultiStep-2:QC}. The original paper of Q-chunking considers only manipulation tasks with the discount factor $\gamma=0.99$. For a controlled comparison, we use the same discount factors as FQL~\citep{offRL-Flow-1:FQL}, i.e., $\gamma=0.995$ for \texttt{antmaze-giant}, \texttt{humanoidmaze-\{medium, large\}}, and \texttt{antsoccer-arena}, and $\gamma=0.99$ for the remaining task categories.
For the behavior-regularization coefficient $\alpha$, we search over values obtained by multiplying the task-specific $\alpha$ of FQL by $\{1/10, 1/3,1,3,10\}$. For \texttt{antsoccer-arena}, where the best value lies at the upper end of this range, we additionally test two larger values, $\alpha\in\{300,1000\}$, which do not improve the performance. Following the original method, we set the action chunk size to 5.

For \texttt{antmaze-giant}, \texttt{humanoidmaze-medium}, and \texttt{humanoidmaze-large}, QC-FQL achieves almost zero success rate for all tested values of $\alpha$ on the default tasks, so that $\alpha$ cannot be selected from these results. In these task categories, we therefore use $\alpha=30$, the value selected on \texttt{antmaze-large}. On the default task of \texttt{humanoidmaze-medium}, we also confirmed that $\alpha=30$ performs well when POA and DRS are applied.

\paragraph{QC-FQL with two OOD Action Handling Techniques (QC-FQL\tcsky{+POA\&DRS})}
We also augment QC-FQL with POA and DRS, using the OOD identification threshold $\zeta=0.99$. Since the policy and the critic of QC-FQL are defined on action chunks, the conditional density ratio is estimated for pairs of a state and an action chunk. We reuse the behavior-regularization coefficient $\alpha$ selected for QC-FQL without further tuning, and consider the critic penalization coefficient $\eta\in\{0.1,1,10\}$ for POA and the number of candidate actions $N\in\{4,8,16\}$ for DRS. For \texttt{antmaze-giant} and \texttt{humanoidmaze-large}, where the success rate on the default task is almost zero for all tested values, we use the smallest values, $\eta=0.1$ and $N=4$. The resulting hyperparameter configurations are provided in Table~\ref{appendix-experiment-table:Ours_hyperparameters2}.

\paragraph{Q-trace with Wasserstein Distance Behavior Constraint (\tcsky{QT-FQL})}
QT-FQL is the simplest form of our proposed Flow Q-trace, obtained by removing the two components that use the conditional density ratio estimator for OOD action handling, Penalizing OOD Actions (POA) and Density-ratio-based Rejection Sampling (DRS), i.e., \textbf{FQT w/o POA\&DRS}. Accordingly, QT-FQL can be viewed as a variant of FQL~\citep{offRL-Flow-1:FQL} that replaces its standard one-step temporal-difference (TD) target with a Retrace($\lambda$) target using the proposed conditional density ratio estimator.

For hyperparameter tuning, we consider behavior-regularization coefficients $\alpha$ obtained by multiplying the task-specific FQL value by $\{1/3,1,3\}$, and bias-variance trade-off parameters $\lambda\in\{0.1,0.3,0.5,0.7,0.9\}$. Following QC-FQL, we use a sub-trajectory length of $\ell=5$ for multi-step critic learning.

\paragraph{Flow Q-trace (\tcsky{FQT})}
To avoid excessive hyperparameter tuning and maintain a controlled comparison with QT-FQL, we reuse the hyperparameters ($\alpha,\lambda,\ell$) selected for QT-FQL. Motivated by Lemma~\ref{theorem2:CDR_estimator_detects_OOD} and accounting for inevitable function approximation error in the conditional density ratio estimator, we set the OOD identification threshold to $\zeta=0.99$. We then consider only the hyperparameters associated with the two OOD action handling techniques: the critic penalization coefficient $\eta\in\{0.1,1,10\}$ for Penalizing OOD Actions (POA) and the number of candidate actions $N\in\{4,8,16\}$ for Density-ratio-based Rejection Sampling (DRS). The resulting hyperparameter configurations are provided in Table~\ref{appendix-experiment-table:Ours_hyperparameters2}.

\begin{table}[h]
\centering
\caption{Hyperparameters for the proposed method}
\label{appendix-experiment-table:Ours_hyperparameters1}
\small
\setlength{\tabcolsep}{5pt}

\resizebox{\linewidth}{!}{
\begin{tabular}{ll}
    \toprule
    \textbf{Hyperparameters} & \textbf{Value} \\
    \midrule
    Learning rate & 0.0003 \\
    Optimizer & Adam \citep{etc:Adam} \\
    Gradient Steps & 1000000 \\
    Minibatch size & 256 \\
    MLP dimension & [512, 512, 512, 512] \\
    Nonlinearity & GELU \citep{etc:GELU} \\
    Target network smoothing coefficient $\kappa$ & 0.005 \\
    Step count of the Euler method & 10 \\
    Flow time sampling distribution & $\text{Unif}([0,1])$ \\
    Q-normalization in actor loss & False \\
    Clipped double Q-learning & False (default), True (\texttt{antmaze-\{large, giant\}}) \\
    Length of sub-trajectory $\ell$ & 5 \\
    Discount factor $\gamma$ & 0.99 (\texttt{antmaze-large}, \texttt{cube}, \texttt{scene}, \texttt{puzzle}),\\ & 0.995 (\texttt{antmaze-giant}, \texttt{humanoidmaze}, \texttt{antsoccer}) \\
    BC coefficient $\alpha$ for actor learning & Table \ref{appendix-experiment-table:Ours_hyperparameters2} \\
    Bias-variance trade-off parameter $\lambda$ & Table \ref{appendix-experiment-table:Ours_hyperparameters2} \\
    OOD identification threshold $\zeta$ & 0.99 \\
    Critic penalization coefficient $\eta$ for POA & Table \ref{appendix-experiment-table:Ours_hyperparameters2} \\
    Number of candidate actions $N$ for DRS & Table \ref{appendix-experiment-table:Ours_hyperparameters2} \\
    \bottomrule
\end{tabular}
}
\end{table}

\newpage
\begin{table}[!ht]
\centering
\caption{Task-specific hyperparameters for offline RL methods, used for the results in Table~\ref{expriments:component_analysis_results}.}
\label{appendix-experiment-table:Ours_hyperparameters2}
\renewcommand{\arraystretch}{1.1}

\resizebox{\linewidth}{!}{
\footnotesize
\begin{tabular}{lcccc}
    \toprule
    \multicolumn{1}{c}{\textbf{Task Category}} & \textbf{FQL\tcsky{+POA\&DRS}} & \textbf{$n$-step FQL\tcsky{+POA\&DRS}} & \textbf{QC-FQL\tcsky{+POA\&DRS}} & \textbf{\tcsky{QT-FQL+POA\&DRS} (i.e., \tcsky{FQT}}) \\
     & $\alpha + (\eta, N)$ & $\alpha + (\eta, N)$ & $\alpha + (\eta, N)$ & $(\alpha, \lambda) + (\eta, N)$ \\
    \midrule
    antmaze-large-navigate-singletask-task\{1,2,3,4,5\} & 10 + (0.1, 4) & 10 + (0.1, 16) & 30 + (0.1, 8) & (10, 0.7) + (0.1, 4) \\
    
    \hline
    
    antmaze-giant-navigate-singletask-task\{1,2,3,4,5\} & 10 + (1.0, 4) & 10 + (0.1, 8) & 30 + (0.1, 4) & (10, 0.5) + (1.0, 4) \\
    
    \hline
    
    humanoidmaze-medium-navigate-singletask-task\{1,2,3,4,5\} & 30 + (1.0, 4) & 30 + (0.1, 8) & 30 + (1.0, 16) & (30, 0.9) + (1.0, 4) \\

    \hline
    
    humanoidmaze-large-navigate-singletask-task\{1,2,3,4,5\} & 30 + (1.0, 8) & 30 + (0.1, 16) & 30 + (0.1, 4) & (30, 0.7) + (1.0, 8) \\

    \hline

    antsoccer-arena-navigate-singletask-task\{1,2,3,4,5\} & 10 + (0.1, 4) & 10 + (0.1, 4) & 100 + (0.1, 16) & (10, 0.9) + (0.1, 4) \\
    
    \hline

    cube-single-play-singletask-task\{1,2,3,4,5\} & 300 + (1.0, 4) & 300 + (0.1, 4) & 1000 + (0.1, 4) & (300, 0.7) + (1.0, 4) \\

    \hline

    cube-double-play-singletask-task\{1,2,3,4,5\} & 300 + (0.1, 8) & 30 + (0.1, 4) & 300 + (0.1, 16) & (300, 0.7) + (0.1, 8) \\

    \hline

    scene-play-singletask-task\{1,2,3,4,5\} & 300 + (0.1, 4) & 100 + (0.1, 4) & 300 + (0.1, 8) & (300, 0.7) + (0.1, 4) \\

    \hline
    
    puzzle-3x3-play-singletask-task\{1,2,3,4,5\} & 1000 + (10.0, 8) & 1000 + (0.1, 16) & 3000 + (1.0, 16) & (1000, 0.5) + (10.0, 8) \\

    \hline
    
    puzzle-4x4-play-singletask-task\{1,2,3,4,5\} & 3000 + (1.0, 8) & 1000 + (0.1, 16) & 3000 + (1.0, 16) & (3000, 0.5) + (1.0, 8) \\

    \bottomrule
\end{tabular}
}
\end{table}

\end{document}

%% file: math_commands.tex
\usepackage{amsmath,amsfonts,bm}

\def\eqref#1{equation~\ref{#1}}

\def\1{\bm{1}}

\DeclareMathAlphabet{\mathsfit}{\encodingdefault}{\sfdefault}{m}{sl}
\SetMathAlphabet{\mathsfit}{bold}{\encodingdefault}{\sfdefault}{bx}{n}



%% file: references.bib
@inproceedings{OnlineRL-1:TD3,
  title={Addressing function approximation error in actor-critic methods},
  author={Fujimoto, Scott and Hoof, Herke and Meger, David},
  booktitle={International conference on machine learning},
  pages={1587--1596},
  year={2018},
  organization={PMLR}
}

@inproceedings{OnlineRL-2:SAC,
  title={Soft actor-critic: Off-policy maximum entropy deep reinforcement learning with a stochastic actor},
  author={Haarnoja, Tuomas and Zhou, Aurick and Abbeel, Pieter and Levine, Sergey},
  booktitle={International conference on machine learning},
  pages={1861--1870},
  year={2018},
  organization={Pmlr}
}

@misc{OnlineRL-4:Sutton,
  title={Reinforcement learning: an introduction, 2nd edn. Adaptive computation and machine learning},
  author={Sutton, Richard S and Barto, Andrew G},
  year={2018},
  publisher={The MIT Press, Cambridge}
}

@article{OnlineRL-9:Puterman,
  title={Markov decision processes},
  author={Puterman, Martin L},
  journal={Handbooks in operations research and management science},
  volume={2},
  pages={331--434},
  year={1990},
  publisher={Elsevier}
}

@article{OnlineRL-10:DQN,
  title={Playing atari with deep reinforcement learning},
  author={Mnih, Volodymyr and Kavukcuoglu, Koray and Silver, David and Graves, Alex and Antonoglou, Ioannis and Wierstra, Daan and Riedmiller, Martin},
  journal={arXiv preprint arXiv:1312.5602},
  year={2013}
}

@inproceedings{OnlineRL-11:DoubleDQN,
  title={Deep reinforcement learning with double q-learning},
  author={Van Hasselt, Hado and Guez, Arthur and Silver, David},
  booktitle={Proceedings of the AAAI conference on artificial intelligence},
  volume={30},
  number={1},
  year={2016}
}

@article{OnlineRL-MultiStep-0:Treebackup,
  title={Eligibility traces for off-policy policy evaluation},
  author={Precup, Doina and Sutton, Richard S and Singh, Satinder},
  year={2000}
}

@incollection{OnlineRL-MultiStep-1:PQL,
  title={Incremental multi-step Q-learning},
  author={Peng, Jing and Williams, Ronald J},
  booktitle={Machine Learning Proceedings 1994},
  pages={226--232},
  year={1994},
  publisher={Elsevier}
}

@inproceedings{OnlineRL-MultiStep-2:Revisit_PQL,
  title={Revisiting Peng’s Q ($\lambda$) for Modern Reinforcement Learning},
  author={Kozuno, Tadashi and Tang, Yunhao and Rowland, Mark and Munos, R{\'e}mi and Kapturowski, Steven and Dabney, Will and Valko, Michal and Abel, David},
  booktitle={International Conference on Machine Learning},
  pages={5794--5804},
  year={2021},
  organization={PMLR}
}

@inproceedings{OnlineRL-MultiStep-3:HQL,
  title={Q () with off-policy corrections},
  author={Harutyunyan, Anna and Bellemare, Marc G and Stepleton, Tom and Munos, R{\'e}mi},
  booktitle={International Conference on Algorithmic Learning Theory},
  pages={305--320},
  year={2016},
  organization={Springer}
}

@article{OnlineRL-MultiStep-4:Retrace,
  title={Safe and efficient off-policy reinforcement learning},
  author={Munos, R{\'e}mi and Stepleton, Tom and Harutyunyan, Anna and Bellemare, Marc},
  journal={Advances in neural information processing systems},
  volume={29},
  year={2016}
}

@inproceedings{OnlineRL-MultiStep-5:ACER,
title={Sample Efficient Actor-Critic with Experience Replay},
author={Ziyu Wang and Victor Bapst and Nicolas Heess and Volodymyr Mnih and Remi Munos and Koray Kavukcuoglu and Nando de Freitas},
booktitle={International Conference on Learning Representations},
year={2017},
}

@inproceedings{OnlineRL-MultiStep-6:alpha-trace,
  title={Adaptive trade-offs in off-policy learning},
  author={Rowland, Mark and Dabney, Will and Munos, R{\'e}mi},
  booktitle={International Conference on Artificial Intelligence and Statistics},
  pages={34--44},
  year={2020},
  organization={PMLR}
}

@inproceedings{OnlineRL-MultiStep-7:V-trace,
  title={Impala: Scalable distributed deep-rl with importance weighted actor-learner architectures},
  author={Espeholt, Lasse and Soyer, Hubert and Munos, Remi and Simonyan, Karen and Mnih, Vlad and Ward, Tom and Doron, Yotam and Firoiu, Vlad and Harley, Tim and Dunning, Iain and others},
  booktitle={International conference on machine learning},
  pages={1407--1416},
  year={2018},
  organization={PMLR}
}

@article{OnlineRL-MultiStep-8:GAE,
  title={High-dimensional continuous control using generalized advantage estimation},
  author={Schulman, John and Moritz, Philipp and Levine, Sergey and Jordan, Michael and Abbeel, Pieter},
  journal={arXiv preprint arXiv:1506.02438},
  year={2015}
}

@book{DensityEstimate-1:DRE_sugiyama,
  title={Density ratio estimation in machine learning},
  author={Sugiyama, Masashi and Suzuki, Taiji and Kanamori, Takafumi},
  year={2012},
  publisher={Cambridge University Press}
}

@article{DensityEstimate-2:GAN,
  title={Generative adversarial networks},
  author={Goodfellow, Ian and Pouget-Abadie, Jean and Mirza, Mehdi and Xu, Bing and Warde-Farley, David and Ozair, Sherjil and Courville, Aaron and Bengio, Yoshua},
  journal={Communications of the ACM},
  volume={63},
  number={11},
  pages={139--144},
  year={2020},
  publisher={ACM New York, NY, USA}
}

@article{DensityEstimate-3:GAIL,
  title={Generative adversarial imitation learning},
  author={Ho, Jonathan and Ermon, Stefano},
  journal={Advances in neural information processing systems},
  volume={29},
  year={2016}
}

@inproceedings{DensityEstimate-4:DAC,
  title={Diversity Actor-Critic: Sample-Aware Entropy Regularization for Sample-Efficient Exploration},
  author={Han, Seungyul and Sung, Youngchul},
  booktitle={Proceedings of the 38th {I}nternational {C}onference on {M}achine {L}earning},
  series={Proceedings of Machine Learning Research},
  volume={139},
  pages={4041--4051},
  year={2021},
  publisher={PMLR}
}

@article{DensityEstimate-5:DASCO,
  title={Dasco: Dual-generator adversarial support constrained offline reinforcement learning},
  author={Vuong, Quan and Kumar, Aviral and Levine, Sergey and Chebotar, Yevgen},
  journal={Advances in Neural Information Processing Systems},
  volume={35},
  pages={38937--38949},
  year={2022}
}

@inproceedings{DensityEstimate-6:DemoDice,
title={Demo{DICE}: Offline Imitation Learning with Supplementary Imperfect Demonstrations},
author={Geon-Hyeong Kim and Seokin Seo and Jongmin Lee and Wonseok Jeon and HyeongJoo Hwang and Hongseok Yang and Kee-Eung Kim},
booktitle={International Conference on Learning Representations},
year={2022}
}

@inproceedings{DensityEstimate-7:OLLIE,
title={{OLLIE}: Imitation Learning from Offline Pretraining to Online Finetuning},
author={Sheng Yue and Xingyuan Hua and Ju Ren and Sen Lin and Junshan Zhang and Yaoxue Zhang},
booktitle={Forty-first International Conference on Machine Learning},
year={2024}
}

@article{offRL-CP-1:CQL,
  title={Conservative q-learning for offline reinforcement learning},
  author={Kumar, Aviral and Zhou, Aurick and Tucker, George and Levine, Sergey},
  journal={Advances in neural information processing systems},
  volume={33},
  pages={1179--1191},
  year={2020}
}

@article{offRL-CP-2:SVR,
  title={Supported value regularization for offline reinforcement learning},
  author={Mao, Yixiu and Zhang, Hongchang and Chen, Chen and Xu, Yi and Ji, Xiangyang},
  journal={Advances in Neural Information Processing Systems},
  volume={36},
  pages={40587--40609},
  year={2023}
}

@article{offRL-CP-3:EPQ,
  title={Exclusively penalized q-learning for offline reinforcement learning},
  author={Yeom, Junghyuk and Jo, Yonghyeon and Kim, Jeongmo and Lee, Sanghyeon and Han, Seungyul},
  journal={Advances in Neural Information Processing Systems},
  volume={37},
  pages={113405--113435},
  year={2024}
}

@article{offRL-CP-4:MCQ,
  title={Mildly conservative q-learning for offline reinforcement learning},
  author={Lyu, Jiafei and Ma, Xiaoteng and Li, Xiu and Lu, Zongqing},
  journal={Advances in Neural Information Processing Systems},
  volume={35},
  pages={1711--1724},
  year={2022}
}

@inproceedings{offRL-CP-5:SAC-RND,
  title={Anti-exploration by random network distillation},
  author={Nikulin, Alexander and Kurenkov, Vladislav and Tarasov, Denis and Kolesnikov, Sergey},
  booktitle={International conference on machine learning},
  pages={26228--26244},
  year={2023},
  organization={PMLR}
}

@article{offRL-AR-1:TD3+BC,
  title={A minimalist approach to offline reinforcement learning},
  author={Fujimoto, Scott and Gu, Shixiang Shane},
  journal={Advances in neural information processing systems},
  volume={34},
  pages={20132--20145},
  year={2021}
}

@article{offRL-AR-reg-1:IQL,
  title={Offline reinforcement learning with implicit q-learning},
  author={Kostrikov, Ilya and Nair, Ashvin and Levine, Sergey},
  journal={arXiv preprint arXiv:2110.06169},
  year={2021}
}

@article{offRL-AR-reg-2:AWR,
  title={Advantage-weighted regression: Simple and scalable off-policy reinforcement learning},
  author={Peng, Xue Bin and Kumar, Aviral and Zhang, Grace and Levine, Sergey},
  journal={arXiv preprint arXiv:1910.00177},
  year={2019}
}

@article{offRL-AR-reg-3:AWAC,
  title={Awac: Accelerating online reinforcement learning with offline datasets},
  author={Nair, Ashvin and Gupta, Abhishek and Dalal, Murtaza and Levine, Sergey},
  journal={arXiv preprint arXiv:2006.09359},
  year={2020}
}

@inproceedings{offRL-AR-reg-4:OptiDICE,
  title={Optidice: Offline policy optimization via stationary distribution correction estimation},
  author={Lee, Jongmin and Jeon, Wonseok and Lee, Byungjun and Pineau, Joelle and Kim, Kee-Eung},
  booktitle={International Conference on Machine Learning},
  pages={6120--6130},
  year={2021},
  organization={PMLR}
}

@article{offRL-SC-1:SupportConstraint,
  title={Stabilizing off-policy q-learning via bootstrapping error reduction},
  author={Kumar, Aviral and Fu, Justin and Soh, Matthew and Tucker, George and Levine, Sergey},
  journal={Advances in neural information processing systems},
  volume={32},
  year={2019}
}

@article{offRL-SC-2:SPOT,
  title={Supported policy optimization for offline reinforcement learning},
  author={Wu, Jialong and Wu, Haixu and Qiu, Zihan and Wang, Jianmin and Long, Mingsheng},
  journal={Advances in Neural Information Processing Systems},
  volume={35},
  pages={31278--31291},
  year={2022}
}

@inproceedings{offRL-SC-3:BCQ,
  title={Off-policy deep reinforcement learning without exploration},
  author={Fujimoto, Scott and Meger, David and Precup, Doina},
  booktitle={International conference on machine learning},
  pages={2052--2062},
  year={2019},
  organization={PMLR}
}

@article{offRL-CP+AR-1:BRAC,
  title={Behavior regularized offline reinforcement learning},
  author={Wu, Yifan and Tucker, George and Nachum, Ofir},
  journal={arXiv preprint arXiv:1911.11361},
  year={2019}
}

@article{offRL-CP+AR-2:ReBRAC,
  title={Revisiting the minimalist approach to offline reinforcement learning},
  author={Tarasov, Denis and Kurenkov, Vladislav and Nikulin, Alexander and Kolesnikov, Sergey},
  journal={Advances in Neural Information Processing Systems},
  volume={36},
  pages={11592--11620},
  year={2023}
}

@inproceedings{offRL-CP+AR-3:PARS,
  title={Penalizing Infeasible Actions and Reward Scaling in Reinforcement Learning with Offline Data},
  author={Kim, Jeonghye and Shin, Yongjae and Jung, Whiyoung and Hong, Sunghoon and Yoon, Deunsol and Sung, Youngchul and Lee, Kanghoon and Lim, Woohyung},
  booktitle={Proceedings of the 42nd International Conference on Machine Learning},
  series={Proceedings of Machine Learning Research},
  volume={267},
  year={2025}
}

@article{offRL-Diff-1:DiffusionQL,
  title={Diffusion policies as an expressive policy class for offline reinforcement learning},
  author={Wang, Zhendong and Hunt, Jonathan J and Zhou, Mingyuan},
  journal={arXiv preprint arXiv:2208.06193},
  year={2022}
}

@article{offRL-Diff-2:IDQL,
  title={Idql: Implicit q-learning as an actor-critic method with diffusion policies},
  author={Hansen-Estruch, Philippe and Kostrikov, Ilya and Janner, Michael and Kuba, Jakub Grudzien and Levine, Sergey},
  journal={arXiv preprint arXiv:2304.10573},
  year={2023}
}

@inproceedings{
offRL-Diff-3:SRPO,
title={Score Regularized Policy Optimization through Diffusion Behavior},
author={Huayu Chen and Cheng Lu and Zhengyi Wang and Hang Su and Jun Zhu},
booktitle={The Twelfth International Conference on Learning Representations},
year={2024},
}

@inproceedings{
offRL-Diff-4:CAC,
title={Consistency Models as a Rich and Efficient Policy Class for Reinforcement Learning},
author={Zihan Ding and Chi Jin},
booktitle={The Twelfth International Conference on Learning Representations},
year={2024},
}

@inproceedings{offRL-Diff-reg-1:QGPO,
  title={Contrastive energy prediction for exact energy-guided diffusion sampling in offline reinforcement learning},
  author={Lu, Cheng and Chen, Huayu and Chen, Jianfei and Su, Hang and Li, Chongxuan and Zhu, Jun},
  booktitle={International Conference on Machine Learning},
  pages={22825--22855},
  year={2023},
  organization={PMLR}
}

@article{offRL-Diff-reg-2:EDP,
  title={Efficient diffusion policies for offline reinforcement learning},
  author={Kang, Bingyi and Ma, Xiao and Du, Chao and Pang, Tianyu and Yan, Shuicheng},
  journal={Advances in Neural Information Processing Systems},
  volume={36},
  pages={67195--67212},
  year={2023}
}

@article{offRL-Diff-reg-3:QVPO,
  title={Diffusion-based reinforcement learning via q-weighted variational policy optimization},
  author={Ding, Shutong and Hu, Ke and Zhang, Zhenhao and Ren, Kan and Zhang, Weinan and Yu, Jingyi and Wang, Jingya and Shi, Ye},
  journal={Advances in Neural Information Processing Systems},
  volume={37},
  pages={53945--53968},
  year={2024}
}

@article{offRL-Diff-ws-1:SfBC,
  title={Offline reinforcement learning via high-fidelity generative behavior modeling},
  author={Chen, Huayu and Lu, Cheng and Ying, Chengyang and Su, Hang and Zhu, Jun},
  journal={arXiv preprint arXiv:2209.14548},
  year={2022}
}

@article{offRL-Diff-ws-2:AlignIQL,
  title={Aligniql: Policy alignment in implicit q-learning through constrained optimization},
  author={He, Longxiang and Shen, Li and Tan, Junbo and Wang, Xueqian},
  journal={arXiv preprint arXiv:2405.18187},
  year={2024}
}

@inproceedings{offRL-Diff-inference-1:DSRL,
title={Steering Your Diffusion Policy with Latent Space Reinforcement Learning},
author={Andrew Wagenmaker and Yunchu Zhang and Mitsuhiko Nakamoto and Seohong Park and Waleed Yagoub and Anusha Nagabandi and Abhishek Gupta and Sergey Levine},
booktitle={9th Annual Conference on Robot Learning},
year={2025}
}

@inproceedings{
offRL-Flow-1:FQL,
title={Flow Q-Learning},
author={Seohong Park and Qiyang Li and Sergey Levine},
booktitle={Forty-second International Conference on Machine Learning},
year={2025},
}

@inproceedings{
offRL-Flow-2:QIPO-OT,
title={Energy-Weighted Flow Matching for Offline Reinforcement Learning},
author={Shiyuan Zhang and Weitong Zhang and Quanquan Gu},
booktitle={The Thirteenth International Conference on Learning Representations},
year={2025},
}

@inproceedings{offRL-Flow-3:FAC,
title={Flow Actor-Critic for Offline Reinforcement Learning},
author={Jongseong Chae and Jongeui Park and Yongjae Shin and Gyeongmin Kim and Seungyul Han and Youngchul Sung},
booktitle={The Fourteenth International Conference on Learning Representations},
year={2026},
}

@inproceedings{offRL-Flow-4:SORL,
title={Scaling Offline {RL} via Efficient and Expressive Shortcut Models},
author={Nicolas Espinosa-Dice and Yiyi Zhang and Yiding Chen and Bradley Guo and Owen Oertell and Gokul Swamy and Kiant{\'e} Brantley and Wen Sun},
booktitle={The Thirty-ninth Annual Conference on Neural Information Processing Systems},
year={2025},
}

@inproceedings{offRL-Flow-6:floq,
title={floq: Training Critics via Flow-Matching for Scaling Compute in Value-Based {RL}},
author={Bhavya Kumar Agrawalla and Michal Nauman and Khush Agrawal and Aviral Kumar},
booktitle={The Fourteenth International Conference on Learning Representations},
year={2026},
}

@inproceedings{offRL-Flow-7:Value_flows,
title={Value Flows},
author={Perry Dong and Chongyi Zheng and Chelsea Finn and Dorsa Sadigh and Benjamin Eysenbach},
booktitle={The Fourteenth International Conference on Learning Representations},
year={2026},
}

@article{offRL-Flow-8:DeFlow,
  title={DeFlow: Decoupling Manifold Modeling and Value Maximization for Offline Policy Extraction},
  author={Mu, Zhancun},
  journal={arXiv preprint arXiv:2601.10471},
  year={2026}
}

@inproceedings{offRL-Flow-9:MVP,
title={Mean Flow Policy with Instantaneous Velocity Constraint for One-step Action Generation},
author={Guojian Zhan and Letian Tao and Pengcheng Wang and Yixiao Wang and Yuxin Chen and Yiheng Li and Hongyang Li and Masayoshi Tomizuka and Shengbo Eben Li},
booktitle={The Fourteenth International Conference on Learning Representations},
year={2026}
}

@inproceedings{offRL-Flow-10:One-stepFQL,
title={One-Step Flow Q-Learning: Addressing the Diffusion Policy Bottleneck in Offline Reinforcement Learning},
author={Thanh Xuan Nguyen and Chang D. Yoo},
booktitle={The Fourteenth International Conference on Learning Representations},
year={2026}
}

@article{offRL-Flow-11:DriftQL,
  title={Drift Q-Learning},
  author={Houssaini, Anas and Danesh, Mohamad H and Abyaneh, Amin and Fujimoto, Scott and Lin, Hsiu-Chin and Meger, David},
  journal={arXiv preprint arXiv:2606.00350},
  year={2026}
}

@inproceedings{offRL-Flow-12:GFP,
title={Guided Flow Policy: Learning from High-Value Actions in Offline Reinforcement Learning},
author={Franki NGUIMATSIA TIOFACK and Th{\'e}otime Le Hellard and Fabian Schramm and Nicolas Perrin-Gilbert and Justin Carpentier},
booktitle={The Fourteenth International Conference on Learning Representations},
year={2026}
}

@article{offRL-Flow-13:Rebrac-v2,
  title={ReBRAC-v2: The Return of the King},
  author={Tarasov, Denis and Katzschmann, Robert K},
  journal={arXiv preprint arXiv:2608.01205},
  year={2026}
}

@inproceedings{offRL-Flow-14:Q-Flow,
title={Q-Flow: Stable and Expressive Reinforcement Learning with Flow-based Policy},
author={JaeHyeok Doo and Byeongguk Jeon and Seonghyeon Ye and Kimin Lee and Minjoon Seo},
booktitle={Forty-third International Conference on Machine Learning},
year={2026}
}

@article{offRL-all-1:Levine_survey,
  title={Offline reinforcement learning: Tutorial, review, and perspectives on open problems},
  author={Levine, Sergey and Kumar, Aviral and Tucker, George and Fu, Justin},
  journal={arXiv preprint arXiv:2005.01643},
  year={2020}
}

@incollection{offRL-all-2:BatchRL,
  title={Batch reinforcement learning},
  author={Lange, Sascha and Gabel, Thomas and Riedmiller, Martin},
  booktitle={Reinforcement learning: State-of-the-art},
  pages={45--73},
  year={2012},
  publisher={Springer}
}

@inproceedings{offRL-MultiStep-1:CPQL,
title={Peng's Q(\${\textbackslash}lambda\$) for Conservative Value Estimation in Offline Reinforcement Learning},
author={Byeongchan Kim and Min-hwan Oh},
booktitle={The Fourteenth International Conference on Learning Representations},
year={2026},
}

@inproceedings{offRL-MultiStep-2:QC,
title={Reinforcement Learning with Action Chunking},
author={Qiyang Li and Zhiyuan Zhou and Sergey Levine},
booktitle={The Thirty-ninth Annual Conference on Neural Information Processing Systems},
year={2025},
}

@inproceedings{offRL-MultiStep-3:DQC,
title={Decoupled Q-Chunking},
author={Qiyang Li and Seohong Park and Sergey Levine},
booktitle={The Fourteenth International Conference on Learning Representations},
year={2026},
}

@inproceedings{offRL-MultiStep-4:DEAS,
title={{DEAS}: {DE}tached value learning with Action Sequence for Scalable Offline {RL}},
author={Changyeon Kim and Haeone Lee and Younggyo Seo and Kimin Lee and Yuke Zhu},
booktitle={The Fourteenth International Conference on Learning Representations},
year={2026},
}

@inproceedings{offRL-MultiStep-5:SHARSA,
title={Horizon Reduction Makes {RL} Scalable},
author={Seohong Park and Kevin Frans and Deepinder Mann and Benjamin Eysenbach and Aviral Kumar and Sergey Levine},
booktitle={The Thirty-ninth Annual Conference on Neural Information Processing Systems},
year={2025},
}

@inproceedings{offRL-MultiStep-6:TransitiveRL,
title={Transitive {RL}: Value Learning via Divide and Conquer},
author={Seohong Park and Aditya Oberai and Pranav Atreya and Sergey Levine},
booktitle={The Fourteenth International Conference on Learning Representations},
year={2026},
}

@inproceedings{offRL-MultiStep-7:MAC,
title={Scalable Offline Model-Based {RL} with Action Chunks},
author={Kwanyoung Park and Seohong Park and Youngwoon Lee and Sergey Levine},
booktitle={The Fourteenth International Conference on Learning Representations},
year={2026},
}

@inproceedings{offRL-MultiStep-8:CGQ,
title={Chunk-Guided Q-Learning},
author={Gwanwoo Song and Kwanyoung Park and Youngwoon Lee},
booktitle={Forty-third International Conference on Machine Learning},
year={2026}
}

@inproceedings{offRL-MultiStep-9:AAC,
title={Adaptive Action Chunking at Inference-time for Vision-Language-Action Models},
author={Yuanchang Liang and Xiaobo Wang and Kai Wang and Shuo Wang and Xiaojiang Peng and Haoyu Chen and David Kim Huat Chua and Prahlad Vadakkepat},
booktitle={Conference on Computer Vision and Pattern Recognition 2026},
year={2026}
}

@article{offRL-MultiStep-10:ACH,
  title={Adaptive Action Chunking via Multi-Chunk Q Value Estimation},
  author={Shin, Yongjae and Chae, Jongseong and Kim, Seongmin and Park, Jongeui and Sung, Youngchul},
  journal={arXiv preprint arXiv:2605.10044},
  year={2026}
}

@article{offRL-MultiStep-11:ACSAC,
  title={ACSAC: Adaptive Chunk Size Actor-Critic with Causal Transformer Q-Network},
  author={Chen, Qian and Zhao, Junqiao and Zhou, Hongtu and Yu, Hang and Zhao, Yanping and Ye, Chen and Chen, Guang},
  journal={arXiv preprint arXiv:2605.11009},
  year={2026}
}

@article{cnf-2:FlowMatching,
  title={Flow matching for generative modeling},
  author={Lipman, Yaron and Chen, Ricky TQ and Ben-Hamu, Heli and Nickel, Maximilian and Le, Matt},
  journal={arXiv preprint arXiv:2210.02747},
  year={2022}
}

@article{bench-1:OGBench,
  title={Ogbench: Benchmarking offline goal-conditioned rl},
  author={Park, Seohong and Frans, Kevin and Eysenbach, Benjamin and Levine, Sergey},
  journal={arXiv preprint arXiv:2410.20092},
  year={2024}
}

@inproceedings{MLP-behavior-1:MLP_behavior,
  title={How Neural Networks Extrapolate: From Feedforward to Graph Neural Networks},
  author={Xu, Keyulu and Zhang, Mozhi and Li, Jingling and Du, Simon S. and Kawarabayashi, Ken-ichi and Jegelka, Stephanie},
  booktitle={International Conference on Learning Representations},
  year={2021}
}

@inproceedings{MLP-behavior-2:SEEM,
  title={Understanding, Predicting and Better Resolving Q-Value Divergence in Offline RL},
  author={Yue, Yihao and Lu, Robert and Kang, Bingyi and Song, Shiji and Huang, Gao},
  booktitle={Advances in Neural Information Processing Systems},
  volume={36},
  pages={55502--55523},
  year={2023}
}

@inproceedings{limits-robust-3:RIME,
  title={Robust imitation learning against variations in environment dynamics},
  author={Chae, Jongseong and Han, Seungyul and Jung, Whiyoung and Cho, Myungsik and Choi, Sungho and Sung, Youngchul},
  booktitle={International Conference on Machine Learning},
  pages={2828--2852},
  year={2022},
  organization={PMLR}
}

@software{etc:JAX,
  author = {James Bradbury and Roy Frostig and Peter Hawkins and Matthew James Johnson and Chris Leary and Dougal Maclaurin and George Necula and Adam Paszke and Jake Vander{P}las and Skye Wanderman-{M}ilne and Qiao Zhang},
  title = {{JAX}: composable transformations of {P}ython+{N}um{P}y programs},
  url = {http://github.com/jax-ml/jax},
  version = {0.3.13},
  year = {2018},
}

@article{etc:Adam,
  title={Adam: A method for stochastic optimization},
  author={Kingma, Diederik P and Ba, Jimmy},
  journal={arXiv preprint arXiv:1412.6980},
  year={2014}
}

@article{etc:GELU,
  title={Gaussian error linear units (gelus)},
  author={Hendrycks, Dan and Gimpel, Kevin},
  journal={arXiv preprint arXiv:1606.08415},
  year={2016}
}

@article{etc:LayerNormalization,
  title={Layer normalization},
  author={Ba, Jimmy Lei and Kiros, Jamie Ryan and Hinton, Geoffrey E},
  journal={arXiv preprint arXiv:1607.06450},
  year={2016}
}
